\documentclass[12pt,letterpaper,oneside]{article}
\usepackage{amsmath,amssymb,amsthm,bm,graphicx,booktabs,array,enumitem}
\usepackage[round,authoryear]{natbib}
\usepackage{algorithm}
\usepackage[font=small,labelfont=normalfont]{caption}

\usepackage[final]{microtype}
\usepackage[hidelinks,bookmarksnumbered]{hyperref}
\hypersetup{pdfauthor={},pdfsubject={Statistical methodology}}
\newtheorem{theorem}{Theorem}[section]

\newtheorem{proposition}[theorem]{Proposition}
\newtheorem{corollary}[theorem]{Corollary}
\theoremstyle{definition}
\newtheorem{assumption}[theorem]{Assumption}

\newcommand{\E}{\mathbb E}

\newcommand{\ind}{\mathbf 1}
\newcommand{\Hc}{\mathcal H}
\newcommand{\Pc}{\mathcal P}
\newcommand{\Vc}{\mathcal V}
\newcommand{\ps}{\pi^*}
\newcommand{\Reg}{\mathcal R}
\newcommand{\pa}{\mathcal P_{\rm A}}
\newcommand{\pd}{\mathcal P_{\rm D}}
\newcommand{\pe}{\mathcal P_{\varepsilon}}
\newcommand{\hf}{\widehat f}
\newcommand{\hp}{\widehat p}
\newcommand{\hphi}{\widehat\phi}
\newcommand{\sign}{\operatorname{sign}}

\newcommand{\argmax}{\operatorname*{arg\,max}}
\newcommand{\argmin}{\operatorname*{arg\,min}}
\newcommand{\mn}{\mathfrak R}
\newcommand{\mt}{\mathfrak M}
\newcommand{\eps}{\varepsilon}
\newcommand{\tht}{\widehat\theta}

\newcommand{\algfont}{\small\renewcommand{\baselinestretch}{1.25}\selectfont}
\newenvironment{steps}{\begin{enumerate}[leftmargin=1.7em,nosep]}{\end{enumerate}}
\newcommand{\tabfont}{\small\renewcommand{\arraystretch}{1.16}\renewcommand{\baselinestretch}{1}\selectfont}
\newcommand{\mytitle}{Semi-Supervised Policy Learning with~Surrogate~Outcomes}
\makeatletter
\let\inputrows\@@input
\makeatother
\renewcommand{\baselinestretch}{1.8}\normalsize
\allowdisplaybreaks[2]
\hypersetup{pdftitle={Semi-Supervised Policy Learning with Surrogate Outcomes}}
\hypersetup{pdfauthor={Yiyan Huang, Yile Jiang, and Xing Yan}}
\begin{document}
\begin{center}
{\LARGE\bfseries \mytitle\par}
\smallskip
{\large Yiyan Huang\textsuperscript{1}, Yile Jiang\textsuperscript{2}, and Xing Yan\textsuperscript{3,*}\par}
{\renewcommand{\baselinestretch}{1.15}\footnotesize \textsuperscript{1}School of Computing and Information Technology, Great Bay University, Dongguan 523808, China\par
\textsuperscript{2}Qiuzhen College, Tsinghua University, Beijing 100084, China\par
\textsuperscript{3}Beijing Institute of Mathematical Sciences and Applications, Beijing 101408, China\par}
\end{center}
{\renewcommand{\thefootnote}{\ensuremath{\ast}}
\footnotetext[1]{\small Correspondence to Xing Yan, \href{mailto:yanxing@bimsa.cn}{yanxing@bimsa.cn}.}}
\begin{abstract}
We study semi-supervised policy learning in randomized experiments. With a surrogate outcome observed for everyone and the primary outcome verified only for a random subsample, we ask how many verifications are needed to attain a given expected welfare loss. We derive matching minimax bounds showing that additional surrogate records can reduce the verification sample size for policy learning without improving the rate for estimating the conditional average treatment effect on the primary outcome. Such savings can arise when the optimal rule compares the treatment effect on the surrogate outcome with a threshold determined by a few covariates and when mistakes near that threshold incur little loss. Regression on the estimated surrogate conditional means in each arm can yield further savings when those means accurately predict effect sizes, but misspecification can shift the fitted threshold. We therefore propose prediction-powered offline policy learning (PPOL), which uses held-out verified outcomes to choose between regression and direct welfare maximization. PPOL attains the better of the two rates for welfare loss up to a logarithmic factor that is sometimes unavoidable. We illustrate these results in simulations and applications to advertising and video recommendation.
\end{abstract}

\section{Introduction}
A treatment rule determines whether to treat an individual on the basis of pretreatment characteristics, with the goal of maximizing the welfare delivered to future individuals \citep{manski,kitagawa}. Learning such a rule from an experiment typically requires observing the primary outcome, yet in many settings this outcome is more costly to observe than a surrogate outcome \citep{sonabend,yang}. An advertiser, for example, can routinely record whether customers visit a website, whereas verifying whether a purchase occurred may require costly record linkage across platforms.

This difference in observation costs motivates the following problem in semi-supervised policy learning. In a randomized experiment, let $X$ denote $d$ pretreatment characteristics, $A$ the binary treatment assignment, $S$ the surrogate outcome, and $Y$ the primary outcome. We observe $(X,A,S)$ for all $N$ individuals but verify $Y$ only for a random subsample of size $n$. We study when and by how much the $N-n$ unverified records can reduce the verification sample size $n$ needed to attain a given expected welfare loss.

Given $X=x$, let $f(x)$ and $\tau(x)$ denote the conditional average treatment effects (CATEs) on $S$ and $Y$, respectively, where $Y$ in the treatment arm is net of any known treatment cost $c$. To relate the two effects, suppose that
\begin{equation}\label{introrel}
 \tau(x)=a(x)\{f(x)-t(z)\},\qquad 0<a(x)\le 1,
\end{equation}
where the multiplier $a(x)$ may depend on all $d$ covariates, while the threshold $t(z)$ depends on $m$ prespecified coordinates $z$ of $x$. Because $a(x)>0$, the optimal decision depends only on whether $f(x)$ exceeds $t(z)$.

Since a wrong decision at $x$ incurs a welfare loss of $|\tau(x)|$, the bound $a(x)\le 1$ in \eqref{introrel} ensures that mistakes near the threshold cost little. To see why this bound matters, set $t=0$ and drop the upper bound on $a(x)$. The two effects have the same sign, so treating whenever $f(x)>0$ is then optimal for $Y$ \citep{yang,xu}. Yet $|f(x)|$ can be arbitrarily small where $|\tau(x)|$ is large, making the sign of $f(x)$ difficult to learn precisely where a mistake is costly. Section~\ref{sec:sep} shows that even when the two optimal rules coincide, the required order of $n$ need not decrease. Under \eqref{introrel}, even if $f$ were known, estimating $\tau$ could still require learning how $a$ varies with all $d$ covariates. For treatment choice, however, we can estimate $f$ from the surrogate records and learn only the threshold $t$ from verified outcomes.

Our first contribution is to show that additional surrogate records can reduce the verification sample size for policy learning without improving the minimax rate for estimating the CATE on $Y$ under integrated squared error. We establish matching upper and lower bounds on the minimax risks of both tasks over the same class of randomized experiments. For example, suppose that the threshold depends on just one of six covariates. Under the smoothness and margin conditions of Section~\ref{sec:sep}, attaining an expected welfare loss of order $\delta$ requires a total sample size $N$ of order $\delta^{-4}$. With the surrogate outcome observed for everyone, the required order of $n$ falls from $\delta^{-4}$ under full verification to $\delta^{-2}$ under partial verification.

Our second contribution is to quantify how much further regression on the estimated surrogate conditional means can reduce the verification sample size and how this gain depends on model misspecification. In the same six-dimensional example, a correctly specified regression can reduce the required order of $n$ from $\delta^{-2}$ to $\delta^{-3/2}$ under the conditions of Section~\ref{sec:method}. A regression that fits effect sizes well can nevertheless shift the decision threshold. Direct welfare maximization does not require modeling effect sizes and can yield a better rule in this case.

Our third contribution is to develop prediction-powered offline policy learning (PPOL), which uses held-out verified outcomes to choose between the two approaches. We show that PPOL attains the better of the two rates for welfare loss up to a possible logarithmic factor and establish when this factor is unavoidable (Section~\ref{sec:select}).

\noindent\textbf{Related work.}
One approach to treatment choice estimates the CATE and treats individuals for whom the estimate is positive \citep{nie,fp}. Another maximizes empirical welfare over a class of rules \citep{kitagawa}, for example by weighted classification \citep{zhao} or with a doubly robust welfare estimator \citep{zhang}. Bounds on welfare loss relative to the best rule in a given class depend on its complexity \citep{athey}. Here the class depends on the data because we fit a threshold to an estimate of $f$.

Surrogate outcomes can improve estimation of average treatment effects \citep{index,kallus}. An average effect alone does not determine whom to treat. Semi-supervised methods use unlabeled records to estimate treatment rules \citep{gunn,lizhang} and surrogate outcomes to learn and evaluate dynamic treatment regimes \citep{sonabend}. We compare the minimax risks of learning a treatment rule and estimating the CATE from the same records.

Prediction-powered inference uses labeled data to correct prediction errors \citep{angel}. In nonparametric regression, \citet{su} use labeled data to calibrate pseudo-labels and derive minimax risk bounds. For treatment choice, we predict the surrogate outcome in each treatment arm using pretreatment characteristics alone. These predictions are available at the time of treatment choice, whereas the observed surrogate can help impute missing primary outcomes during training \citep{sonabend,yang}.

In transfer learning for classification, source and target problems can share optimal decisions under a relative signal condition \citep{cai}, or their regression functions can be linked by transformations within tree leaves \citep{reeve}. In \eqref{introrel}, individuals with the same primary effect and threshold can have different surrogate effects. Conversely, with $f$ and $t$ fixed, the primary effect can vary with all $d$ covariates through $a(x)$ without changing the optimal rule.

\noindent\textbf{Notation.} For positive sequences, $a_n\lesssim b_n$ means $a_n\le Cb_n$ for a constant independent of the sample sizes, and $a_n\asymp b_n$ means that both inequalities hold. We use $\|\cdot\|$ for the Euclidean norm, $u_+=\max(u,0)$ and $\Hc_j(s,L)$ for functions on $[0,1]^j$ bounded in norm by $L$ with $\|g(x)-g(x')\|\le L\|x-x'\|^s$. The class $\Hc_0$ consists of constants. All dimensions are fixed.

\section{Minimax Rates under Partial Verification}\label{sec:sep}
\subsection{The Experiment and the Two Learning Tasks}
Consider a randomized experiment in which each individual has pretreatment characteristics $X\in[0,1]^d$ and treatment assignment $A\in\{0,1\}$. Let $S(a)$ and $Y(a)$ denote the potential surrogate and primary outcomes under treatment $a$, respectively, where $Y(1)$ is defined net of any known treatment cost $c$. We observe the surrogate outcome $S=S(A)$ for all $N$ individuals, whereas the primary outcome $Y=Y(A)$ is observed only for the $n$ individuals selected for verification.

\begin{assumption}\label{as:design}
The $N$ observations are independent copies of $(X,A,S,Y)$. Independently of their values, $n$ of the $N$ observations are sampled without replacement for verification. Treatment is assigned independently of the covariates and potential responses with probability $1/2$. The covariates are uniform on $[0,1]^d$ and $|S|,|Y|\le 1$.
\end{assumption}

By exchangeability, we can index the verified records first and write the observed data as
\begin{equation}\label{obs}
 \{(X_i,A_i,S_i,Y_i)\}_{i=1}^n,\qquad
 \{(X_i,A_i,S_i)\}_{i=n+1}^N.
\end{equation}
The two outcomes may be dependent within each treatment arm.

Write $p_a(x)=\E\{S(a)\mid X=x\}$ and $\mu_a(x)=\E\{Y(a)\mid X=x\}$. The CATEs on the surrogate and primary outcomes are $f=p_1-p_0$ and $\tau=\mu_1-\mu_0$, respectively. A treatment rule, or policy, is a measurable function $\pi\colon[0,1]^d\to\{0,1\}$. Its value is the expected welfare $\Vc(\pi)=\E\{Y(\pi(X))\}$. Since the gain over treating no one is $\Vc(\pi)-\Vc(0)=\E\{\pi(X)\tau(X)\}$, an optimal rule and the regret of any rule $\pi$ are given by
\begin{equation}\label{reg}
 \ps(x)=\ind\{\tau(x)>0\},\qquad
 \Reg(\pi)=\E[|\tau(X)|\ind\{\pi(X)\ne\ps(X)\}].
\end{equation}
We evaluate a fitted rule on a new individual drawn independently of the training data, observing only $X$ when the treatment decision is made.

For a class $\Pc$ of distributions satisfying Assumption~\ref{as:design}, define the minimax risks for learning a treatment rule and estimating the CATE on the primary outcome, respectively, by
\begin{align}
 \mn_{n,N}(\Pc)&=\inf_{\widehat\pi}\sup_{P\in\Pc}\E_P\Reg(\widehat\pi),\nonumber\\
 \mt_{n,N}(\Pc)&=\inf_{\widehat\tau}\sup_{P\in\Pc}
  \E_P\int\{\widehat\tau(x)-\tau(x)\}^2\,dP_X(x).\label{targets}
\end{align}
Both infima are taken over procedures that may use all the data in \eqref{obs}. The outer expectations average over the data used for fitting. To isolate the contribution of additional surrogate records, we study how each risk changes as $N$ increases with $n$ fixed.

If $S$ is an independent fair coin, the unverified records can be simulated under Assumption~\ref{as:design} and cannot reduce either risk. If $f=\tau$ is known to hold, all $N$ surrogate records can inform both tasks. Between these extremes, the two outcomes may lead to the same optimal rule even when their treatment effects differ in magnitude.

\subsection{Why Agreement in Sign Is Insufficient}\label{sec:common}
Let $Z$ consist of $m$ prespecified coordinates of $X$, where $0\le m<d$. We call these $m$ covariates the calibration variables. Suppose that $p_0,p_1,\tau\in\Hc_d(1,L)$ and $P\{|\tau(X)|\le s\}\le Ls$ for $s>0$. This linear margin condition limits the proportion of individuals with a CATE close to zero \citep{audibert,qian}. For $t\in\Hc_m(1,L)$, write $q(x)=f(x)-t(z)$, where $m=0$ corresponds to a constant threshold.

Let $\Pc_{\rm sign}$ contain all laws satisfying Assumption~\ref{as:design} and the preceding smoothness and margin conditions for which $\sign(\tau)=\sign(q)$ for some such $t$, with $\sign(0)=0$. If $f$ and $t$ were known, treating whenever $f(x)>t(z)$ would be optimal. Even with $t$ known, however, $f(x)$ can lie arbitrarily close to the threshold where a wrong decision is costly.

\begin{proposition}\label{prop:sign}
For sufficiently large fixed $L$ and all $1\le n\le N$,
\[
 \mn_{n,N}(\Pc_{\rm sign})\asymp n^{-2/(d+2)} .
\]
The same rate holds when the threshold is known to be zero.
\end{proposition}
\noindent To see why the lower bound holds, set $t=0$ and take $f=\lambda\tau$ with $\lambda=\sqrt{n/N}$. The two optimal rules coincide, so the optimal surrogate rule incurs zero welfare loss under the population criterion of \citet{xu}. However, changes in $\tau$ are scaled by $\lambda$ in $f$, and in the information bound in Section~S1.4 the $N$ surrogate outcomes enter through $N\lambda^2=n$. Attaining expected regret at most $\delta$ uniformly over $\Pc_{\rm sign}$ therefore still requires order $\delta^{-(d+2)/2}$ verifications, however large $N$ is.

\subsection{Learning a Treatment Threshold}\label{sec:threshold}
A small error in estimating $f$ can cause a large welfare loss in Proposition~\ref{prop:sign} because $|\tau|$ can be large relative to $|q|$. To limit the loss from such errors, let $\Pc_{\rm L}$ retain the sampling and smoothness conditions above and require, for some $t\in\Hc_m(1,L)$,
\begin{equation}\label{common}
 q(x)\tau(x)\ge0,\qquad |\tau(x)|\le |q(x)|,\qquad
 P\{|\tau(X)|\le s\}\le Ls,\quad s>0.
\end{equation}
The first two inequalities ensure that treating when $q>0$ is optimal and bound the loss $|\tau(x)|$ from a wrong decision by the distance $|q(x)|=|f(x)-t(z)|$ to the threshold. The margin condition applies to the population as a whole rather than conditionally on each $z$. When $f=t$, we have $\tau=0$, as in \eqref{introrel}.

We first estimate $f$ from surrogate outcomes and then use verified outcomes to locate the threshold. We reserve $N_S\asymp N$ records for the first step, leaving order $n$ verified records for the second. For example, we may use the last $\lfloor N/2\rfloor$ records in \eqref{obs} to estimate $f$. Partitioning $[0,1]^d$ into a regular grid of histogram cells, we average $S$ separately by treatment arm within each cell to form $\hp_1$ and $\hp_0$, using zero for an empty cell in either arm, and set $\hf=\hp_1-\hp_0$.

For each remaining verified observation, we compute the doubly robust score
\begin{align}
 W_i={}&\widehat\mu_1(X_i)-\widehat\mu_0(X_i)
 +2A_i\{Y_i-\widehat\mu_1(X_i)\}\nonumber\\
 &-2(1-A_i)\{Y_i-\widehat\mu_0(X_i)\}.\label{score}
\end{align}
To construct $W_i$, we partition the remaining verified observations into a fixed number of folds of nearly equal size independently of the data, fit $\widehat\mu_a$ outside the fold containing $i$, and clip the fitted values to $[-1,1]$. Setting both fits to zero gives inverse probability weighting, and Section~S2.1 extends this score to unequal known assignment probabilities. Conditional on the data used to fit $\widehat\mu_0$ and $\widehat\mu_1$, randomization gives $\E(W_i\mid X_i)=\tau(X_i)$.

To estimate a threshold that varies with $z$, we partition each coordinate of $Z$ into $k$ equal intervals, where $k$ is the grid resolution. For each grid node $u$, let $C_u$ be the union of the grid cubes that share $u$ as a vertex and let $H_u$ denote the multilinear interpolation weight
\begin{equation}\label{hat}
 H_u(z)=\prod_{j=1}^m(1-k|z_j-u_j|)_+ .
\end{equation}
The weights are nonnegative and sum to one. For $m=0$, we use a single node with weight one. At each node, we choose the threshold that maximizes empirical welfare on $C_u$. Interpolating these thresholds gives a continuous function of $z$.

\begin{algorithm}[!htbp]
\caption{Learning a treatment threshold}\label{alg:dir}
\algfont
\textbf{Input:} Estimated treatment effect on the surrogate outcome $\hf$, scores $W_i$ from verified outcomes, calibration variables $Z$ and resolution $k$.
\begin{steps}
\item At each node $u$, sort the observations with $Z_i\in C_u$ in increasing order of $\hf(X_i)$. Sum the scores for observations tied at the same value of $\hf(X_i)$.
\item Compute the cumulative sums of the scores, starting at zero. Choose $\widehat t_u$ in the gap following the first minimum of these cumulative sums, allowing for both exterior gaps. If $C_u$ contains no observations, set $\widehat t_u=0$.
\item Set $\widehat t(z)=\sum_u H_u(z)\widehat t_u$.
\end{steps}
\textbf{Output:} $\widehat\pi_{\rm D}(x)=\ind\{\hf(x)>\widehat t(z)\}$.
\end{algorithm}

At each node, minimizing the sum of scores below the threshold in Step~2 maximizes the sum above it, since the total is fixed. We use the midpoint of an interior gap between consecutive values of $\hf(X_i)$ and a value just outside the observed range for an exterior gap. Each observation belongs to at most $2^m$ neighborhoods almost surely, so sorting costs $O(n\log n)$ for fixed $m$.

On an independent validation sample $\mathcal I_v$ of size $n_v$, we use the scores in \eqref{score} to estimate the welfare difference between two fitted rules by the paired comparison \citep{athey}
\[
 \widehat\Vc(\pi_b)-\widehat\Vc(\pi_a)=
 \frac{1}{n_v}\sum_{i\in\mathcal I_v}W_i\{\pi_b(X_i)-\pi_a(X_i)\}.
\]
Only individuals for whom the two rules recommend different treatments contribute to this sum. In Section~\ref{sec:select}, we use the extent of this disagreement to determine how much evidence we require to replace one rule by another.

\subsection{Treatment Choice and Effect Estimation}\label{sec:budget}

\begin{theorem}\label{th:sep}
For sufficiently large fixed $L$ and $1\le n\le N$,
\begin{equation}\label{eq:sep}
 \mn_{n,N}(\Pc_{\rm L})\asymp n^{-2/(m+3)}+N^{-2/(d+2)},\qquad
 \mt_{n,N}(\Pc_{\rm L})\asymp n^{-2/(d+2)} .
\end{equation}
Algorithm~\ref{alg:dir} attains the first rate with the sample split of Section~\ref{sec:threshold}, arm-specific histograms of width of order $N^{-1/(d+2)}$ and $k\asymp n^{1/(m+3)}$. A histogram regression of $2(2A-1)Y$ on $X$ with cell width of order $n^{-1/(d+2)}$ using the verified observations attains the second rate.
\end{theorem}
\noindent Sections S1.2--S1.3 and S2.1--S2.4 give the lower and upper bounds, respectively.

For a given regret target, $d$ governs the required order of the total sample size $N$, while $m$ governs that of the verification sample size $n$. Once $f$ is known, learning the optimal rule requires only locating the threshold in $m$ dimensions. For CATE estimation, however, the required order of $n$ still depends on $d$. Even with the distribution of $(X,A,S)$ and the optimal rule fixed, the magnitude of $\tau$ away from zero can vary with all $d$ covariates, and only verified outcomes reveal this variation.

With full verification, $N=n$ and the second term in the regret rate is at least as large as the first. For a target expected regret $\delta$ tending to zero, the required sample sizes are therefore, up to constant factors,
\begin{equation}\label{budgets}
\begin{array}{c|cc}
 & \text{Verified outcomes }n & \text{Total records }N\\ \hline
 \text{All outcomes verified}&\delta^{-(d+2)/2}&\delta^{-(d+2)/2}\\
 \text{Partial verification}&\delta^{-(m+3)/2}&\delta^{-(d+2)/2}.
\end{array}
\end{equation}
For fixed $n$, the two terms in \eqref{eq:sep} balance at $N\asymp n^{(d+2)/(m+3)}$.

Partial verification therefore reduces the required order of $n$ precisely when $m<d-1$, whereas the minimax risk for estimating the CATE remains of order $n^{-2/(d+2)}$ for every $N\ge n$. Under \eqref{common}, however, a shift in the threshold can leave the outcome distribution unchanged away from the decision boundary. Section~\ref{sec:method} shows when verified outcomes far from the decision boundary can help locate the threshold and further reduce the required order of $n$.

\section{Using Information about Effect Size}\label{sec:method}
\subsection{What the Surrogate Means Reveal about Effect Size}\label{sec:vc}
When we compare two fixed threshold rules on the validation sample, only observations on which the rules disagree contribute to the estimated welfare difference (Section~\ref{sec:threshold}). When fitting a regression, we can also use verified outcomes from individuals in the training sample for whom the two rules agree. In the advertising example, let $r_a(x)$ be the probability of a purchase among visitors with $X=x$ in arm $a$, defined arbitrarily when $p_a(x)=0$. If a purchase requires a visit, the net treatment effect is
\[
 \tau(x)=-c+r_1(x)p_1(x)-r_0(x)p_0(x).
\]
When $r_a(x)=r_a(z)$, the net treatment effect at each $z$ is an affine function of the two visit probabilities. The decision boundary is determined by where this function equals zero. If $r_0$ and $r_1$ vary smoothly with $z$, we can fit this function by local regression using verified outcomes from customers with similar values of $Z$. Even customers far from the decision boundary can contribute to this fit and thereby help locate the boundary. More generally, individuals with the same pair of surrogate conditional means may require different treatment decisions at different values of $z$ (Section~S4.4).

We therefore allow the coefficients of the decision function to vary with $z$, writing
\begin{equation}\label{q}
 \phi(x)=(1,p_1(x),-p_0(x))^\top,\qquad
 q(x)=\theta(z)^\top\phi(x).
\end{equation}
As before, $Z$ consists of $m$ prespecified covariates of $X$ ($0\le m<d$), with $m=0$ giving constant coefficients. In the advertising example with $r_a(x)=r_a(z)$, we have $\theta(z)=(-c,r_1(z),r_0(z))^\top$, whereas setting $\theta(z)=(-t(z),1,1)^\top$ recovers the threshold form $q(x)=f(x)-t(z)$ of Section~\ref{sec:sep}. The coefficients of $p_1$ and $-p_0$ in \eqref{q} may each be zero. We impose smoothness on $\theta$, $p_0$, and $p_1$ without requiring $\tau$ itself to be smooth.

\begin{assumption}\label{as:margin}
For $0<\beta,\rho\le1$ and $0\le\alpha\le1$, the surrogate conditional means $p_0$ and $p_1$ belong to $\Hc_d(\beta,L)$, the coefficient vector $\theta$ belongs to $\Hc_m(\rho,L)$, and $P\{|\tau(X)|\le s\}\le Ls^\alpha$ for $s>0$.
\end{assumption}

We consider three relationships between $q$ and $\tau$. Under \emph{exact calibration}, $\tau=q$. Under \emph{direction calibration},
\begin{equation}\label{direction}
 q\tau\ge0,\qquad |\tau|\le L|q|,
\end{equation}
so a small $|q|$ implies a small $|\tau|$. Under \emph{approximate calibration}, $q$ satisfies both \eqref{direction} and $\|\tau-q\|_\infty\le\eps$, so $\eps$ bounds the error in effect size while \eqref{direction} ensures that treating when $q>0$ is optimal. All three conditions restrict the contrast $\tau=\mu_1-\mu_0$ without specifying separate models for the two conditional means.

Under \eqref{direction}, suppose $\widetilde q$ approximates $q$ and we treat when $\widetilde q(x)>0$. At any $x$ with $\tau(x)\ne0$, a wrong decision requires $|\widetilde q(x)-q(x)|\ge |q(x)|\ge |\tau(x)|/L$, which gives
\begin{equation}\label{general}
 \Reg(\ind\{\widetilde q>0\})\le
 \E\big[|\tau(X)|\ind\{|\tau(X)|\le L|\widetilde q(X)-q(X)|\}\big].
\end{equation}
For instance, a uniform error of size $s$ can change the decision only where $|\tau|\le Ls$, so the margin condition in Assumption~\ref{as:margin} bounds the regret by a constant times $s^{1+\alpha}$.

\subsection{Fitting by Regression or Direct Welfare Maximization}\label{sec:fits}
The regression rule and the direct rule both use the scores $W_i$ and the estimated feature vector $\hphi=(1,\hp_1,-\hp_0)^\top$. Both methods construct neighborhoods as in Section~\ref{sec:threshold}, possibly at different resolutions. Regression fits the scores by least squares, whereas direct welfare maximization uses them to compare treatment decisions.

\noindent\textbf{Regression.}
Under exact calibration, $\E(W_i\mid X_i)=\theta(Z_i)^\top\phi(X_i)$, which motivates fitting $W_i$ on $\hphi(X_i)$ by local least squares (Algorithm~\ref{alg:aff}).

\begin{algorithm}[!htbp]
\caption{Varying-coefficient calibration}\label{alg:aff}
\algfont
\textbf{Input:} Estimated feature vector $\hphi$, scores $W_i$ from verified outcomes, calibration variables $Z$, resolution $k$ and radius $L$.
\begin{steps}
\item For each node $u$ compute
\[
 \tht_u\in\argmin_{\|b\|\le L}
    \sum_{i:Z_i\in C_u}\{W_i-b^\top\hphi(X_i)\}^2 .
\]
Among the minimizers, choose the one with smallest norm. For an empty neighborhood, set $\tht_u=0$.
\item Set $\widehat q_{\rm A}(x)=\sum_u H_u(z)\tht_u^\top\hphi(x)$.
\end{steps}
\textbf{Output:} $\widehat\pi_{\rm A}(x)=\ind\{\widehat q_{\rm A}(x)>0\}$.
\end{algorithm}

Section~S2.2 gives the solution and bounds prediction error even for singular designs.

\begin{figure}[!htbp]
\centering
\includegraphics[width=.98\linewidth]{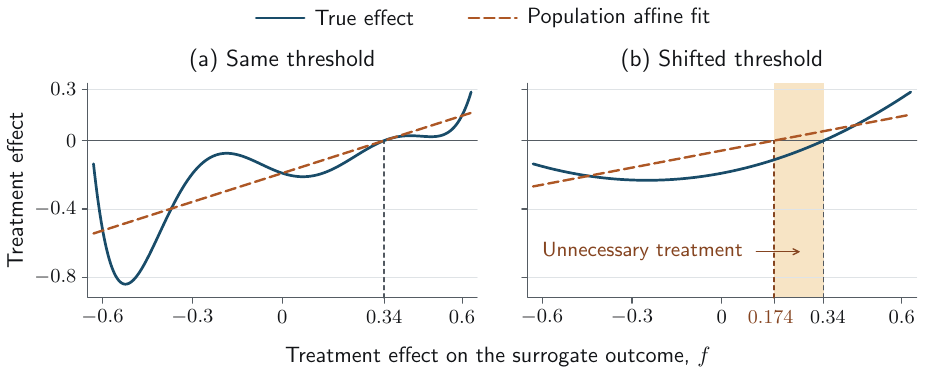}
\caption{Net treatment effect and population affine fit at $Z=0$ (Section~S4.5). In (b), the fitted threshold is $0.174$ instead of $0.34$. Shading marks unnecessary treatment.}
\label{fig:idea}
\end{figure}

\noindent\textbf{Direct welfare maximization.}
A better fit to effect sizes can lead to worse treatment decisions. The two populations in Figure~\ref{fig:idea} share the same optimal rule. In (a), the population affine fit crosses zero at the true threshold for every $Z$. In (b), the fit has smaller integrated squared error but shifts the threshold to the left at $Z=0$. By continuity, the fitted rule also recommends unnecessary treatment for some individuals with $Z$ near zero and thus incurs positive regret.

To avoid modeling effect sizes, we maximize empirical welfare separately at each node $u$, summing $W_i$ over training observations with $Z_i\in C_u$ for which the candidate rule recommends treatment. Algorithm~\ref{alg:dir} does this for a threshold on $\hf$. To allow different weights on $\hp_1$ and $\hp_0$, we search over linear functions at each node,
\begin{equation}\label{full}
 \widehat b_u\in\argmax_{\|b\|\le 1}
 \sum_{i:Z_i\in C_u} W_i\ind\{b^\top\hphi(X_i)>0\}.
\end{equation}
For this more general fit, the direct rule $\widehat\pi_{\rm D}$ treats an individual with characteristics $x$ if and only if $\sum_u H_u(z)\widehat b_u^\top\hphi(x)>0$. Multiplying the fitted vector at one node by a positive constant preserves the treatment decisions at that node but may change the sign of the interpolated function. The regret bound in Theorem~\ref{th:upper} nevertheless holds for any measurable choice of maximizers.

Because the interpolation weights are nonnegative and sum to one, an incorrect decision after interpolation requires at least one node with positive weight to give the wrong decision. Grouping the nodes by the parity of their grid indices gives $2^m$ groups. Within each group, the neighborhoods partition the space up to boundaries of probability zero. The local maximizers therefore yield an empirical welfare maximizer over the corresponding class of piecewise rules. Sections~S2.3--S2.4 bound the regret of the interpolated rule by the sum of the regrets of these $2^m$ rules, without imposing a separate margin condition on each neighborhood.

\subsection{How Calibration Affects the Required Sample Size}\label{sec:rates}
Our regret bound for the regression rule requires an additional condition on the local regression design. For combinations of $p_1(x)$ and $p_0(x)$ that are rare near $z$, the fitted effect may be inaccurate, and even a small error can change the treatment decision when $|\tau(x)|$ is small. For a node neighborhood $C=C_u$ from Section~\ref{sec:threshold}, define
\[
 G_C=\E\{\phi(X)\phi(X)^\top\mid Z\in C\},\qquad
 \ell_C(x)=\{\phi(x)^\top G_C^\dagger\phi(x)\}^{1/2},
\]
where the dagger denotes the Moore--Penrose inverse and $\ell_C(x)$ measures leverage in $C$. At resolution $k$, let $\ell_k(x)=\max_{u:H_u(z)>0}\ell_{C_u}(x)$ be the largest leverage over nodes with positive interpolation weight at $z$.

\begin{assumption}\label{as:lev}
For some $r\ge2$ with $r>1+\alpha$, and some $s_*>0$,
\[
 \sup_{k=1,2,4,\ldots}
 \E[(1+\ell_k(X))^r\ind\{|\tau(X)|\le s\}]\le Ls^\alpha,
 \qquad 0<s\le s_*.
\]
\end{assumption}

Assumption~\ref{as:lev} bounds the contribution of observations near the decision boundary to the $r$th moment of leverage. Under Assumption~\ref{as:margin}, a uniform bound $\lambda_{\min}(G_C)\ge c_0>0$ over all node neighborhoods $C$ suffices, possibly with a larger $L$. Assumption~\ref{as:lev} can also hold when $G_C$ is singular (Section~S2.2).

Let $\pd$ be the class defined by Assumptions~\ref{as:design} and \ref{as:margin} and \eqref{direction}. Denote by $\pe$ the subclass satisfying approximate calibration and Assumption~\ref{as:lev}, and let $\pa=\mathcal P_0$. Apart from $\eps$, we take the class parameters, including $r$ and $s_*$, to be fixed, with $L$ sufficiently large and $s_*$ sufficiently small.

To separate the contributions of the $n$ verified outcomes and the $N$ surrogate outcomes to regret, write
\begin{equation}\label{rates}
 A_m=n^{-\frac{\rho(1+\alpha)}{2\rho+m}},\qquad
 D_m=n^{-\frac{\rho(1+\alpha)}{\rho(2+\alpha)+m}},\qquad
 B_N=N^{-\frac{\beta(1+\alpha)}{2\beta+d}} .
\end{equation}
The terms $A_m$ and $D_m$ describe how regret depends on the verification sample size $n$ under exact and direction calibration, respectively. For $\alpha>0$, $A_m$ decreases faster than $D_m$ as $n$ grows, whereas the two terms coincide when $\alpha=0$. The term $B_N$ is common to both rates and reflects uncertainty about $p_0$ and $p_1$.

\begin{theorem}\label{th:general}
For specified calibration variables, the minimax regrets satisfy
\begin{align}
 \mn_{n,N}(\pa)&\gtrsim B_N+A_m,\nonumber\\
 \mn_{n,N}(\pd)&\gtrsim B_N+D_m,\label{minrates}\\
 \mn_{n,N}(\pe)&\gtrsim B_N+A_m+\min\{\eps^{1+\alpha},D_m\}.\nonumber
\end{align}
All three statements continue to hold for the threshold form $q=f-t(z)$.
\end{theorem}
\noindent More surrogate observations can reduce $B_N$ but cannot resolve uncertainty about calibration (Section~S1.2). The next theorem gives matching upper bounds.

\begin{theorem}\label{th:upper}
Use the split in Section~\ref{sec:threshold} and bounded estimators $\hp_0$ and $\hp_1$ of $p_0$ and $p_1$ satisfying
\[
 \max_{a=0,1}\sup_x\|\hp_a(x)-p_a(x)\|_{L_r({\rm data})}
 \lesssim N^{-\beta/(2\beta+d)}
\]
uniformly over the class. Take $r\ge2$ with $r>1+\alpha$, using the exponent of Assumption~\ref{as:lev} for the regression fit. At dyadic resolutions of orders
\[
 k_{\rm A}\asymp n^{1/(2\rho+m)},\qquad
 k_{\rm D}\asymp n^{1/\{\rho(2+\alpha)+m\}},
\]
the regression and direct rules of Section~\ref{sec:fits} satisfy
\begin{align}
 \sup_{P\in\pe}\E_P\Reg(\widehat\pi_{\rm A})
 &\lesssim B_N+A_m+\eps^{1+\alpha},\nonumber\\
 \sup_{P\in\pd}\E_P\Reg(\widehat\pi_{\rm D})
 &\lesssim B_N+D_m.\label{upper}
\end{align}
For $m=0$ use constant coefficients. For the threshold form, Algorithm~\ref{alg:dir} attains the second bound. Only the regression bound requires Assumption~\ref{as:lev}.
\end{theorem}
\noindent Sections~S2.1--S2.4 give the proof. When the calibration variables, the exponents $\alpha,\beta,\rho$, and the approximation bound $\eps$ are known, choosing the rule with the smaller applicable bound in \eqref{upper} attains the corresponding rate in \eqref{minrates}.

The histograms in Section~\ref{sec:threshold} with cell width of order $N^{-1/(2\beta+d)}$ satisfy the pointwise $L_r$ error condition in Theorem~\ref{th:upper} (Section~S2.1).

For $\alpha=\beta=\rho=1$ and specified calibration variables, take $N\asymp\delta^{-(d+2)/2}$ as in \eqref{budgets}. To attain expected regret of order $\delta$, we need order $\delta^{-(m+3)/2}$ verifications under direction calibration and order $\delta^{-(m+2)/2}$ under exact calibration with Assumption~\ref{as:lev}. The ratio of the verification sample size under exact calibration to that under direction calibration is therefore of order $\sqrt{\delta}$ for every $m$. At $m=d-1$, direction calibration gives the same order of $n$ as full verification, whereas exact calibration reduces the required order of $n$ to $\delta^{-(d+1)/2}$.

The last two constructions in Section~S1.2 hold $f$ fixed and vary the threshold. Under exact calibration, a change in the threshold changes the treatment effect throughout the affected neighborhood, so verified outcomes far from the decision boundary help locate the threshold. Under direction calibration, by contrast, the treatment effect may change only within a narrow band around the threshold, where the fraction of individuals can shrink to zero for $\alpha>0$.

Under exact calibration, $p_0$, $p_1$ and the calibration coefficients determine the CATE, so regression can also improve its estimation (Section~S2.2).

\begin{corollary}\label{cor:given}
If the learner knows the true $p_0$ and $p_1$ for each admissible law, the minimax regret rates in \eqref{minrates} hold without $B_N$.
\end{corollary}

\noindent Sections~S1.2 and~S2.4 give the proof.

For $k^m$ leaves in \citet[Theorem~1]{reeve}, balancing estimation error $(k^m/n)^{(1+\alpha)/(2+\alpha)}$ with approximation error of order $k^{-\rho(1+\alpha)}$ gives $D_m$ up to logarithmic factors. Our matching bounds for randomized experiments allow $a(x)$ in \eqref{introrel} to depend on all covariates.

Under approximate calibration, the term $\min\{\eps^{1+\alpha},D_m\}$ in \eqref{minrates} describes the transition between the two rates. For $\eps\lesssim n^{-\rho/(2\rho+m)}$, the minimax regret has the same order as under exact calibration. As $\eps$ increases beyond this scale, the additional term grows as $\eps^{1+\alpha}$ until $\eps$ reaches $n^{-\rho/\{\rho(2+\alpha)+m\}}$. Beyond this point, the direct rule attains the minimax rate. The intermediate range disappears when $\alpha=0$. When $B_N$ dominates, these differences do not change the overall rate.

\section{Choosing a Treatment Rule with Verified Outcomes}\label{sec:select}
\subsection{Comparing the Fitted Rules}\label{sec:validate}
The bounds in \eqref{upper} favor regression when $\eps$ is small, but we generally do not know how closely $q$ approximates $\tau$. Under exact calibration, verified outcomes from individuals far from the decision boundary help locate it, whereas under misspecification those same observations can shift the fitted threshold (Section~\ref{sec:expshift}). Direct welfare maximization avoids modeling effect sizes but can forgo the faster rate under exact calibration. To choose between the two approaches, PPOL uses held-out verified outcomes to compare the welfare of the fitted rules. We take $\alpha$ and $\beta$ as given and allow $\eps$, $\rho$, and the calibration variables to be unknown.

After estimating $p_0$ and $p_1$, we split the remaining verified observations into a training sample of size $n_t$ and a validation sample of size $n_v$, both of order $n$. To compute the training scores in \eqref{score}, we use cross-fitting within the training sample. To compute the validation scores, we estimate $\mu_0$ and $\mu_1$ on the training sample alone.

On the training sample, we fit both the regression rule and the direct rule with constant coefficients. For each prespecified candidate subset of $m>0$ covariates, we fit both rules at $k=1$ and at all dyadic resolutions satisfying $k^m\le n_t/\{8\log(e n_t)\}$. For $m=1$, we also include the dyadic resolution closest to $n_t^{1/3}$ on a logarithmic scale. We may add other rules fitted on the training sample provided the total number of candidates satisfies $J=O_d(\log(en))$.

On the validation sample $\mathcal I_v$, let $V_j=\sum_{i\in\mathcal I_v}W_i\pi_j(X_i)$ for each fitted rule $\pi_j$. The paired estimate of the welfare difference between $\pi_b$ and $\pi_a$ in Section~\ref{sec:threshold} is $(V_b-V_a)/n_v$. Let $K_{ab}$ count the validation observations on which the two rules disagree.

Ordinary validation selects the rule with the largest $V_j$. The cost of selecting among $J$ candidates \citep{mbakop} adds a term of order $\{\log(2J)/n\}^p$ to the regret bound, where $p=(1+\alpha)/(2+\alpha)$ (Section~S3.2). When $p_0$ and $p_1$ are estimated accurately, this term can exceed $R_0=A_0+B_N$, the regret rate of the regression rule under exact calibration with constant coefficients. When the selection term is sufficiently large relative to $R_0$, we take the regression rule with constant coefficients as our reference and require stronger evidence of a welfare gain before switching to another rule. To specify the threshold for switching rules and the regret bound in Theorem~\ref{th:adapt}, define
\begin{equation}\label{penalty}
 u=\{\log(n^{-p}/R_0)\}_+,\qquad T_n=\{(1+u)/n\}^p .
\end{equation}

Algorithm~\ref{alg:select} uses ordinary validation when $\{\log(2J)/n\}^p\le 20R_0$. Replacing $20$ by any fixed positive constant preserves the rates. When $\{\log(2J)/n\}^p>20R_0$, we divide the alternatives to the reference rule into two groups. The first group $G_1$ contains the direct rule with constant coefficients (a constant threshold when $q=f-t$) and, for each candidate subset of size one, the regression rule at the dyadic resolution closest to $n_t^{1/3}$ on the log scale. The second group $G_2$ contains all remaining alternatives.

\begin{algorithm}[!htbp]
\caption{Prediction-powered offline policy learning}\label{alg:select}
\algfont
\textbf{Input:} Verification sample size $n$, $J$ rules fitted on $n_t$ observations, $n_v$ validation scores with $|W_i|\le M_W$ for fixed $M_W$, $R_0$, $p$ and $u$.
\begin{steps}
\item If $\{\log(2J)/n\}^p\le 20R_0$, return the rule with the largest $V_j$.
\item Otherwise, set $a$ to the index of the reference rule.
\item Consider $G=G_1,G_2$ in turn, skipping empty groups. For each group, let $b$ maximize $V_j$ over $j\in G$. Replace $a$ by $b$ if
\[
 V_b-V_a>M_W\sqrt{2K_{ab}\{u+\log |G|\}} .
\]
\end{steps}
\textbf{Output:} The rule indexed by $a$ if Step 1 has not returned a rule.
\end{algorithm}

In Step~3, the threshold for switching rules depends on the number of disagreements $K_{ab}$ because only those observations contribute to $V_b-V_a$. When $R_0<n^{-p}$, the term $u$ raises the threshold to reduce the risk of replacing a good reference rule. By comparing $G_1$ first, we limit the choice of $\pi_a$ in the second comparison to the reference rule and the rules in $G_1$ (Section~S3.2).

\subsection{The Cost of Selection}\label{sec:cost}
\begin{theorem}\label{th:adapt}
Suppose the candidate subsets include the true subset. For fixed exponents and $\widehat\pi$ from Algorithm~\ref{alg:select}, we have, under the conditions of Theorem~\ref{th:upper},
\begin{align*}
 \sup_{P\in\pe}\E_P\Reg(\widehat\pi)
 &\lesssim
 \begin{cases}
 R_0+\min\{\eps^{1+\alpha},T_n\},&m=0,\\
 B_N+A_m+\min\{\eps^{1+\alpha},D_m\}+T_n,&m\ge1,
 \end{cases}\\*
 \sup_{P\in\pd}\E_P\Reg(\widehat\pi)&\lesssim B_N+D_m+T_n .
\end{align*}
When $q(x)=f(x)-t(z)$, Algorithm~\ref{alg:dir} suffices to fit the direct rules.
\end{theorem}
\noindent Sections~S3.1--S3.2 give the proof. Without knowing $\eps$, $\rho$, or the calibration variables, PPOL attains the smaller of the applicable regret bounds in \eqref{upper} up to a possible logarithmic factor. In the threshold model of Section~\ref{sec:sep}, the sample sizes in \eqref{budgets} give $n^{-p}\lesssim B_N\asymp\delta$, so $u$ remains bounded and $T_n\lesssim\delta$. If the candidate subsets include the true subset, the required verification sample size remains of the same order even when the calibration variables are unknown.

Even with constant coefficients ($m=0$), adapting to an unknown $\eps$ can entail a cost. For $0<\alpha\le1$, Proposition~S3.1 in Section~S3.3 shows that the bound on $\pe$ is sharp among rules that retain the rate $R_0$ under exact calibration with constant coefficients.

For $m\ge1$, the term $T_n$ in Theorem~\ref{th:adapt} is of smaller order than $D_m$, and also of smaller order than $A_m$ unless $\alpha=\rho=m=1$. In that case, $A_1=n^{-p}=n^{-2/3}$ and $k_{\rm A}\asymp n^{1/3}$. Algorithm~\ref{alg:select} includes the corresponding regression rules in $G_1$. For fixed $d$, this group contains only a bounded number of rules, so the cost of comparing them in Step~3 is at most of order $T_n$. Under exact calibration, we may know which covariate the coefficients could depend on but still have to determine whether they vary at all. Theorem~\ref{th:cost} shows that retaining the rate $R_0$ for constant coefficients can then entail a cost of order $T_n$.

\begin{theorem}\label{th:cost}
Let $\alpha=\rho=1$, $d\ge2$, and fix one possible calibration variable. Under exact calibration, suppose a policy has maximum expected regret at most $C_*R_0$ for constant coefficients. Then its maximum expected regret for coefficients varying only with that variable is at least
\[
 c_1\left[B_N+\{(1+u)/n\}^{2/3}\right]
\]
for a constant $c_1>0$ depending on $C_*$ and the class constants. The assertion holds even for $q=f-t(z)$ with uniformly nonsingular conditional design matrices.
\end{theorem}
\noindent If $B_N\lesssim n^{-1}$, the optimal rate when coefficients may vary with one coordinate is $n^{-2/3}$, whereas requiring the rate $n^{-1}$ for constant coefficients slows the best attainable rate for varying coefficients to $(\log n/n)^{2/3}$. To attain expected regret of order $\delta$, the required verification sample size thus increases from order $\delta^{-3/2}$ to order $\delta^{-3/2}\log(1/\delta)$. If $B_N\gtrsim n^{-2/3}$, this distinction disappears. The population margin condition permits a local threshold shift that a rule attaining $R_0$ under constant coefficients can miss. Section~S3.3 fixes the law of $(X,A,S)$ and uses a constrained risk argument \citep{duchi}.

\noindent\textbf{A rule fitted to verified outcomes alone.}
We can add a histogram rule $\pi_X$ fitted to verified outcomes alone (Section~S3.4). For $d\ge2$ and $\alpha=\beta=1$, a Lipschitz CATE and the linear margin condition give expected regret $O(n^{-2/(d+2)})$ for the selected rule even if $S$ is uninformative. The bounds in Theorem~\ref{th:adapt} still hold on their respective classes.

\noindent\textbf{Majority vote.}
For fixed odd $K\ge3$, we use each of $K$ folds in turn for validation and take a majority vote of the selected rules. This preserves the rates of Theorem~\ref{th:adapt} even when the votes are dependent (Section~S3.2).

\section{Simulation Studies}\label{sec:exp}
\subsection{How Many Verifications Can Surrogate Records Save?}\label{sec:dimensions}
\begin{figure}[!htb]
\centering
\includegraphics[width=.97\linewidth]{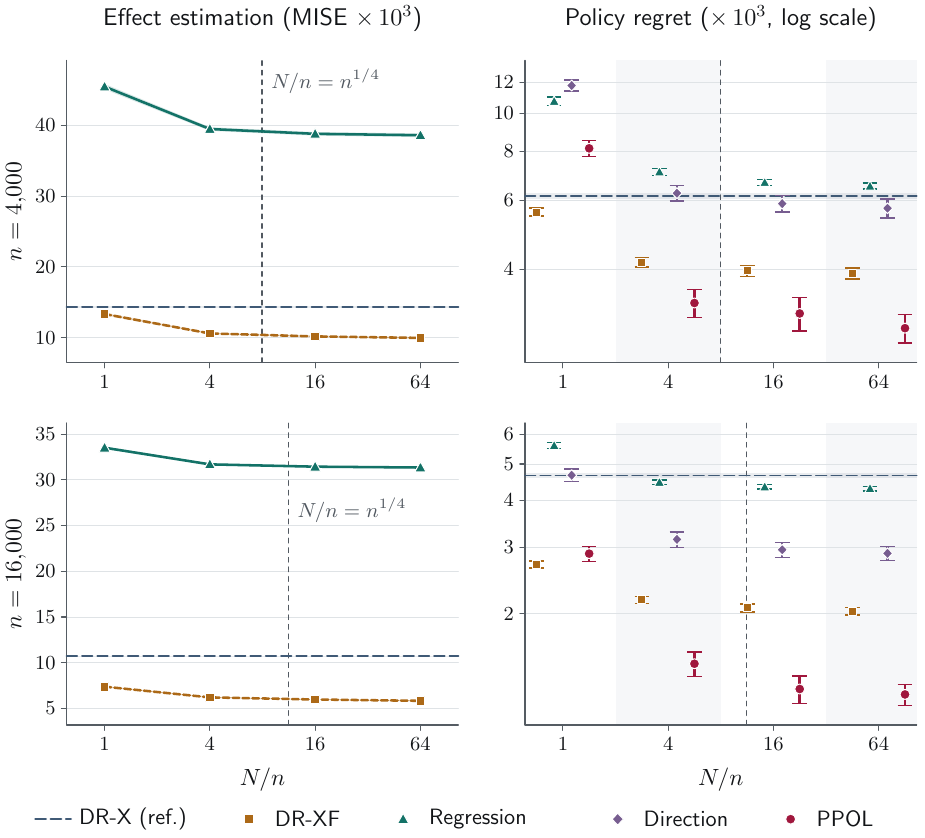}
\caption{MISE and mean regret ($\times10^3$) averaged over four populations. Bands and bars show $\pm1.96$ Monte Carlo SEs over 40 paired repetitions. Dashed lines mark $N/n=n^{1/4}$ (Theorem~\ref{th:sep}).}
\label{fig:budget}
\end{figure}

Under the threshold model of Section~\ref{sec:threshold}, additional surrogate records help estimate the treatment effect on the surrogate outcome, leaving verified outcomes to locate a low-dimensional threshold. Errors near this threshold incur little welfare loss, allowing substantial savings in verification. To illustrate this, we vary $N$ at fixed $n$ across four populations with $d=3$, $m=1$ and the same optimal rule $\ind\{f>t(Z)\}$ (Figure~\ref{fig:budget}). Changes in effect size away from the threshold shift the zero of the population affine fit in two populations and preserve it in the other two (Section~S4.1).

DR-X fits a boosted regression of the $n$ cross-fitted scores in \eqref{score} on $X$, and DR-XF adds $\hp_0,\hp_1$ and their difference. In Figure~\ref{fig:budget}, Direction and Regression (Algorithms~\ref{alg:dir} and~\ref{alg:aff}) share these estimates and a grid for $Z$ at each budget, while PPOL selects the method, calibration variables and resolution. We set $\alpha=\beta=1$ for PPOL. We report mean integrated squared error (MISE) and mean regret in units of $10^{-3}$, with paired Monte Carlo SEs for differences.

For $d=3$ and $m=1$, the two terms in \eqref{eq:sep} balance at $N/n\asymp n^{1/4}$. At $n=4{,}000$ and $16{,}000$, PPOL's mean regret fell most as $N/n$ rose from 1 to 4. PPOL achieved nearly the same mean regret when we verified 4,000 of 256,000 records as when we verified all 16,000 records in a smaller sample (2.83 versus 2.89, difference $-0.06$, SE 0.12). With the same fitted candidates, overall mean regret was 3.02 for PPOL, 3.19 for selection among direct rules alone and 3.87 for selection among regression rules alone (Section~S4.1).

Additional records also reduced the MISE of DR-XF in these populations. In general, however, effect sizes can still vary with all $d$ covariates at fixed $f$ and $t$, so the minimax rate for estimating the CATE depends only on $n$ (Theorem~\ref{th:sep}). On average over both budgets and all four values of $N/n$, Regression had lower MISE when the fitted threshold shifted than when it did not (21.28 versus 51.33), yet its mean regret was higher (7.24 versus 5.20).

\begin{figure}[!hbtp]
\centering
\includegraphics[width=.92\linewidth]{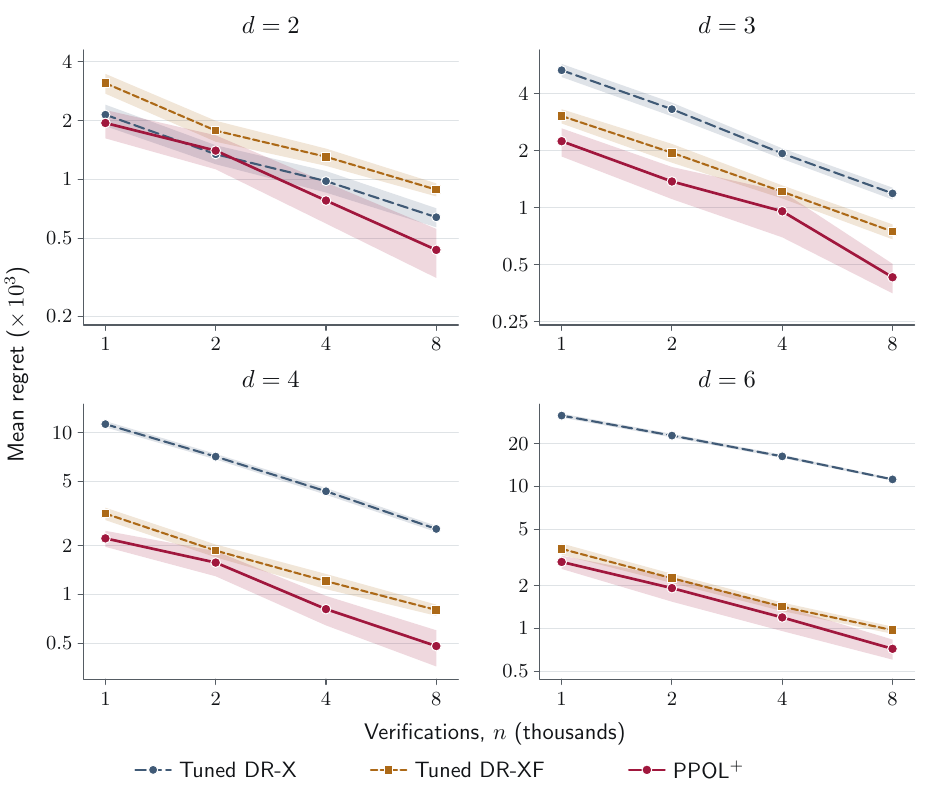}
\caption{Mean regret ($\times10^3$) for a piecewise linear threshold with $m=1$ and $N-n=262{,}144$. Bands show $\pm1.96$ Monte Carlo SEs over 40 repetitions. Vertical log scales differ across panels.}
\label{fig:dim}
\end{figure}

\noindent\textbf{Varying the number of covariates.}
To distinguish the roles of $d$ and $m$ in \eqref{budgets}, we vary $d$ at fixed $m=1$ in Figure~\ref{fig:dim} and $m$ at fixed $d=6$ in Table~\ref{tab:threshold}. We fix the joint distribution of $(f,t)$ within each experiment and use neural networks to estimate $p_0$ and $p_1$ from 262,144 additional records. We expand the candidate sets with spline fits, regressions with unequal slopes and refined thresholds. PPOL$^+$ selects across families, while Regression$^+$ and Direction$^+$ select within families (Section~S4.3).

In Figure~\ref{fig:dim}, PPOL$^+$ allows constant coefficients or variation with any one covariate, tuned DR-X uses verified records alone, and tuned DR-XF uses the same estimates $\hp_0$ and $\hp_1$ as PPOL$^+$.

In Table~\ref{tab:threshold}, we keep the optimal treatment fraction at one half and the gain over treating no one constant. For each $m$, we compare exact calibration with fitted thresholds shifted in opposite directions. PPOL$^+$ considers all eight subsets of a prespecified set of three covariates. GP-XF fits a Gaussian process using the same estimates $\hp_0$ and $\hp_1$ as PPOL$^+$ (Section~S4.2).

\begin{table}[!htbp]
\centering
\caption{Mean regret ($\times10^3$) in 40 paired runs. Exact calibration and threshold shift count equally.}\label{tab:threshold}
\tabfont\setlength{\tabcolsep}{4.6pt}
\begin{tabular}{@{}rrr rr rrr@{}}
\toprule
& & Tuned & \multicolumn{2}{c}{GP-XF} & & & \\
\cmidrule(lr){4-5}
$m$ & $n$ & DR-XF & 1 start & 3 starts & Regression$^+$ & Direction$^+$ & PPOL$^+$\\
\midrule
1 & 4,000 & 1.551 & 0.953 & 1.043 & 1.782 & 1.068 & 1.027\\
1 & 8,000 & 1.113 & 0.743 & 0.815 & 1.643 & 0.759 & 0.699\\
1 & 16,000 & 0.831 & 0.622 & 0.693 & 1.604 & 0.596 & 0.548\\
\addlinespace[3pt]
2 & 4,000 & 1.818 & 1.690 & 1.707 & 2.242 & 1.760 & 1.633\\
2 & 8,000 & 1.318 & 1.432 & 1.467 & 1.880 & 1.058 & 0.959\\
2 & 16,000 & 0.981 & 1.213 & 1.255 & 1.709 & 0.774 & 0.697\\
\addlinespace[3pt]
3 & 4,000 & 2.133 & 2.547 & 2.630 & 2.692 & 2.317 & 2.124\\
3 & 8,000 & 1.620 & 2.107 & 2.141 & 2.194 & 1.375 & 1.277\\
3 & 16,000 & 1.237 & 1.908 & 2.003 & 1.888 & 0.994 & 0.899\\
\bottomrule
\end{tabular}
\end{table}

In Figure~\ref{fig:dim}, PPOL$^+$ first attained mean regret below $0.001$ before scaling at 4,000 verifications for $d=2,3,4$ and 8,000 for $d=6$. Tuned DR-XF first met this target at 8,000 verifications in every dimension. Tuned DR-X met it only at $d=2$. In the separate experiment at $d=6$ in Table~\ref{tab:threshold}, PPOL$^+$ met the target at 8,000 verifications for $m=1,2$ and first met it at 16,000 for $m=3$ among the budgets tested. At each verification budget, mean regret increased with $m$ for all six procedures. At a given resolution, local fits in more dimensions typically use fewer verified observations per neighborhood.

In the preceding designs, mistakes near the threshold incur little welfare loss. Agreement in sign alone gives no such guarantee and need not reduce the required order of $n$ (Proposition~\ref{prop:sign}). For $f=\lambda\tau$ with $\lambda=\sqrt{n/N}$, the weaker signal offsets the larger sample since $N\lambda^2=n$. At $n=16{,}384$ and $N=n^2$, adding $\pi_X$, fitted to verified outcomes alone, reduced PPOL's mean regret from 87.78 to 44.09, whereas for $f=\tau$ it stayed at 3.81 (Section~S4.9).

\subsection{When Does Regression Save More Verifications?}\label{sec:expreg}
Under exact calibration, regression can use verified outcomes far from the threshold to estimate the coefficients that locate it. For $\alpha>0$, the term $A_m$ in the regression bound decreases faster with $n$ than the corresponding term $D_m$ for the direct rule in \eqref{upper}.

 Tables~\ref{tab:sim} and~\ref{tab:shift} use 122,880 additional records. In Table~\ref{tab:sim}, the first four settings satisfy $\tau=0.78g$ with $g=f-t$. Regression ($n=4{,}000$) had lower mean regret than Direction ($n=16{,}000$) in the constant and rough settings, similar regret with one variable and higher with two.

\begin{table}[!htbp]
\centering
\caption{Mean regret ($\times10^3$) over 40 repetitions. Only PPOL and PPOL$^+$ select across families.}\label{tab:sim}
\tabfont\setlength{\tabcolsep}{3.1pt}
\begin{tabular}{@{}lr r rrr rrr@{}}
\toprule
 & & &\multicolumn{3}{c}{Original candidates}&\multicolumn{3}{c}{Expanded candidates}\\
\cmidrule(lr){4-6}\cmidrule(l){7-9}
Setting & $n$ & DR-XF & Regression & Direction & PPOL & Regression$^+$ & Direction$^+$ & PPOL$^+$\\
\midrule
Constant & 4,000 & 1.54 & 0.50 & 1.02 & 0.87 & 0.67 & 1.07 & 0.92\\
 & 16,000 & 0.54 & 0.41 & 0.72 & 0.47 & 0.45 & 0.69 & 0.48\\
One variable & 4,000 & 1.66 & 0.88 & 1.41 & 1.17 & 0.84 & 1.39 & 0.95\\
 & 16,000 & 0.65 & 0.53 & 0.90 & 0.76 & 0.52 & 0.80 & 0.65\\
Two variables & 4,000 & 1.83 & 3.67 & 4.30 & 3.65 & 1.70 & 2.82 & 1.77\\
 & 16,000 & 0.74 & 0.78 & 1.37 & 0.82 & 0.71 & 1.03 & 0.74\\
Rough & 4,000 & 1.78 & 0.97 & 2.08 & 1.17 & 1.14 & 1.73 & 1.21\\
 & 16,000 & 0.66 & 0.65 & 1.11 & 0.77 & 0.67 & 0.99 & 0.75\\
Asymmetric & 4,000 & 2.19 & 4.85 & 1.68 & 1.93 & 1.45 & 1.82 & 1.42\\
 & 16,000 & 0.71 & 4.28 & 0.98 & 1.06 & 0.49 & 1.04 & 0.84\\
Varying scale & 4,000 & 2.65 & 3.34 & 3.27 & 3.41 & 3.67 & 2.92 & 3.16\\
 & 16,000 & 1.62 & 2.30 & 1.26 & 1.50 & 2.47 & 0.88 & 1.14\\
\bottomrule
\end{tabular}
\end{table}

The asymmetric and varying-scale settings satisfy \eqref{direction} but violate exact calibration. In both settings, Direction had lower mean regret than Regression at the two budgets considered. In the asymmetric setting, replacing $0.78g$ by $0.78(g+0.62|g|)$ leaves the optimal threshold unchanged. At $Z=1/4$, however, the added term raises the intercept of the population affine fit, moving its zero from $g=0$ to $g=-0.249$ and leading to unnecessary treatment. At $n=16{,}000$, PPOL increased mean regret relative to Regression by 0.23 (SE 0.06) in the one-variable setting but reduced it by 3.22 (SE 0.11) in the asymmetric setting.

In the same 40 runs, adding unequal-slope fits in the asymmetric setting reduced mean regret from 1.12 to 0.84 for PPOL$^+$ and from 4.27 to 0.49 for Regression$^+$ (Section~S4.3).

Table~\ref{tab:sim} used one validation split. In 80 new paired runs with fivefold voting, we averaged regret over the one-variable and asymmetric settings. Regression$^+$, PPOL$^+$ and GP-XF first met the $0.001$ target at $n=4{,}000$, versus $8{,}000$ for PPOL and tuned DR-XF (Table~S5).

In the varying-scale setting of Table~\ref{tab:sim}, the multiplier also depends on a covariate that does not enter the threshold. Allowing different slopes on either side of the threshold could not capture this variation. At $n=16{,}000$, PPOL$^+$ reduced mean regret by 1.33 relative to Regression$^+$ (paired SE 0.12).

\subsection{When Does It Help to Retain Direct Rules?}\label{sec:expshift}
Retaining direct rules can improve treatment decisions when a more accurate regression fit shifts the decision threshold. Figure~\ref{fig:idea} illustrates how such a shift can arise. To examine its consequences for treatment choice, we construct five populations with the same optimal rule and identical treatment effects near the threshold (Table~\ref{tab:shift}). Starting from $\tau=0.51\{f-t(Z)\}$ in $\mathrm A$, we change effects only where $|f-t(Z)|>0.08$. Within each pair $\mathrm B_s,\mathrm C_s$ ($s=\pm1$), $\tau$ has the same distribution given $f$ and $t(Z)$.

By construction, $t(z)=t(z+1/2)$ for $0\le z<1/2$. Thus matching the distribution of $\tau$ given $f$ and $t(Z)$ still allows its mean given $f$ and $Z$ to differ. In $\mathrm C_s$, symmetry makes the changes orthogonal to the regressors at each $Z$, preserving the population affine fit. In $\mathrm B_s$, fitting effects far from the threshold changes the intercept and slope, shifting the fitted threshold while the true one stays fixed (Section~S4.6).

\begin{table}[!htbp]
\centering
\caption{Mean regret ($\times10^3$), $n=16{,}000$, 120 paired runs. Weights for $\mathrm A,\mathrm B_+,\mathrm B_-$ are $1/2,1/4,1/4$. Contrast uses $\hp_1$ and $\hp_0$ only through $\hf=\hp_1-\hp_0$. GP-XF uses three starts. Direct is the percentage of folds in which PPOL$^+$ chose a direct rule.}\label{tab:shift}
\tabfont\setlength{\tabcolsep}{3.1pt}
\begin{tabular}{@{}lrrrrrrrr@{}}
\toprule
& Tuned & & & & & & & Direct\\[-2pt]
Population & DR-XF & GP-XF & Contrast & Regression$^+$ & Direction$^+$ & PPOL & PPOL$^+$ & (\%)\\
\midrule
$\mathrm A$ & 0.676 & 2.002 & 0.362 & 0.375 & 0.543 & 0.487 & 0.399 & 27.0\\
$\mathrm B_+$ & 1.456 & 0.858 & 4.182 & 4.141 & 0.888 & 0.945 & 0.925 & 97.0\\
$\mathrm B_-$ & 1.395 & 0.829 & 4.134 & 4.024 & 0.842 & 0.925 & 0.875 & 96.5\\
$\mathrm C_+$ & 1.927 & 2.359 & 0.332 & 0.345 & 0.529 & 0.507 & 0.375 & 32.7\\
$\mathrm C_-$ & 1.953 & 2.340 & 0.331 & 0.346 & 0.532 & 0.506 & 0.383 & 33.7\\
\midrule
Mean & 1.051 & 1.423 & 2.260 & 2.229 & 0.704 & 0.711 & 0.650 & --\\
\bottomrule
\end{tabular}
\end{table}

From $\mathrm C_\pm$ to $\mathrm B_\pm$, the mean squared error of the population affine fit fell from 0.01886 to 0.00545, yet the proportion of incorrect decisions rose from zero to 14.01\%. Mean regret for Contrast also rose, from 0.331 to 4.158.

Because PPOL$^+$ compares welfare on held-out observations, a closer fit where two rules agree gives neither rule an advantage. At 16,000 verifications, PPOL$^+$ selected direct rules in 96.8\% of folds in $\mathrm B_\pm$, compared with 33.2\% in $\mathrm C_\pm$. In $\mathrm B_\pm$, retaining direct rules reduced mean regret from 4.083 for Regression$^+$ to 0.900 for PPOL$^+$. Relative to Direction$^+$, the gain under exact calibration in $\mathrm A$ outweighed the small losses in $\mathrm B_\pm$. PPOL$^+$ had the lowest weighted mean regret in Table~\ref{tab:shift}, 0.0547 below Direction$^+$ (paired SE 0.0075).

At 4,000 verifications, PPOL$^+$ selected direct rules less often in $\mathrm B_\pm$ (57.4\%), and Direction$^+$ had lower weighted mean regret (1.652 versus 1.710, SE 0.045, Section~S4.6). In Table~\ref{tab:threshold}, PPOL$^+$ also selected direct rules more often under threshold shift ($80\%$ of folds) than under exact calibration ($30\%$) across the nine $(m,n)$ settings (Section~S4.2).

\noindent\textbf{When should we depart from the reference rule?}
The preceding comparisons used Step~1 of Algorithm~\ref{alg:select}. At fixed $n,J$, increasing $N$ lowers $R_0=A_0+B_N$ but leaves the selection term unchanged. At $d=3$, $n=8{,}192$, $J=32$ and $N=\lceil n^{5/2}\rceil\approx6.07\times10^9$, the selection term exceeded $20R_0$, triggering Steps~2 and~3. Under exact calibration with constant coefficients, PPOL kept the reference regression in all 100 runs, reducing mean regret by 2.831 (SE 0.373) relative to ordinary validation. With an interaction in the threshold, PPOL missed five beneficial switches in the second group and mean regret rose by 3.305 (SE 1.454, Table~S8). Section~S4.7 examines a local alternative based on the proof of Theorem~\ref{th:cost}.

\noindent\textbf{Visits and purchases.}
As in Section~\ref{sec:vc}, a purchase requires a visit. We adapt the method of \citet{yang} by pooling visitors across arms to impute purchases. When visitors at each $X$ had the same purchase probability in both arms, imputation had lower mean regret than PPOL. When the probabilities differed, pooling could shift the fitted threshold and PPOL had lower mean regret (Table~S10).

\section{Applications}\label{sec:real}

We varied the verification budget in Criteo and the number of additional surrogate records at each budget in KuaiRand. In both experiments, we observed all surrogate outcomes but revealed primary outcomes for only a random subsample of training records. We compared rules on the same held-out observations.

Let $\nu_a(x)$ denote the probability of the primary event under assignment to arm $a$ given $X=x$. With cost $c$ in primary outcome units, the net effect is $\tau_c(x)=\nu_1(x)-\nu_0(x)-c$. Relative to assigning everyone to arm $0$, rule $\pi$ yields gain
\begin{equation}\label{value}
 G_c(\pi)=\E\{\pi(X)\tau_c(X)\}.
\end{equation}
For a fixed cost and target population, any welfare gain reduces regret by the same amount.

\subsection{The Criteo Advertising Experiment}\label{sec:adv}

In Criteo, we studied the effect of assignment to advertising on conversions \citep{criteo}. Website visits served as the surrogate outcome. Using a separate sample, we predicted visit probabilities from pretreatment characteristics and formed 128 equally weighted groups in order of predicted probability. Because of subsampling for privacy, causal interpretation requires exchangeability of assignment within groups in the released sample (Section~S5.1).

Group means recommends advertising when the difference in verified conversion rates between arms in a group exceeds $c$. Rank uses verified outcomes to choose a threshold on group rank \citep{cpp}.

Every observed conversion was accompanied by a visit. In each arm and group, the conversion rate is the product of two probabilities (Section~\ref{sec:vc}). We estimate the visit probability from unverified records and the conversion probability among visitors from verified records. Pooled estimates the latter across both arms and all groups. The semi-supervised learning (SSL) rule in Table~\ref{tab:cr} estimates it by arm and block, using eight blocks of adjacent groups.

Grouped PPOL compares Pooled, SSL with one, two, four or eight blocks, and two direct rules with thresholds on group rank or the difference in visit rates between arms. At each cost it maximizes estimated welfare on each of five folds and takes a majority vote by group. Section~S5.1 describes these rules and grouped HyPeR \citep{takehi}.

\begin{table}[!htbp]
\centering
\caption{Criteo experiment. Estimated net conversions per million individuals, averaged over seven costs and 200 verification samples. The last column gives the paired test standard error for the difference between grouped PPOL and Rank.}\label{tab:cr}
\tabfont\setlength{\tabcolsep}{3.6pt}
\begin{tabular}{rrrrrrrr}
\toprule
$n$ & Group means & Pooled & SSL & Grouped HyPeR & Rank & PPOL & SE\\
\midrule
20,000 & 295.6 & 499.3 & 423.6 & 424.3 & 414.5 & 480.4 & 4.56\\
80,000 & 362.6 & 499.5 & 505.9 & 497.7 & 498.0 & 520.9 & 3.25\\
320,000 & 444.3 & 499.4 & 549.8 & 547.3 & 546.8 & 549.7 & 1.95\\
1,280,000 & 526.0 & 498.1 & 561.3 & 566.0 & 565.9 & 564.4 & 1.22\\
\bottomrule
\end{tabular}
\end{table}

At the smallest budget, Pooled had the highest estimated gain in Table~\ref{tab:cr}. Pooling lets all verified visitors contribute to a single estimate. As the budget grew, more verified visitors were available in each arm and block, and the eight-block SSL rule overtook Pooled.

Restricting validation to the five regressions, we compared the fivefold vote with each regression fitted to all verified records. Over four budgets and seven costs, the vote averaged 15.71 more net conversions per million than the best fixed regression, four-block SSL (Table~S14). Including direct rules gave nearly the same mean gain as selecting among regression rules alone (528.9 versus 529.1).

With 128 groups, grouped PPOL at 320,000 verifications yielded 23.76 more net conversions per million than Group means at 1,280,000. Merging adjacent groups benefited Group means more, reversing the difference at 32 groups ($-8.76$, Table~S13).

In an exploratory analysis, we fitted individual rules by Algorithms~\ref{alg:dir} and~\ref{alg:aff} and selected among them in Step~1 of Algorithm~\ref{alg:select}. We compared PPOL at 80,000 verifications with boosted regression on $X$ alone at 320,000. Across four implementations on the same test sample, the difference (PPOL minus regression) ranged from $-18.62$ to 47.28 net conversions per million (Table~S15).

\subsection{The KuaiRand Video Recommendation Experiment}\label{sec:kuai}

In KuaiRand, Kuaishou randomly inserted videos into users' feeds \citep{kuairand}. We formed two pools by past response rates. The rule recommends a video from the pool with higher past response rates at a hypothetical cost $c$ or from the other pool at no cost. The primary event was a long view (at least 18 seconds of playback). The initial response, a click or more than seven seconds of playback depending on the interface, served as the surrogate outcome.

We formed eight groups by predicted response probability using about 62,000 pilot impressions. Where the grouped rules in Section~\ref{sec:adv} use visit rates, we used initial response rates estimated by arm and group from 4,000 or all available impressions (about 62,000) in a separate sample. At each verification budget ($n=400$ or $6{,}000$), both fits used the same groups, verified impressions and validation folds. Evaluation samples I and II had no users in common, although their training samples overlapped (Section~S5.2).

At both verification budgets, using all available impressions increased the estimated gain of grouped PPOL at each of the nine costs in both samples. At 400 verifications, the increases averaged 0.80 and 0.83 net long views per 1,000 impressions in samples I and II, respectively. At 6,000, they averaged 0.24 and 0.26 (Table~S16 and the electronic tables in Section~S5.2).

With all additional records, selecting among regression rules alone yielded higher gain than grouped PPOL on average over the nine costs (Table~S17). As verifications increased from 400 to 6,000, the differences narrowed from 0.853 to 0.086 net long views per 1,000 impressions in sample I and from 0.975 to 0.075 in sample II.

\section*{Concluding Remarks}

Additional surrogate records can reduce the number of verified outcomes needed to learn whom to treat without improving the minimax rate for estimating the CATE. Under the conditions of Section~\ref{sec:sep}, partial verification reduces the required order of $n$ when enough surrogate records are available and the threshold depends on at most $d-2$ covariates. Regression can yield further savings when the surrogate conditional means accurately predict effect sizes. In the paired simulations, retaining direct rules reduced mean regret when regression shifted the decision threshold (Table~\ref{tab:shift}). PPOL uses held-out verified outcomes to choose between regression and direct welfare maximization. Under the conditions of Theorem~\ref{th:adapt}, it attains the better of the two regret rates up to a possible logarithmic factor.

In Criteo, verified outcomes helped determine how much information to share across groups when estimating conversion probabilities. In KuaiRand, grouped PPOL gained more on average from additional records of initial responses at 400 verifications than at 6,000. We selected records for verification at random. Could using observed surrogate outcomes to guide verification further reduce the number of verified outcomes needed to attain a given regret target?

\section*{Supplementary Material}
The supplement gives proofs, implementation details and additional empirical results.

\bibliographystyle{apalike}
\bibliography{references}
\end{document}


\begin{center}
{\Large\bfseries Supplementary Material for\\ \mytitle\par}
\end{center}
We prove the lower bounds for learning a treatment rule and estimating the CATE using a common family of randomized experiments. For the regret lower bounds under exact and direction calibration, we ask whether a threshold shift also changes the distribution of the primary outcome far from the threshold. Section~\ref{s:upper} gives the corresponding upper bounds, and Section~\ref{s:adapt} studies the cost of selecting a calibration model. Sections~\ref{s:sim} and \ref{s:real} describe the simulations and applications. Tables~E1--E10 appear in the electronic supplement (\texttt{Electronic\_Supplement.html}). Numbers without a prefix refer to the article.

\section{Lower Bounds for the Two Tasks}\label{s:lower}
\subsection{The observed experiment}
One way to analyze a randomized experiment is to generate a binary label with success probability $1/2+W/4$, where $W=2(2A-1)Y$. The conditional mean of this label given $X=x$ is $1/2+\tau(x)/4$, and excess classification error is half the regret. Applying the same transformation to $S$ gives the regression function $1/2+f(x)/4$. Since this transformation can discard information, we establish lower bounds by comparing the laws of the original records.

Take $X$ uniform on $[0,1]^d$ and assign treatment independently with probability $1/2$. Let $U$ be a coordinate outside $Z$ and write $\|\cdot\|_2$ for the $L_2(P_X)$ norm. For all lower bounds, we take $S$ and $Y$ conditionally independent given $(X,A)$, supported on $\{-1,1\}$, with means
\begin{equation}\label{s:scheme}
 p_0=f^2/8,\qquad p_1=p_0+f,\qquad
 \E(Y\mid X,A)=(2A-1)\tau(X)/2.
\end{equation}
We can realize these laws by drawing the two pairs of potential outcomes independently given $X$. Choose constants so that the absolute conditional means are at most $1/2$. By exchangeability, we may index the verified records first. For two pairs $(f,\tau)$ and $(f',\tau')$ with observed laws $P$ and $P'$, respectively, we have
\begin{equation}\label{s:kl}
 \KL(P,P')\le C\{N\|f-f'\|_2^2+n\|\tau-\tau'\|_2^2\}.
\end{equation}
Indeed, for binary distributions with means $a,b$ on this support, the chi-squared divergence is $(a-b)^2/(1-b^2)$ and bounds the relative entropy. Both surrogate conditional means are Lipschitz functions of $f$. For each verified record, conditional independence makes the two divergences additive. Averaging over $(X,A)$ and summing over records yields \eqref{s:kl}. The first term includes the surrogate outcomes of the individuals selected for verification.

We use the following elementary testing argument repeatedly. Index the family by signs and put an independent uniform prior on each sign. Suppose neighboring laws that differ only at sign $j$ have divergence at most $1/2$. Their total variation distance is at most $1/2$ by Pinsker's inequality. On a set $E_j$ where their optimal actions differ and both effects have magnitude at least $a_j$, the average of the two error probabilities under this prior is at least $1/4$ at each point. Integrating over $E_j$, averaging over the other signs and summing over the disjoint sets $E_j$ gives a regret lower bound $\sum_j a_jP_X(E_j)/4$. For squared error, use the closer of the two possible functions in $L_2(E_j)$ as a test, with other signs fixed. An incorrect choice incurs a squared loss of at least one quarter of the squared distance between the functions on $E_j$. Randomization of the procedure can be included in the laws by adjoining an independent uniform variable.

\subsection{Proof of Theorem 3.3}\label{s:general}
We construct three families, one for each rate in (14). The first varies the treatment effect on the surrogate outcome. For a given cube width $h$, the other two families hold this effect fixed and use the same threshold perturbation. They differ in the region where this shift changes the distribution of the primary outcome.

We choose sufficiently small leading constants and round each width down to the reciprocal of an integer, changing it by at most a factor of two. On a cube $G$, write $\dist(x,\partial G)$ for distance to the boundary. Raising this distance to a power $\nu\in(0,1]$ and choosing a sign on each cube gives a uniformly $\nu$-H\"older function. For points in distinct cubes, the distance of each point to the boundary of its cube is at most the distance between the points.

\noindent\textbf{Estimating the treatment effect on the surrogate outcome.}
Set $h\asymp N^{-1/(2\beta+d)}$ and
\[
 w=h\max\{1,\lfloor h^{\beta\alpha-1}/4\rfloor\}.
\]
Then $w\asymp h^{\beta\alpha}$ and $w\le1/4$ for small $h$. Tile $\{U\le w\}$ by cubes of side $h$. On a cube $G$ and on the complement of the slab, respectively, put
\[
 f_\omega(x)=\tau_\omega(x)=
 \begin{cases}
 c\omega_G\dist(x,\partial G)^\beta,&x\in G,\\
 c(U-w)^\beta,&U>w .
 \end{cases}
\]
The coefficient vector $(0,1,1)^\top$ is constant. The two surrogate conditional means in \eqref{s:scheme} are uniformly $\beta$-H\"older. In any cube, the fraction of points within distance $a$ of a face is at most $2d\min(1,a/h)$. Consequently, for $0<s\le1$,
\[
 P(|\tau|\le s)\le Cw\min(1,s^{1/\beta}/h)+Cs^{1/\beta}\le C's^\alpha .
\]
For the last inequality, split at $s=h^\beta$ and use $\alpha\le1/\beta$.

The feature vector in \eqref{s:scheme} is an invertible linear transformation of $(1,f,f^2)^\top$. Conditional on any $Z=z$, integration over $1/2\le U\le1$ gives a positive definite Gram matrix since a polynomial of degree at most two vanishing on an interval is identically zero. Its minimum eigenvalue is bounded below uniformly by continuity in $w\in[0,1/4]$. Averaging over any neighborhood preserves this bound. The leverage condition follows from the margin bound and bounded features.

When one sign changes, the divergence in \eqref{s:kl} is at most $C(N+n)h^{2\beta+d}$. Taking the leading constant in the width sufficiently small allows us to apply the testing argument. On the central half of each cube, the effect magnitude is at least $c'h^\beta$. The $wh^{-d}$ cubes yield a lower bound of order $wh^\beta\asymp B_N$. This construction lies in all three classes with the threshold form of $q$.

\noindent\textbf{Estimating the threshold under exact calibration.}
Partition $[0,1]^m$ into cubes of side $h$ and let
\[
 B(z)=c_1\dist(z,\partial G)^\rho\quad(z\in G),\qquad
 w=h^{\alpha\rho}/4,\qquad v=(U-w)_+ .
\]
For $m=0$ take one sign and $B=c_1 h^\rho$. Put
\[
 f=cv,\qquad q_\omega=c\{v+\omega_G B(z)\},\qquad \tau_\omega=q_\omega.
\]
This gives $q=f-t(z)$ with $t(z)=-c\omega_G B(z)$. The surrogate conditional means are Lipschitz and do not depend on the signs, even when $\rho<\beta$. The same polynomial argument bounds the smallest eigenvalues of the Gram matrices away from zero. For $m>0$, the contribution of the plateau $U\le w$ to the margin probability satisfies
\[
 P(U\le w,|\tau_\omega|\le s)\le Cw\min\{1,s^{1/\rho}/h\}\le C's^\alpha,
\]
where the last inequality follows by splitting at $s=h^\rho$. For $m=0$, this joint probability equals $w\ind\{cc_1h^\rho\le s\}$. Off the plateau, $|\tau_\omega|\ge c|v-B|$, so for each fixed value of the calibration variables the set of values $U>w$ for which $|\tau_\omega|\le s$ has length at most $2s/c$. These inequalities verify the margin condition for all $0\le\alpha\le1$.

For neighboring alternatives, the effects differ throughout the corresponding $Z$ cube by at most $Ch^\rho$. The divergence is bounded by $Cnh^{m+2\rho}$. Take $h\asymp n^{-1/(m+2\rho)}$. On the central half of each $Z$ cube intersected with the plateau, the two signs give opposite decisions and both effects have magnitude at least $c'h^\rho$. Summing over cubes gives $wh^\rho\asymp A_m$.

\noindent\textbf{Estimating the threshold under direction calibration.}
Keep the same surrogate conditional means and the same $q_\omega$, but replace the two possible effects on each cube by
\begin{equation}\label{s:two}
 \tau_-=c(v-B),\qquad \tau_+=c\max\{B,v-B\}.
\end{equation}
These functions agree on the cube faces and whenever $v\ge2B$. They have the required signs, $|\tau_\pm|\le|q_\pm|$, and $|\tau_\pm-q_\pm|\le2cB$. The plateau argument is unchanged. Off the plateau, both magnitudes are at least $c|v-B|$ since $B\ge |v-B|$ for $0\le v\le B$. Hence the same margin bound applies. The set of $U$ values on which the effects differ has length at most $w+2c_1h^\rho\lesssim h^{\alpha\rho}$. Changing one sign therefore gives a divergence of at most
\[
 Cnh^{m+\rho(2+\alpha)} .
\]
Set $h\asymp n^{-1/\{m+\rho(2+\alpha)\}}$. The testing argument on the plateau again gives a lower bound of order $wh^\rho$, which now has order $D_m$. To impose an arbitrarily small positive radius $\eps$, choose $h$ to be a sufficiently small constant times
\[
 \min\{n^{-1/\{m+\rho(2+\alpha)\}},\eps^{1/\rho}\}.
\]
This choice ensures $2cB\le\eps$ and can only decrease the divergence bound. As the width decreases, the central halves of the cubes still cover a fixed fraction of the space of $Z$. Thus the testing loss is bounded below by a constant times $h^{\rho(1+\alpha)}\asymp\min\{D_m,\eps^{1+\alpha}\}$ even when the radius is much smaller than the statistical error. For $m=0$, the same calculation uses a single sign. At $\eps=0$, this term vanishes. The maximum of the applicable bounds is at least one third of their sum. This proves Theorem 3.3. The last two families keep the surrogate conditional means fixed, proving the lower bounds in Corollary 3.5.

\subsection{Lower bounds in Theorem 2.3}
For the regret bound, set $\alpha=\rho=\beta=1$ in the first and third constructions of Section~\ref{s:general}. Both families belong to $\Pc_{\rm L}$. In particular, in \eqref{s:two} each branch is Lipschitz in $(U,Z)$, with a uniform constant, and both branches equal $cv$ on the shared faces. For a line segment crossing several cubes one can add the Lipschitz bounds over its consecutive pieces. The threshold is also Lipschitz, and the magnitude inequality holds with constant one. This yields both terms in the regret lower bound.

For the lower bound on CATE estimation, take $f=c(U-1/2)$, $t=0$ and fix the two surrogate conditional means by \eqref{s:scheme}. Place disjoint cubes of side $h$ in $\{U\ge3/4\}$, with their number of order $h^{-d}$. Set
\[
 \tau_\omega(x)=f(x)/2+\eta\sum_G\omega_G\dist(x,\partial G)\ind\{x\in G\}.
\]
Choose $\eta>0$ sufficiently small that the perturbation is bounded by $|f|/4$ on these cubes. The effects are uniformly Lipschitz and satisfy $|f|/4\le|\tau_\omega|\le |f|$ with the sign of $f$. Each treatment is optimal on a region of positive probability. The margin probability is at most $8s/c$. Changing one sign gives a squared $L_2$ distance of order $h^{d+2}$ and divergence at most $Cnh^{d+2}$, independently of $N$. Taking $h\asymp n^{-1/(d+2)}$ with a sufficiently small leading constant and summing the squared error bounds over cubes gives $h^{-d}h^{d+2}=h^2$. This proves the claim.

\subsection{Proof of Proposition 2.2}\label{s:sign}
It suffices to prove the lower bound on a subclass with $t=0$. For each pair $(n,N)$ put $\lambda=(n/N)^{1/2}$. Use the slab and cubes of Section~\ref{s:general} with $\alpha=\beta=1$, so that $w=h$, and let
\[
 g_\omega(x)=
 \begin{cases}
 c\omega_G\dist(x,\partial G), & x\in G,\ U\le h,\\
 c(U-h), & U>h .
 \end{cases}
\]
In \eqref{s:scheme} set $\tau_\omega=g_\omega$ and $f_\omega=\lambda g_\omega$. Since $0<\lambda\le1$, the two treatment effects agree in sign, including on the faces of all cubes. The two surrogate conditional means have Lipschitz constants bounded independently of $\lambda$. The margin bound is unchanged because the treatment effect on the primary outcome has not been rescaled. Thus the laws all belong to a single class $\Pc_{\rm sign}$ with fixed constants. For each sample size the supremum over this class includes the indicated choice of $\lambda$.

If the signs differ only on $G$, the treatment effects on the primary outcome have squared distance at most $Ch^{d+2}$ and those on the surrogate outcome have squared distance at most $C\lambda^2h^{d+2}$. By \eqref{s:kl} the divergence is at most
\[
 C(n+N\lambda^2)h^{d+2}=2Cnh^{d+2}.
\]
Take $h$ of order $n^{-1/(d+2)}$ with a sufficiently small leading constant. On the central half of each cube, the effect on the primary outcome has magnitude at least $c'h$ and opposite signs under the two alternatives. Summing the testing bounds over $h^{1-d}$ cubes gives a lower bound of order $h^{1-d}h^dh=h^2$.

For the upper bound, regress $2(2A-1)Y$ on $X$ using only the $n$ verified observations and a histogram of the same width. Lemma~\ref{s:avg} gives a pointwise $L_4$ error of order $h$ uniformly in $x$. A wrong sign requires $|\tau(x)|\le|\widehat\tau(x)-\tau(x)|$. Lemma~\ref{s:strip} with $\alpha=1$, $a(x)=1$ and $s_*=2$ bounds the expected regret by $Ch^2$. This proof uses no knowledge of the threshold.

\section{Upper Bounds for Fixed Calibration Variables}\label{s:upper}
\subsection{Preliminary estimates}
We use a fixed number of balanced, prespecified folds when fitting nuisance regressions. For each fold, the observations in that fold are independent conditional on the other folds and the independent sample used to estimate the surrogate conditional means. With treatment probability $1/2$, the score in (6) reduces to
\[
 W=(2A-1)\{2Y-\widehat\mu_1(X)-\widehat\mu_0(X)\}.
\]
It is bounded by four and has conditional mean $\tau(X)$ given the fitted regressions and $X$. For a known assignment probability $e(x)\in[\eta,1-\eta]$, replace the factors $2A$ and $2(1-A)$ in (6) by $A/e(X)$ and $(1-A)/\{1-e(X)\}$. The conditional mean remains unchanged, and the bound on the score now depends on $\eta$. Within each treatment arm, the probabilities of the cells used below remain comparable to their volumes.

\begin{lemma}\label{s:avg}
Partition the covariate space into cubes of side $b$. Given $M$ independent observations of a bounded response with an $s$-H\"older conditional mean $g$, the cell average, set to zero in empty cells, satisfies
\[
 \sup_x\|\widehat g(x)-g(x)\|_{L_r({\rm data})}
 \lesssim_r b^s+(Mb^d)^{-1/2}
\]
for every fixed $r\ge2$. The same bound holds for an arm-specific mean with assignment probabilities bounded away from zero.
\end{lemma}
\begin{proof}
The number of observations in a cell has a binomial distribution with expectation at least $cMb^d$. Conditional on the indices of the observations in a nonempty cell, we integrate Hoeffding's tail bound to show that the deviation from the cell mean has norm of order $r$ at most $C_r/\sqrt J$, where $J$ is the cell count. The difference of the cell mean from $g(x)$ is at most $C b^s$. The probability that the count falls below half its expectation is at most $\exp(-c'Mb^d)$ and the error on this event is bounded. Boundedness also gives the result when $Mb^d<1$. Interpolation between adjacent cell centers preserves the bound since all contributing cells are within distance $C_db$ and the weights form a convex combination. For any coordinate outside the range of cell centers, use the nearest center in that coordinate.
\end{proof}

Let $\sigma$ bound the pointwise $L_r$ error of both estimators of the surrogate conditional means uniformly in $x$, with $r$ as in Theorem~3.4. For the histogram estimators with $M=N_S\asymp N$ and $b\asymp N^{-1/(2\beta+d)}$, we may take $\sigma\asymp N^{-\beta/(2\beta+d)}$. For CATE estimation in Theorem 2.3, apply Lemma~\ref{s:avg} to the response $2(2A-1)Y$ with $M=n$, $s=1$, $r=2$, and $b\asymp n^{-1/(d+2)}$. The claimed upper bound follows by squaring the pointwise bound and integrating over $P_X$. This step requires smoothness only of $\tau$. More generally, with the same sample split and uniformly bounded estimators of $p_0$ and $p_1$, the proofs in Sections~S2.2 and~S2.4 give the bounds in Theorem~3.4 with $B_N$ replaced by $\sigma^{1+\alpha}$.

\begin{lemma}\label{s:strip}
Suppose a decision error implies $|\tau(x)|\le C|E(x)|$, where $\|E(x)\|_{L_r({\rm data})}\le e\,a(x)$, $r>1+\alpha$, and
\[
 \E[a(X)^r\ind\{|\tau(X)|\le s\}]\le C s^\alpha,\quad 0<s\le s_*.
\]
Under the margin condition, the expected contribution to regret from $|\tau|\le s_*$ is $O(e^{1+\alpha})$.
\end{lemma}
\begin{proof}
The margin condition bounds the contribution to regret by $Ce^{1+\alpha}$ on $|\tau|\le e$. On each remaining strip $2^je<|\tau|\le\min(2^{j+1}e,s_*)$, Markov's inequality at fixed $x$ bounds the error probability by $C2^{-jr}a(x)^r$. Integrating with the weight $|\tau|$ gives $Ce^{1+\alpha}2^{j(1+\alpha-r)}$. Summing this geometric series proves the claim. The case $e=0$ follows directly.
\end{proof}

\subsection{Proof of the regression bound in Theorem 3.4}
The regret bound requires control of prediction error even when the coefficients are not identifiable. We first bound this error using the fitted features and then replace them by their population counterparts. Only the argument near the treatment boundary requires a bound on leverage.

Assumption 3.2 controls leverage near the treatment boundary and allows high leverage elsewhere. If $\lambda_{\min}(G_C)\ge c>0$ uniformly in $C$, then $\ell_k(x)\le\sqrt{3/c}$ since $\|\phi(x)\|\le\sqrt{3}$. Under this eigenvalue bound, Assumption 3.1 implies Assumption 3.2 with $L$ replaced by $L(1+\sqrt{3/c})^r$. Assumption 3.2 can also hold when $G_C$ is singular. For example, suppose $p_1=1.2f$, $p_0=0.2f$, and $\Var(f(X)\mid Z)$ is bounded away from zero. The components of $\phi(X)$ then span the same space as $1$ and $f(X)$. Leverage remains bounded even though the two slopes are not separately identifiable.

For the constrained least squares fit in Algorithm 2, we use the minimum-norm unconstrained solution if its norm is at most $L$. Otherwise, we add $\lambda I$ to the empirical second moment matrix and use bisection to find the unique $\lambda>0$ for which the solution has norm $L$.

Fix a node $u$ and put $C=C_u$, $h=1/k$. Write $E_C$ for integration over the law of $X$ given $Z\in C$. For constant coefficients, set $h^m=1$ and omit $h^\rho$.

Condition on the fitted surrogate conditional means and on the indices of the $J>0$ training observations in $C$. Put $V=\hphi(X)$, $G=E_CVV^\top$ and $G_J=P_JVV^\top$, where $P_J$ denotes the empirical average in $C$. Set $M=G+I/J$. Define
\[
 Z_J=\|M^{-1/2}(G_J-G)\|_{\rm op}
     +\|M^{-1/2}P_J[V(W-\tau)]\|.
\]
The term $I/J$ is used only in the proof. It bounds the largest possible normalized observation even when $G$ is singular. Under the stated conditioning, $\|Z_J\|_{L_r}\lesssim_r J^{-1/2}$. Indeed,
$E_C\|M^{-1/2}V\|^2=\operatorname{tr}(M^{-1}G)\le3$ and $\|M^{-1/2}\|_{\rm op}\le\sqrt J$. Each centered summand in a matrix or vector entry has variance bounded by a constant and range $O(\sqrt J)$. Scalar Bernstein inequalities at level $x>0$ thus bound the absolute averages by $C(\sqrt{x}+x)/\sqrt J$ except on an event of probability at most $2e^{-x}$ per entry. For the score term, we consider each fold separately, conditioning on the observations used to fit its outcome regressions. A fold with $J_f$ observations in $C$, normalized by $J$, contributes a bound $C(\sqrt{J_f x}/J+x/\sqrt J)$. The matrix $M$ is the same for all folds. We integrate the tail bounds and sum over the fixed number of folds in $L_r$. This avoids conditioning on all fitted outcome regressions simultaneously.

Let $\theta_0=\theta(u)$, $\Delta=\tht_u-\theta_0$, $D=\|M^{1/2}\Delta\|$, $D_J=\|G_J^{1/2}\Delta\|$ and $Q_J^2=P_J(\tau-\theta_0^\top V)^2$. Since $\|\Delta\|\le2L$ and $\theta_0$ is feasible,
\begin{align*}
 D^2&\le D_J^2+2LDZ_J+4L^2/J,\\
 D_J^2&\le2\Delta^\top P_J[V(W-\tau)]
      +2P_J[(\Delta^\top V)(\tau-\theta_0^\top V)]
 \le2DZ_J+2D_JQ_J .
\end{align*}
Absorbing half the squared terms gives $D\lesssim Z_J+Q_J+J^{-1/2}$. The residual in $Q_J$ is bounded by $C\{h^\rho+\eps+\|\hphi-\phi\|\}$ at each observation. Averaging over the sample used to fit the surrogate conditional means and applying Minkowski's inequality to the squared residual gives $\|Q_J\|_{L_r}\lesssim h^\rho+\eps+\sigma$. Furthermore,
\[
 \|G_C^{1/2}\Delta\|\le D+2L(E_C\|\hphi-\phi\|^2)^{1/2}.
\]
By the same argument, the norm of order $r$ of the second term is $O_r(\sigma)$. The neighborhood probability is between $h^m$ and $2^mh^m$. We apply a binomial lower tail bound to $J$ and use the deterministic bound on the coefficients when the count is small or zero. This gives
\begin{equation}\label{s:norm}
 \|\|G_C^{1/2}\Delta\|\|_{L_r}\le C_r e_h,\qquad
 e_h=(nh^m)^{-1/2}+h^\rho+\sigma+\eps .
\end{equation}
The four terms in $e_h$ account for sampling error, variation in the coefficients, uncertainty about the surrogate conditional means, and the discrepancy between $q$ and $\tau$, respectively. This prediction bound holds even for singular $G_C$.

For almost every $x$ whose calibration coordinates lie in $C$, $\phi(x)$ belongs to the range of $G_C$, since each vector in the null space is almost surely orthogonal to the feature vector under the conditional distribution. There are only countably many dyadic neighborhoods, so the union of these exceptional sets has probability zero. Cauchy--Schwarz yields $|\Delta^\top\phi(x)|\le\ell_C(x)\|G_C^{1/2}\Delta\|$. At each node, the prediction error decomposes as
\[
 \Delta^\top\phi(x)+\tht_u^\top\{\hphi(x)-\phi(x)\}
          +\theta(u)^\top\phi(x)-\tau(x).
\]
Taking the convex combination over the active nodes and using \eqref{s:norm} gives, for almost every covariate value, the bound $C_r e_h(1+\ell_k(x))$ in $L_r$. Lemma~\ref{s:strip} and Assumption 3.2 bound the regret near the treatment boundary by $Ce_h^{1+\alpha}$.

For $|\tau|>s_*$, a wrong decision contributes at most $(\widehat q_{\rm A}-\tau)^2/s_*$. We first integrate the preceding decomposition over an independent draw of $X$. For the first term, we use
\[
 \sum_u P(Z\in C_u)\E\|G_{C_u}^{1/2}\Delta_u\|^2
 \lesssim 2^m e_h^2.
\]
The other two terms contribute at most $C(\sigma^2+h^{2\rho}+\eps^2)$. For $e_h\le1$ we have $e_h^2\le e_h^{1+\alpha}$, and for larger $e_h$ bounded regret suffices. Balancing $h^\rho$ and $(nh^m)^{-1/2}$ proves the first bound in (16).

The same calculation bounds the mean integrated squared error of $\widehat q_{\rm A}$ by $C e_h^2$ over the entire covariate space. Under exact calibration, $\eps=0$. Setting $h\asymp n^{-1/(2\rho+m)}$ gives the bound $C\{N^{-2\beta/(2\beta+d)}+n^{-2\rho/(2\rho+m)}\}$. For constant coefficients the second term reduces to $n^{-1}$.

\subsection{A localized bound for empirical welfare}\label{s:vc}
The rule that maximizes empirical welfare belongs to a class that need not contain the optimal rule. A global covering bound applied separately in each neighborhood can introduce a logarithmic factor. We instead localize twice, first by effect magnitude and then by the probability of disagreement within each region. The probability of the region enters the covering bound and makes the logarithms summable. For related results on classification under a noise condition, see \citet{hanneke}.

\begin{lemma}\label{s:offset}
Consider $l$ independent observations with a bounded score $W$ with $\E(W\mid X)=\tau(X)$. Let $\Pi$ be a class of binary rules with VC dimension at most $v\ge1$, $\lambda=v/l$, and $F_\pi=W(\pi-\ps)$. Under the margin condition,
\begin{equation}\label{s:off}
 \E\sup_{\pi\in\Pi}\left\{|(P_l-P)F_\pi|-\Reg(\pi)/4\right\}
 \le C\lambda^{(1+\alpha)/(2+\alpha)} .
\end{equation}
The bound also holds conditional on an independent training sample that determines the class. For a fixed number of balanced folds, the bound applies to the combined empirical score under the following condition. Within each fold, conditional on the original observations in the other folds and the independent training sample, the pairs $(X_i,W_i)$ are independent with $X_i\sim P_X$ and $\E(W_i\mid X_i)=\tau(X_i)$.
\end{lemma}
\begin{proof}
We use measurable separable versions or outer expectations for the suprema. We may assume $\lambda\le1$ by boundedness. For a measurable region $H$ of probability $A>0$, put $D_\pi=\{\pi\ne\ps\}$ and
\[
 Z_u=\sup_{P(H\cap D_\pi)\le u}|(P_l-P)\ind_H F_\pi|,\qquad
 L_u=\log(eA/u),\qquad 0<u\le A .
\]
We first prove
\begin{equation}\label{s:local}
 \E Z_u^2\le C(\lambda uL_u+\lambda^2 L_u^2).
\end{equation}
The dependence on $A$ inside the logarithm will be used when summing over regions.

For the covering argument, normalize the bound on the score to one. Write $A_l=P_lH$ and $T_l=\sup P_l(H\cap D_\pi)$ over the localized class. We include the zero function in each class. Conditional on the data, both the indicator class of $H\cap D_\pi$ and the class of $\ind_H F_\pi$ have empirical $L_2$ radius at most $\sqrt{T_l}$. By the VC packing bound \citep{haussler} under the empirical probability restricted to $H$, the logarithms of the covering numbers at radius $a$ in the original empirical norm are bounded by $Cv\log(C\sqrt{A_l}/a)$ for $0<a\le\sqrt{T_l}$. Symmetric difference with a fixed set preserves the trace count, and multiplication by the bounded signed score and the fixed sign $1-2\ps$ does not increase distances.

Starting with the zero function, take nets of radii $2^{-j}\sqrt{T_l}$. For independent Rademacher signs, the increments of the signed average have conditional sub-Gaussian scale bounded by the empirical distance divided by $\sqrt l$. Applying a union bound over consecutive nets and integrating the tail probability, we find that the $L_2$ norm of the largest absolute increment at step $j\ge1$ is bounded by
\[
 C2^{-j}\sqrt{\lambda T_l}\{1+j+\log(A_l/T_l)\}^{1/2}.
\]
The bound is zero for $T_l=0$. Since the sample traces are finite, we can sum the bounds using Minkowski's inequality, square the result and take expectations. Symmetrizing the second moment using an independent copy, Jensen's inequality and independent pairwise swaps gives the same bound up to constants for the centered process. Concavity of $(x,y)\mapsto x\log(ey/x)$ for $0\le x\le y$ now bounds the second moment for either class by $C\lambda b\log(eA/b)$ with $b=\E T_l$. Applying this bound first to the indicator class yields
\[
 b\le u+C\sqrt{\lambda b\log(eA/b)}.
\]
If $b\le u$, monotonicity of $x\log(eA/x)$ suffices. Otherwise $\log(eA/b)\le L_u$ and $b\le2u+C'\lambda L_u$. Substitution proves \eqref{s:local}.

Put $t_0=\lambda^{1/(2+\alpha)}$. The region $|\tau|\le t_0$ contributes at most $C(\sqrt{\lambda t_0^\alpha}+\lambda)$ by \eqref{s:local} with $u=A$. On a strip $H=\{t<|\tau|\le2t\}$, $t=2^jt_0$, subtract $tP(H\cap D_\pi)/4$ from the absolute deviation. Set $u_*=\lambda/t^2$. If $A\le u_*$, taking $u=A$ bounds the contribution by $C\lambda/t$ since $t$ is bounded. Otherwise put $L_*=\log(eA/u_*)$. For disagreement probabilities up to $u_*$, apply \eqref{s:local} to bound the contribution by $C(\lambda/t)L_*$. For larger probabilities, use shells $(u/2,u]$ with $u=2^i u_*$ up to the first $u\ge A$. Each shell contributes at most
\[
 \E(Z_{u\wedge A}-tu/8)_+
 \le \frac{C\E Z_{u\wedge A}^2}{tu}
 \le C\left\{\frac{\lambda L_*}{t}+\frac{\lambda^2 L_*^2}{tu}\right\}.
\]
There are at most $CL_*$ shells and the reciprocals of their upper endpoints sum to at most $1/u_*$. The total contribution of the shells is bounded by $C(\lambda/t)L_*^2$. Since $A/u_*\le Ct^{2+\alpha}/\lambda=C2^{j(2+\alpha)}$, summing over strips gives an upper bound of $C(\lambda/t_0)\sum_{j\ge0}2^{-j}(1+j)^2$. The offsets sum to at most $\Reg(\pi)/4$. This proves \eqref{s:off}. For cross-fitted scores, apply the inequality to the entire class in each fold, conditional on the other folds, and average the bounds with weights proportional to fold size. The same population difference $PF_\pi=-\Reg(\pi)$ occurs in every fold.
\end{proof}

\subsection{Proof of the bound for the direct rule in Theorem 3.4}
In the general case, we can enumerate the decisions at a node in (13) by considering the faces of the arrangement of planes $b^\top\hphi(X_i)=0$ in three dimensions. Lower-dimensional faces account for ties. For $q=f-t(z)$, Algorithm 1 avoids this enumeration.

Group the nodes by the parity vector $(ku_1\bmod 2,\ldots,ku_m\bmod 2)$ of their grid indices. Each open grid cube has one vertex in each group, so the neighborhoods of the nodes in a given group partition the space up to boundaries of measure zero. Within each group, assign each shared boundary point to one adjacent neighborhood by a fixed convention. This leaves population welfare unchanged and empirical welfare unchanged almost surely. Let $\pi_a$ be the rule that applies the fitted decision in each neighborhood of group $a$. Given the fitted surrogate means, the class of these rules has VC dimension at most $C(k+1)^m$. Indeed, if the class shatters a set, the linear threshold rules in each neighborhood must shatter the part of the set in that neighborhood. Since the objective separates over neighborhoods, $\pi_a$ maximizes empirical welfare over the entire class.

Let $D_l$ be the supremum in \eqref{s:off}, using the cross-fitted scores from all training folds. Include the zero function in the deviation calculation if needed. Empirical optimality gives $\Reg(\pi_a)-\Reg(\pi_0)\le 2D_l+\{\Reg(\pi_a)+\Reg(\pi_0)\}/4$ for each comparator $\pi_0$ in the class. Taking expectations gives
\[
 \tfrac34\E\Reg(\pi_a)\le \tfrac54\E\Reg(\pi_0)+
 C\{(k+1)^m/n\}^{(1+\alpha)/(2+\alpha)} .
\]
The comparison rule on $C_u$ uses $\theta(u)^\top\hphi(x)$ or $\hf(x)-t(u)$, with positive rescaling if necessary. Before rescaling, the difference between this decision function and $q(x)$ has $L_r({\rm data})$ norm at most $C(h^\rho+\sigma)$. By (12) and Lemma~\ref{s:strip} with $s_*=2$ and $a(x)=1$, its expected regret is at most $C(h^\rho+\sigma)^{1+\alpha}$. This step requires no leverage condition.

When the effect is positive, a wrong decision after interpolation requires at least one active node to have a nonpositive fitted value. When the effect is negative, at least one active node must have a positive fitted value for the decision to be wrong. Thus $\Reg(\widehat\pi_{\rm D})\le\sum_a\Reg(\pi_a)$. Combining the bounds gives
\begin{equation}\label{s:direct}
 \E\Reg(\widehat\pi_{\rm D})\lesssim
 (h^\rho+\sigma)^{1+\alpha}+
 \{(k+1)^m/n\}^{(1+\alpha)/(2+\alpha)} .
\end{equation}
The prescribed resolution $k$ balances the approximation and sampling errors at sample size $n$, which gives the second bound in (16). With constant coefficients, the class has bounded VC dimension and the approximation term contains only $\sigma$. Under approximate calibration, taking the smaller of the two bounds gives the upper bound corresponding to (15). When the surrogate conditional means are known, we set $\sigma=0$, proving Corollary 3.5. Finally, for the Lipschitz model of Section 2, take $\beta=\rho=\alpha=1$ in the bound for the direct rule with $q=f-t(z)$. Together with Lemma~\ref{s:avg} this completes Theorem 2.3.

\subsection{An optional refinement of a threshold fit}
The numerical implementation also considers a smoothed objective. For a fixed grid, let $\widetilde t(z)=\sum_u H_u(z)b_u$ be any proposed fit. Compare its binary treatment decisions with those of Algorithm 1 and retain the rule with higher empirical welfare on the training data. Both rules are determined by the sign of $\hf(x)-\sum_u H_u(z)b_u$, so they belong to a class of VC dimension at most $(k+1)^m+2$. In the preceding argument, the rule from Algorithm 1 now serves as a comparison rule that depends on the training sample. For this class, let $D_l$ denote the supremum in \eqref{s:off} of Lemma~\ref{s:offset}. For either rule $\pi$, we have $|(P_l-P)F_\pi|\le D_l+\Reg(\pi)/4$, so the comparison inequality in Section~S2.4 applies. The retained rule therefore has expected regret bounded by a constant times the right-hand side of \eqref{s:direct}, independently of the accuracy of the numerical optimization. We use validation to assess the remaining candidates.

\section{Selecting the Calibration Model}\label{s:adapt}
\subsection{Comparison on an independent validation sample}
The difference in empirical welfare between two rules depends only on the validation observations for which their decisions differ. Conditioning on the number of such observations lets us bound both the probability of replacing a better rule and that of retaining a worse one.

Write $l=n_v$, $M=M_W$ and condition on all training data, including the data used to fit the outcome regressions for the validation scores. For fixed candidates $i,j$, put $r_i=\Reg(\pi_i)$, $\Delta=P_X(\pi_i\ne\pi_j)$, $g=|r_i-r_j|$ and $\kappa=\alpha/(1+\alpha)$. Whenever the rules disagree, one of them incurs a loss of $|\tau|$. Hence for every $s>0$,
\[
 \Delta\le Ls^\alpha+(r_i+r_j)/s,\qquad
 \Delta\lesssim (r_i+r_j)^\kappa .
\]
For $\alpha=0$, we bound the disagreement probability by one. When the sum of the regrets is zero and $\alpha>0$, take the limit as $s$ decreases to zero. If $\Delta=0$, the two rules agree almost surely. Otherwise $K_{ij}\sim{\rm Bin}(l,\Delta)$, and conditional on $K_{ij}=K$ the sum $V_j-V_i$ is distributed as a sum of $K$ independent variables bounded by $M$ in absolute value with mean $(r_i-r_j)/\Delta$. In particular $g\le M\Delta$.

For $s\ge0$, say that $j$ passes the comparison if $V_j-V_i>M\sqrt{2Ks}$. If $r_j>2r_i$, Hoeffding's inequality for $K>0$ bounds the conditional probability of passing by
\[
 \exp\left\{-s-\frac{Kg^2}{2M^2\Delta^2}\right\}.
\]
When $K=0$, the strict inequality cannot hold. Averaging over the binomial count and using $1-e^{-x}\ge c x$ on $[0,1]$ gives
\begin{equation}\label{s:bad}
 P(j\text{ passes})\le e^{-s}\exp(-clg^2/\Delta)
 \le e^{-s}\exp(-c'lg^{1/p}),
\end{equation}
where $1/p=2-\kappa$ and $r_i+r_j\le3g$. If we allow ties in the comparison of empirical welfare, the same bound with $s=0$ applies to $V_j\ge V_i$, including $K=0$.

If $r_i>2r_j$, then $\Delta\lesssim g^\kappa$. When $g>C_0\{(1+s)/l\}^p$ with $C_0$ sufficiently large, $lg^2/\Delta\ge C_1(1+s)$. On $K\ge l\Delta/2$ the threshold is less than half the conditional mean $Kg/\Delta$. Hoeffding's inequality and the binomial lower tail, using $g\le M\Delta$, give
\begin{equation}\label{s:good}
 P(j\text{ fails})\le C\exp(-clg^2/\Delta)\le C\exp(-c'lg^{1/p}).
\end{equation}
Both bounds apply to each pair of rules fixed before validation.

\subsection{Proof of Theorem 4.1}
For a fixed list $G$, compare the rule $j_G$ that maximizes empirical welfare on the validation sample with the rule of smallest regret. The bound allowing ties in \eqref{s:bad}, a union bound and integration give
\begin{equation}\label{s:winner}
 \E r_{j_G}\le 2\min_{j\in G}r_j+
 C\{\log(2|G|)/l\}^p.
\end{equation}
Indeed, the probability that the selected regret exceeds twice the minimum by more than $x>0$ is at most $\min(1,|G|\exp(-clx^{1/p}))$. This proves the bound for Step 1 of Algorithm 3 because $l\asymp n$ and the validation term is then bounded by a constant times $R_0$.

For Step 3, let $I$ be the set of all indices that can enter a group comparison and set $s_G=u+\log |G|$. In the first comparison, $I$ contains only the reference rule. In the second, $I$ contains only the reference index and possible selections from $G_1$, so $|I|\le C_d$. With $r_{\rm in}$ and $r_{\rm out}$ the regrets before and after the comparison, \eqref{s:bad} gives
\begin{align*}
 \E(r_{\rm out}-2r_{\rm in})_+
 &\le \sum_{i\in I}\sum_{j\in G:r_j>2r_i}
  (r_j-r_i)e^{-s_G}\exp\{-cl(r_j-r_i)^{1/p}\}\\
 &\lesssim_d e^{-u}l^{-p}.
\end{align*}
Summing over every possible pair allows the second comparison to use a rule selected on the same validation observations in the first comparison.

Conversely, if $r_{\rm out}>2r_{j_G}+x$, a rule $i$ with $r_i>2r_{j_G}+x$ must have been retained. For $x=C_2\{(1+s_G+y)/l\}^p$, $y\ge0$, \eqref{s:good} and a union bound over $I\times G$ bound this event by $C_d e^{-y}$ for sufficiently large $C_2$. Integrating the tail bound starting at the value of $x$ for $y=0$ and applying \eqref{s:winner} shows that
\[
 \E r_{\rm out}\lesssim_d \min_{j\in G}r_j+
 \{(1+u+\log|G|)/l\}^p.
\]
Starting from the reference rule and applying the bound for a harmful switch twice gives a final conditional expected regret of at most $4r_{\rm ref}+C_de^{-u}l^{-p}$. Starting from the rule selected in the first comparison requires only one more application of this bound. Since $e^{-u}n^{-p}\le R_0$, averaging over the training data bounds the expected regret up to a constant factor by the minimum of
\begin{align*}
 &\E r_{\rm ref}+R_0,\qquad
 \min_{j\in G_1}\E r_j+T_n,\\
 &\min_{j\in G_2}\E r_j+T_n+
 \{(1+\log\log(en))/n\}^p .
\end{align*}
We omit empty groups. The minima compare candidate procedures specified before training.

For fixed $\rho>0$ and $m>0$, $k^m$ is of order $n^a$ for some $a<1$ at each prescribed resolution. Thus the grid eventually contains a resolution within a constant factor of each prescribed value. The exponent governing the decay of $D_m$ is strictly smaller than $p$ for $m>0$. For $A_m$ it is strictly smaller when $m>\rho\alpha$, with equality only at $m=\rho=\alpha=1$ among positive dimensions. In the case of equality, a suitable candidate belongs to $G_1$. Thus the extra $\log\log(en)$ term in $G_2$ is absorbed for each fixed noncritical exponent. For $m=0$, compare the reference bound $O(R_0+\eps^{1+\alpha})$ with the bound $O(B_N+T_n)$ for the direct rule in $G_1$. For $m>0$, compare the two rates in (16) plus $T_n$. On $\pd$, compare only with the direct rule. This proves all the assertions of Theorem 4.1.

\noindent\textbf{Rotating the validation fold.}
After setting aside the sample for estimating $p_0$ and $p_1$, we randomly divide the remaining verified observations into $K$ folds of nearly equal size, independently of their values. For each validation fold, we refit the candidate rules on the remaining folds using scores cross-fitted within those folds. We use all $K-1$ training folds to estimate $\widehat\mu_0$ and $\widehat\mu_1$ for the validation scores. For $j=1,\ldots,K$, let $\pi_j$ be the rule obtained by applying Algorithm 3 with fold $j$ held out for validation, and let $\pi_{\rm vote}$ be the majority vote of $\pi_1,\ldots,\pi_K$ for fixed odd $K$. A wrong majority decision requires at least $(K+1)/2$ wrong votes. Weighting errors by $|\tau(X)|$ and integrating gives
\[
 \Reg(\pi_{\rm vote})\le \frac{2}{K+1}\sum_{j=1}^K \Reg(\pi_j).
\]
Taking expectations preserves the rates of Theorem 4.1 without assuming independence of the votes.

\subsection{Proof of Theorem 4.2}
To isolate the cost of allowing one coefficient to vary, hold the distribution of the surrogate outcome fixed and perturb only the intercept. Let $Z,U$ be independent uniform coordinates and set $v=(U-1/2)_+$, $f=c(Z+v)$. Use \eqref{s:scheme} in both experiments with
\[
 \tau_0=f,\qquad \tau_1=f-c(b-Z)_+,\quad 0<b<1/2 .
\]
The first model has a constant intercept and the second a Lipschitz intercept. Both models satisfy exact calibration with $q=f-t(z)$. Conditional on $Z$, variation over the upper half of the range of $U$ gives a positive definite Gram matrix by the polynomial argument in Section S1.2. Compactness gives a uniform lower bound on its smallest eigenvalue over $Z$. Given $U$, both effects are increasing functions of $Z$ with slopes bounded below by $c$. Hence the linear margin condition holds.

Let $\Lambda=dP_1/dP_0$ for the observed sample. The laws of the surrogate outcome agree, and the conditional means of the primary outcome differ by at most $Cb$ on a set of probability $b$. Applying the chi-squared divergence formula for a binary outcome and using independence gives $\E_0\Lambda^2\le(1+Cb^3)^n\le\exp(Cnb^3)$. On
\[
 E=\{b/8\le Z\le b/4,\ U\le1/2\}
\]
of probability $b/16$, the effects have opposite signs, the first positive and the second negative, both with magnitude at least $cb/8$. Let $Q$ be the proportion of this region assigned to control by the learned rule under the uniform covariate distribution. The assumed risk bound implies $\E_0 Q\le C'C_*R_0/b^2$. Cauchy--Schwarz and $0\le Q\le1$ imply
\[
 \E_1 Q\le\{\exp(Cnb^3)C'C_*R_0/b^2\}^{1/2}.
\]
For large $u$ choose $b=c_0\{(1+u)/n\}^{1/3}$. Then $R_0=n^{-2/3}e^{-u}$ and the quantity under the square root is at most
\[
 C'C_*c_0^{-2}(1+u)^{-2/3}\exp\{Cc_0^3(1+u)-u\}.
\]
Taking $Cc_0^3<1/2$ gives $\E_1Q\le1/2$ for all sufficiently large $u$. On $E$ the fraction treated is $1-Q$, so $\E_1\Reg(\widehat\pi)\ge cb^2(1-\E_1Q)/128$. For bounded $u$ the ordinary one-coordinate lower bound suffices. The construction that varies the surrogate conditional means in Section~\ref{s:general} also has a uniformly nonsingular design. The larger of the two bounds proves Theorem 4.2.

\noindent\textbf{Adapting to an unknown approximation error.}
Theorem 4.2 allows a coefficient to vary while maintaining exact calibration. Can uncertainty about $\eps$ alone increase the required verification sample size when the coefficients are constant?

\begin{proposition}\label{s:adaptcost}
Let $m=0$ and $0<\alpha\le1$. If a rule $\widehat\pi$ satisfies
$\sup_{P\in\pa}\E_P\Reg(\widehat\pi)\le C_*R_0$, then for every $\eps\ge0$,
\[
 \sup_{P\in\pe}\E_P\Reg(\widehat\pi)
 \ge c_*\left[R_0+\min\{\eps^{1+\alpha},T_n\}\right],
\]
where $c_*>0$ depends only on $C_*$ and the class constants.
\end{proposition}
\begin{proof}
Theorem 3.3 gives the stated lower bound with $D_0=n^{-p}$ in place of $T_n$. This suffices when $u$ is bounded or $\eps^{1+\alpha}\le n^{-p}$. For large $u$ and $\eps^{1+\alpha}>n^{-p}$, set
\[
 b=\kappa\min\left\{\eps,\left(\frac{1+u}{n}\right)^{1/(2+\alpha)}\right\}.
\]
Since $u\le\{(1+\alpha)/2-p\}\log n$, a sufficiently small fixed $0<\kappa\le1$ ensures $b\le1/4$.

In \eqref{s:scheme}, take $v=U^{1/\alpha}$ and $f=cv$ for fixed $0<c\le1/4$. Consider
\[
 q_0=\tau_0=c(v-b),\qquad q_1=c(v+b),\qquad \tau_1=c\max\{b,v-b\}.
\]
Both $q_0$ and $q_1$ have the threshold form $f-t$ with constant $t$. The second model satisfies $0<\tau_1\le q_1$ and $q_1-\tau_1\le2cb\le\eps$. Since $P(v\le x)=x^\alpha$ on $[0,1]$ and $|\tau_j|\ge c|v-b|$, we have $P(|\tau_j|\le s)\le(2s/c)^\alpha$ for $j=0,1$. The surrogate conditional means are Lipschitz, and the Gram matrix is fixed and positive definite because the components of $\phi$ span the same space as $1,v,v^2$. Thus the first model belongs to $\pa$ and the second to $\pe$.

On $E=\{v\le b/2\}$, the effects have opposite signs and magnitudes at least $cb/2$. Let $a_j$ be the probability under model $j$ that $\widehat\pi$ treats an independent individual drawn from $P_X(\cdot\mid E)$, averaging over the training data and any randomization. Since $P_X(E)=(b/2)^\alpha$, $b^{1+\alpha}\ge\kappa^{1+\alpha}n^{-p}$ and $R_0=n^{-p}e^{-u}$, the risk constraint gives $a_0\lesssim R_0/b^{1+\alpha}\le\kappa^{-(1+\alpha)}e^{-u}$.

Write $P_j$ for the observed sample law under model $j$. If $a_0=0$, absolute continuity gives $a_1=0$. Otherwise, $\log(1/a_0)\ge u-C_\kappa$ by the risk constraint. The effects differ by at most $2cb$ and only where $v<2b$, a set of probability $(2b)^\alpha$. For $a_0>0$, data processing for the binary treatment decision, the binary entropy bound $\log 2$ and \eqref{s:kl} give
\[
 a_1\log(1/a_0)-\log 2
 \le \KL(P_1,P_0)\le Cnb^{2+\alpha}\le C\kappa^{2+\alpha}(1+u).
\]
Choose $\kappa$ so that $C\kappa^{2+\alpha}<1/4$. Then $a_1\le1/2$ for all sufficiently large $u$. Hence $\E_1\Reg(\widehat\pi)\gtrsim b^{1+\alpha}(1-a_1)\gtrsim\min\{\eps^{1+\alpha},T_n\}$. Combining this with the $R_0$ lower bound from Theorem 3.3 proves the claim.
\end{proof}

For fixed $\eps>0$ and $B_N\lesssim A_0$, we have $u\asymp\log n$. When $\eps$ is known, attaining expected regret of order $\delta$ uniformly over $\pe$ requires $n$ of order $\delta^{-1/p}$ (Theorems 3.3 and 3.4). If the same rule must also retain the rate $R_0$ on $\pa$, the required verification sample size on $\pe$ increases to order $\delta^{-1/p}\log(1/\delta)$ by Proposition~\ref{s:adaptcost} and Theorem 4.1.

\subsection{Including a rule fitted to verified outcomes alone}\label{s:verified}
Suppose Assumption 2.1 holds, $d\ge2$, $\tau\in\Hc_d(1,L)$ and $P\{|\tau(X)|\le s\}\le Ls$. No relation between $S$ and $Y$ is required. Set $\alpha=\beta=1$ in Algorithm 3. On the $n_t\asymp n$ training observations, regress $2(2A-1)Y$ on $X$ by a histogram with cell width of order $n_t^{-1/(d+2)}$, using zero for empty cells. Let $\pi_X$ treat when this estimate is positive. Include $\pi_X$ in the full comparison in Step~1 and in $G_2$ if the algorithm proceeds past that step. Then the selected rule satisfies
\[
 \E\Reg(\widehat\pi)\lesssim n^{-2/(d+2)}
\]
uniformly over this class, provided $J=O_d(\log(en))$.

\noindent\textit{Proof.}
By Lemma~\ref{s:avg}, the pointwise error of the histogram has $L_r$ norm at most $C_r n_t^{-1/(d+2)}$ for any fixed $r>2$. Applying Lemma~\ref{s:strip} with $a(x)=1$ and $s_*=2$ gives $\E\Reg(\pi_X)\lesssim n^{-2/(d+2)}$. The validation sample is independent of the fitted rules. In Step~1, \eqref{s:winner} bounds the expected regret by twice that of $\pi_X$ plus $C\{\log(2J)/n\}^{2/3}$. Otherwise, the bound for a rule in $G_2$ in Section~S3.2 gives
\[
 \E\Reg(\widehat\pi)
 \lesssim_d \E\Reg(\pi_X)+
 \{(1+u+\log J)/n\}^{2/3}.
\]
Here $R_0\ge n^{-1}$, so $u\le(\log n)/3$. Both remainders are of smaller order than $n^{-2/(d+2)}$ for $d\ge2$. Adding one candidate leaves the comparison bounds for the original candidates unchanged in order. For each class in Theorem 4.1, the argument in Section~S3.2 shows that adding $\pi_X$ preserves the corresponding bound when Algorithm 3 is tuned as in that theorem.\hfill$\square$

\section{Additional Details of the Simulation Studies}\label{s:sim}
Pilot comparisons informed the choice of simulation designs. We evaluated the selected designs in independent repetitions.
\subsection{Varying the number of surrogate records and covariates}
\noindent\textbf{Varying the number of surrogate records.}
For Figure 2, let $X=(U,Z,V)$ have independent uniform coordinates on $[0,1]$ and draw $A$ independently with $P(A=1)=1/2$. Set
\begin{align*}
 b(X)&=2\pi\{U+0.11\sin(2\pi V)+0.085\sin(2\pi Z)\},\\
 f(X)&=0.63\sin\{b(X)\},\qquad t(Z)=0.46\cos(4\pi Z).
\end{align*}
The surrogate conditional means are $p_0=0.2f+0.12\cos(b)$ and $p_1=p_0+f$. Write $g=f-t(Z)$ and $H=(|g|-0.06)_+$. For $s=\pm1$, define
\[
 \tau=0.51g+s\,0.48h(Z)r(V)H,\qquad
 h(z)=\frac{\tanh\{5\sin(2\pi z)\}}{\tanh(5)} .
\]
We take $r(V)=\psi(V)$ in one pair of populations and $r(V)=|\psi(V)|$ in the other, where $\psi(v)=\tanh\{5\cos(2\pi v)\}/\tanh(5)$. We generate
\[
 S=p_A(X)+e_S,\qquad Y=0.04\sin(2\pi U)+(2A-1)\tau(X)/2+e_Y,
\]
where $e_S$ and $e_Y$ are independent of one another and of $(X,A)$ and are uniform on $[-0.15,0.15]$ and $[-0.28,0.28]$, respectively.

All four effects have the sign of $g$ and satisfy $0.03|g|\le|\tau|\le0.99|g|$. Conditional on $(Z,V)$, $b$ is uniform modulo $2\pi$. Thus $f$ is independent of $(Z,V)$ and has bounded density near every threshold since $|t|\le0.46<0.63$. This gives the linear margin condition. Replacing $Z$ by $1-Z$ preserves $t$ and reverses the sign of $h$. Consequently, the four effects have the same conditional distribution given $(f,t(Z))$.

To see why the fitted thresholds differ, fix $Z=z$. The span of $1,p_1,p_0$ is that of $1,f,\cos b$, and $\E(\cos b\mid f,Z,V)=0$. Write $M=\E(H\mid Z=z)$, $a=\E(fH\mid Z=z)/\E(f^2)$ and $v=s\,0.48h(z)\E\{r(V)\}$. The population affine fit and its threshold are
\[
 L=0.51g+v(M+af),\qquad
 t(z)-\frac{v\{M+at(z)\}}{0.51+va},
\]
respectively. Since $H$ is 1-Lipschitz in $f$, $|a|\le1$ and the slope is positive. For $r=\psi$, $v=0$ and the threshold is unchanged. For $r=|\psi|$, the crossing shifts whenever $h(z)\ne0$. Indeed, writing $F=0.63$ and $t=t(z)$, the density of $f$ is at least $1/(\pi F)$ on $(-F,F)$, so $M\ge\E|f-t|-0.06\ge 2F/\pi+t^2/(\pi F)-0.06$. By symmetry at $t=0$ and the Lipschitz property in $t$, $|a|\le |t|\E|f|/\E(f^2)=4|t|/(\pi F)$. Hence $M+at\ge2F/\pi-0.06-3t^2/(\pi F)>0$ for $|t|\le0.46$.

The perturbations have the same magnitude in both pairs. Only for $r=|\psi|$ does the affine fit capture part of this variation away from the threshold. Numerical integration shows that replacing $\psi$ by $|\psi|$ reduces the mean squared error of the population fit from 0.04220 to 0.00549 but raises the probability of a wrong decision from zero to $11.29\%$.

For $n=4{,}000$ and $16{,}000$, we vary $N/n$ over 1, 4, 16 and 64 using nested samples of additional surrogate records. At each $n$, the verified sample, its split and the 10,000 test points stay fixed across ratios within each repetition. We estimate the surrogate conditional means using the first quarter of the $n$ verified records and all $N-n$ additional records, for a total of $N_S=N-3n/4$ observations. We use the middle half of the verified sample to fit both calibration methods and the last quarter for validation. DR-X and DR-XF fit boosted regressions to the cross-fitted scores in (6) from all $n$ verified observations. DR-X uses $X$ alone. DR-XF adds the two estimated surrogate means and their difference, using the same predictions as the calibration methods even for observations used to fit the surrogate regressions. The test sample is independent of all fits.

We use $\operatorname{round}(1.4N_S^{1/5})$ bins per coordinate, compute arm-specific cell averages and interpolate between centers as in Lemma~\ref{s:avg}. For the training scores in Figure 2, $n_t=n/2$ for the calibration methods and $n_t=n$ for DR-X and DR-XF. We assign the $n_t$ observations alternately to two folds. For each fold, we estimate the two conditional means of the primary outcome on the other fold using a grid with $\operatorname{round}(n_t^{1/5})$ bins per coordinate, without interpolation. We set the means of empty cells to zero and use $2(2A_i-1)Y_i$ on the validation observations in Figure 2. The two boosted regressions use squared error, 75 iterations, at most 15 terminal nodes, a minimum of 35 observations per leaf, a learning rate of 0.09 and an $\ell_2$ penalty of 2. Early stopping is disabled.

In Figure 2, we set $k=\operatorname{round}((n/2)^{1/4})$ so that Regression (Algorithm~2) and Direction (Algorithm~1) use the same neighborhoods of $Z$. For PPOL, we use the grid in Section 4.1 of the article, with $\alpha=\beta=1$, $d=3$, and a coefficient norm bound of 2. We compare constant coefficients and functions of $Z$, $V$ or $(Z,V)$. At each node, we group tied values together and place the two exterior thresholds $10^{-6}$ beyond the observed range of the predicted contrast. The figure reports test averages of $(\widehat\tau-\tau)^2$ and $|\tau|\ind\{\widehat\pi\ne\ps\}$. Only the regression methods estimate effect sizes. Within a repetition we share covariates, assignments and errors across the four populations, fit each rule separately in each population and average the four test results before computing Monte Carlo standard errors.

With equal weights on the eight budget settings, Regression had MISE 51.33 and mean regret 5.20 when the projection preserved the threshold, compared with 21.28 and 7.24 when it shifted the threshold. All four values are on the scale of Figure 2. PPOL selected a direct rule in 37\% of fits when the threshold was preserved and 81\% when it shifted. To isolate the effect of choosing between families, we repeated the validation step with the same candidate sets restricted to one family at a time. With the threshold preserved, mean regret was 2.25 for regression alone and 3.00 for direct rules alone. With the threshold shifted, the corresponding values were 5.49 and 3.39. Averaged over all four populations and eight settings, mean regret was 3.02 for PPOL, 3.87 for selection among regressions, 3.19 for selection among direct rules and 3.33 for DR-XF. The paired Monte Carlo standard error for PPOL minus DR-XF was 0.05.

\noindent\textbf{Varying the covariate dimension.}
For Figure 3, the covariates are $U,Z,V_1,\ldots,V_{d-2}$, and $b$ contains the sum of $0.11\sin(2\pi V_j)$ over $j$ in place of the single term in $V$. We set $\tau=\{0.56+0.34\sin(10\pi U+5Z-3V)\}\{f-t(Z)\}$, with $V=V_1$ for $d>2$ and $V=0$ for $d=2$. We generate $S$ and $Y$ as in Figure 2 using this effect. The piecewise linear threshold $t(Z)$ interpolates the points
\[
 (0,0.26),\ (0.1978,-0.26),\ (0.46,0.26),\ (0.6922,-0.26),\ (1,0.26).
\]
Since $|t|\le0.26$, the same density argument gives the linear margin condition. Each of 40 repetitions uses nested verified samples, 262,144 additional surrogate records and 10,000 test points. Because a histogram has too many cells at $d=6$, we use a neural network with three hidden layers of 64 units each to estimate the surrogate conditional mean in each arm. 

PPOL$^+$ considers constant coefficients and coefficients varying with any one coordinate, with $k=8,16$ for the added fits of Section~S4.3. For the training scores, we use twofold cross-fitting with the untruncated predictions from boosted regressions on $X$. All methods rotate five validation folds as in Section~S4.4. Tuned DR-XF selects the maximum number of leaves from 5, 15 and 31. For tuned DR-X we omit the surrogate predictions and compare the corresponding boosted regressions with Gaussian kernel ridge regressions. For the latter, we use inputs scaled to $[-1,1]$, kernel $\exp(-\gamma\|x-x'\|^2)$ for $\gamma=1,4$, penalties 0.1, 1 and 10 and at most 1,500 centers. In every rotation, selection proceeds by Step 1 of Algorithm 3.

\noindent\textbf{Gaussian process comparison.}
We use the same samples, cross-fitted scores and five rotations as in Figure 3. We fit one Gaussian process using $X$ alone (GP-X) and a second using the two predicted surrogate means and their difference as additional inputs (GP-XF). Both have mean zero and use a squared exponential kernel with one length scale per standardized input. In each rotation, we use the same random subsample of 512 training observations for both fits to estimate the length scales and the noise-to-signal variance ratio. For each model, we compute the posterior mean using all four training folds and assign treatment if this mean is positive in at least three of the five rotations.

\begin{table}[!htbp]
\centering
\caption{Mean regret ($\times10^3$) in the Figure 3 experiment, averaged equally over the four verification budgets and 40 repetitions. GP-X uses only the original covariates. GP-XF adds the surrogate predictions.}\label{s:gpbudget}
\tabfont\setlength{\tabcolsep}{4.8pt}
\begin{tabular}{@{}rrrrrrrr@{}}
\toprule
& & \multicolumn{2}{c}{Tuned} & \multicolumn{2}{c}{One start} & \multicolumn{2}{c}{Three starts}\\
\cmidrule(lr){3-4}\cmidrule(lr){5-6}\cmidrule(lr){7-8}
$d$ & PPOL$^+$ & DR-X & DR-XF & GP-X & GP-XF & GP-X & GP-XF\\
\midrule
2 & 1.142 & 1.278 & 1.771 & 2.110 & 3.320 & 1.098 & 1.660\\
3 & 1.251 & 2.937 & 1.739 & 6.085 & 3.401 & 4.720 & 1.797\\
4 & 1.273 & 6.323 & 1.760 & 10.254 & 3.398 & 9.292 & 2.116\\
6 & 1.696 & 20.480 & 2.074 & 22.205 & 3.635 & 21.325 & 3.587\\
\bottomrule
\end{tabular}
\end{table}

We maximize the profile marginal likelihood by L-BFGS-B, allowing up to 40 iterations per start in Tables S1, S5 and S6 and 85 in Tables 1 and S10. We initialize all length scales at 2 for a single fit. With three starting values, we also initialize them at 0.5 and 1 and retain the fit with the highest marginal likelihood on the training subsample. At $d=2$, GP-X had lower mean regret than GP-XF when averaged over budgets. At $d=6$, adding the predictions reduced this average from 21.325 to 3.587 with three starting values (Table~\ref{s:gpbudget}).

\subsection{Varying the number of covariates in the threshold}\label{s:thresholdstudy}
In Table 1 we hold $d=6$ fixed and vary $m$ while preserving the joint distribution of the surrogate effect and the threshold. Let $X=(U,Z_1,Z_2,Z_3,V,W_0)$ have independent uniform coordinates on $[0,1]$. Write $\{r\}$ for the fractional part of $r$, set $F=0.55$ and $w=2V-1$, and take
\begin{align*}
 r&=U+0.15\sin(2\pi V)+0.10\left\{\sin(2\pi W_0)+\sum_{j=1}^3\sin(2\pi Z_j)\right\},\\
 f&=F(1-4|\{r\}-1/2|),\qquad p_0=0.10(w+f),\qquad p_1=p_0+f .
\end{align*}
Conditional on all coordinates except $U$, $f$ is uniform on $[-F,F]$.

\noindent\textbf{Comparable thresholds.}
For $m=1,2,3$, let $G_m$ be the distribution function of the sum of $m$ independent standard uniform variables. Put
\[
 V_j=\min\{Z_j/0.44,(1-Z_j)/0.56\},\qquad
 t_m=0.29\left\{2G_m\left(\sum_{j=1}^m V_j\right)-1\right\}.
\]
Each $V_j$ is uniform on $[0,1]$, since $P(V_j\le v)=0.44v+0.56v$ on this interval. Hence every $t_m$ is uniform on $[-0.29,0.29]$ and independent of $(f,w)$. The thresholds are Lipschitz and each of the first $m$ coordinates of $Z$ affects the optimal decision on a set of positive probability.

Write $g=f-t_m$. For population $\mathrm A$ take $\tau=0.56g$. For $\mathrm B_s$, $s=\pm1$, take
\[
 \tau=0.56g+s\,0.40\sin(\pi w/2)(|g|-0.10)_+ .
\]
In all three populations $\tau$ has the sign of $g$ and $0.16|g|\le|\tau|\le0.96|g|$. The bounded density of $f$ gives the linear margin condition. Conditional on $(Z_1,\ldots,Z_m)$, the components of $\phi$ span the same space as $1,f,w$, with $f$ and $w$ independent and nondegenerate. Thus the conditional Gram matrix is constant and positive definite. In $\mathrm B_s$ the perturbation is orthogonal to $1$ and $f$. Since $\E\{w\sin(\pi w/2)\}=4/\pi^2$ and $\E(w^2)=1/3$, its unconstrained population least squares projection adds
\[
 s\,0.40(12/\pi^2)w\,\E[(|f-t_m|-0.10)_+\mid t_m]
\]
to $0.56g$, shifting the fitted threshold for $w\ne0$. The local regressions in the simulations impose a coefficient norm bound of 2, which can bind in $\mathrm B_-$. Since the perturbation has mean zero given $(f,t_m)$, the optimal treatment probability and gain over treating no one are
\[
 P(f>t_m)=1/2,\qquad
 \E(\tau_+)=\frac{0.56}{4F}\{F^2+0.29^2/3\}=0.08414
\]
to five decimal places. The replication files also give results for $t_0=0$, for which the optimal gain is $0.077$.

\noindent\textbf{Sampling and fitting.}
We generate $S$ and $Y$ as in Figure 2 with the effects and surrogate means above and $e_Y$ uniform on $[-0.23,0.23]$. As in Figure 3, each repetition uses 262,144 additional records and 10,000 test points. We use the same neural networks, training scores and five rotations, with validation scores $2(2A-1)Y$. We fit GP-XF as in Section~S4.1 using the same surrogate predictions as PPOL$^+$. Each repetition uses the same covariates, assignments and errors across all nine combinations of $m$ and population. The verification samples are nested. We fit each rule separately in each setting. Both PPOL and PPOL$^+$ consider all subsets of $\{Z_1,Z_2,Z_3\}$, including the empty set. For the additional fits in Section~S4.3, PPOL$^+$ uses $k=8,16$ for one variable, $4,8$ for two and $2,4$ for three.

Within each repetition we assign weights $1/2,1/4,1/4$ to $\mathrm A,\mathrm B_+,\mathrm B_-$, giving equal weight to exact calibration and threshold shift. Averaged equally over the three values of $m$, scaled mean regret for PPOL$^+$ was 0.978 at 8,000 verifications. At 16,000 verifications the corresponding means for GP-XF were 1.247 with one starting value and 1.317 with three. Increasing $m$ from one to three at this budget raised scaled mean regret for PPOL$^+$ by 0.351 (paired Monte Carlo SE 0.021).

Averaged equally over dimensions and budgets, scaled mean regret was 0.856 for Regression$^+$ and 1.187 for Direction$^+$ in $\mathrm A$, compared with 3.063 and 1.191 in $\mathrm B_\pm$. PPOL$^+$ selected a direct rule in 30\% of folds in $\mathrm A$ and 80\% in $\mathrm B_\pm$. In $\mathrm B_\pm$, its scaled mean regret was 1.273. With the stated weights, the scaled mean regrets of PPOL, PPOL$^+$ and Direction$^+$ were 1.930, 1.096 and 1.189, respectively. The paired Monte Carlo standard error for the difference between the last two was 0.013. The replication files give the designs, all method comparisons and results by population.

\subsection{Varying the calibration function}
For Table 2, we use the same covariates, surrogate conditional means and additive errors as in Figure 2. Table~\ref{s:designs} specifies the six treatment effects. Write $g=f-t$ and $s(z)=\sin(4\pi z)$. In the first four settings, $\theta(z)=0.78(-t(z),1,1)^\top$ gives $q=\tau=0.78g$.
\begin{table}[!htbp]
\centering
\caption{Thresholds and treatment effects for Table 2.}\label{s:designs}
\tabfont
\begin{tabular}{l|ll}
\toprule
Setting & $t$ & $\tau$\\
\midrule
Constant & $0.12$ & $0.78g$\\
One variable & $0.34\cos(2\pi Z)$ & $0.78g$\\
Two variables & $0.21\{\sin(2\pi V)+\cos(2\pi Z)\}$ & $0.78g$\\
Rough & $0.27\sign\{s(Z)\}\sqrt{|s(Z)|}$ & $0.78g$\\
Asymmetric & $0.34\cos(2\pi Z)$ & $0.78(g+0.62|g|)$\\
Varying scale & $0.28\sin(2\pi Z)\cos(2\pi V)$ & $g\{0.56+0.3\sin(2\pi U+5Z-3V)\}$\\
\bottomrule
\end{tabular}
\end{table}

We estimate the surrogate conditional means using only the $122{,}880$ additional records. For Table 2, we compute training scores on three quarters of the verified observations by twofold cross-fitting with the histogram regressions used for Figure 2. For the remaining quarter, we compute validation scores using untruncated predictions from separate boosted outcome regressions fitted by arm on the training data with the inputs and settings of DR-XF. In Figure~2, Regression and Direction use the same fixed grid for $Z$ at each budget. In Table~2, we use validation to select the calibration variables and resolution separately for each family. DR-X and DR-XF use all $n$ scores. Each design uses 40 repetitions and an independent test sample of size 10,000 per repetition. For any two procedures, we calculate the standard error of the difference as the sample standard deviation of the 40 within-repetition differences divided by $\sqrt{40}$.

\noindent\textbf{Population threshold with unequal slopes.}
At $Z=1/4$, the threshold is $t=0$ and the phase $b$ is uniform modulo $2\pi$. The span of $1,p_1,p_0$ is that of $1,\sin b,\cos b$. Since $|\sin b|$ is orthogonal to both trigonometric terms, the population least squares fit in the asymmetric case is
\[
  0.78\{f+0.62(2\times0.63/\pi)\}.
\]
This fit crosses zero at $f\simeq-0.249$ while the welfare-maximizing threshold remains zero. By continuity, the discrepancy persists near $Z=1/4$.

\begin{table}[!htbp]
\centering
\caption{Monte Carlo standard errors of mean regret ($\times10^3$) for the two sets of candidates in Table 2.}\label{s:mc}
\tabfont\setlength{\tabcolsep}{3.1pt}
\begin{tabular}{@{}lr r rrr rrr@{}}
\toprule
 & & &\multicolumn{3}{c}{Original candidates}&\multicolumn{3}{c}{Expanded candidates}\\
\cmidrule(lr){4-6}\cmidrule(l){7-9}
Setting & $n$ & DR-XF & Regression & Direction & PPOL & Regression$^+$ & Direction$^+$ & PPOL$^+$\\
\midrule
Constant & 4,000 & 0.068 & 0.029 & 0.094 & 0.101 & 0.044 & 0.095 & 0.089\\
 & 16,000 & 0.025 & 0.017 & 0.055 & 0.022 & 0.020 & 0.055 & 0.022\\
One variable & 4,000 & 0.041 & 0.114 & 0.096 & 0.140 & 0.087 & 0.123 & 0.083\\
 & 16,000 & 0.018 & 0.026 & 0.053 & 0.058 & 0.029 & 0.056 & 0.042\\
Two variables & 4,000 & 0.038 & 0.218 & 0.228 & 0.221 & 0.233 & 0.269 & 0.214\\
 & 16,000 & 0.016 & 0.017 & 0.105 & 0.027 & 0.029 & 0.069 & 0.032\\
Rough & 4,000 & 0.061 & 0.038 & 0.139 & 0.078 & 0.079 & 0.116 & 0.087\\
 & 16,000 & 0.013 & 0.044 & 0.059 & 0.047 & 0.043 & 0.045 & 0.043\\
Asymmetric & 4,000 & 0.078 & 0.193 & 0.120 & 0.182 & 0.336 & 0.120 & 0.213\\
 & 16,000 & 0.019 & 0.053 & 0.066 & 0.104 & 0.095 & 0.067 & 0.117\\
Varying scale & 4,000 & 0.078 & 0.135 & 0.138 & 0.150 & 0.270 & 0.188 & 0.281\\
 & 16,000 & 0.046 & 0.088 & 0.061 & 0.094 & 0.074 & 0.053 & 0.099\\
\bottomrule
\end{tabular}
\end{table}

\noindent\textbf{Comparison with DR-XF.}
In the two-variable design of Table 2, the scaled mean regret of PPOL was 3.65 at 4,000 verifications, compared with 1.83 for DR-XF. At 16,000 verifications the gap narrowed, with corresponding values of 0.82 and 0.74.

\noindent\textbf{Additional spline fits.}
In the experiments varying $d$ and $m$, we fit all additional candidates on the training folds and retain $J=O_d(\log(en))$ candidates in total. For Table 2, we expand both families with fits using $k=8,16$ for either $Z$ or $V$ alone and $k=4,8$ for $(Z,V)$. Let $H(z)$ collect the interpolation weights in (7) and write $F=\hphi(x)$. The method labeled Joint uses the design $H(z)\otimes F$ with a ridge penalty of $0.05$ added to the sum of squared residuals. We also include regressions with design $(F_2,F_3,H(z)^\top)^\top$ and link $r\mapsto r+\lambda|r|$ for $\lambda=0,0.5,-0.5$. Starting from the least squares fit, we multiply each design row by the current slope of the link $1+\lambda\sign(r)$ at each update, solving five least squares problems in total when $\lambda\ne0$. We use the same ridge penalty throughout.

To refine the threshold, we initialize $b$ by ridge regression of $\hf(X_i)-W_i$ on $H(Z_i)$ with penalty $0.1$. At bandwidths $a=0.16,0.08$ in that order, we minimize
\[
 -\sum_i W_i\left[1+\exp\{(H(Z_i)^\top b-\hf(X_i))/a\}\right]^{-1}
       +0.1\|b\|^2
\]
over $[-0.6,0.6]^{(k+1)^m}$ by L-BFGS-B with at most 100 iterations at each bandwidth. The fit at the first bandwidth supplies the starting value for the second. We compare the resulting rules with the rule from Algorithm 1 using empirical welfare on the training data, as in Section S2.5. The method labeled Refined selects among the retained rules by validation.

\begin{table}[!htbp]
\centering
\caption{Additional mean regrets ($\times10^3$) for Table 2. The last columns count the selections of direct rules in 40 repetitions. The expanded family adds Joint and the regressions with common slopes across nodes to Regression, and Refined to Direction.}\label{s:expanded}
\tabfont
\begin{tabular}{@{}lr rrr rr@{}}
\toprule
& &\multicolumn{3}{c}{Mean regret} & \multicolumn{2}{c}{Direct selections}\\
\cmidrule(lr){3-5}\cmidrule(l){6-7}
Setting & $n$ & DR-X & Joint & Refined & PPOL & PPOL$^+$\\
\midrule
Constant & 4,000 & 3.91 & 0.74 & 1.20 & 21 & 17\\
 & 16,000 & 2.67 & 0.44 & 0.70 & 12 & 9\\
One variable & 4,000 & 4.47 & 0.98 & 1.37 & 13 & 14\\
 & 16,000 & 2.80 & 0.54 & 0.66 & 19 & 12\\
Two variables & 4,000 & 3.76 & 1.94 & 2.43 & 13 & 11\\
 & 16,000 & 2.15 & 0.77 & 0.90 & 9 & 6\\
Rough & 4,000 & 4.59 & 1.21 & 1.60 & 10 & 7\\
 & 16,000 & 3.13 & 0.77 & 0.92 & 16 & 15\\
Asymmetric & 4,000 & 4.32 & 4.67 & 1.60 & 36 & 18\\
 & 16,000 & 2.67 & 4.20 & 0.92 & 39 & 19\\
Varying scale & 4,000 & 4.67 & 3.47 & 2.87 & 19 & 19\\
 & 16,000 & 3.09 & 2.61 & 0.83 & 30 & 33\\
\bottomrule
\end{tabular}
\end{table}

To isolate the contribution of unequal slopes, we repeated the validation step for the two designs with $t(Z)=0.34\cos(2\pi Z)$ in Table~\ref{s:expanded}. We used the same 40 repetitions and sample splits at $n=16{,}000$. We omitted only the fits with $\lambda=\pm0.5$, retaining those with $\lambda=0$ and all other candidates. In the asymmetric design, including the unequal-slope fits reduced scaled mean regret from 4.27 to 0.49 for Regression$^+$ and from 1.12 to 0.84 for PPOL$^+$. The paired reductions were 3.77 and 0.28, with Monte Carlo standard errors of 0.11 and 0.05, respectively. Regression$^+$ selected $\lambda=0.5$ in 39 of 40 repetitions. In the common-slope design, both procedures selected the same rules with and without these fits in all 40 repetitions.

At $n=16{,}000$, the paired differences in scaled mean regret (PPOL minus Regression) were 0.23 under a common slope and $-3.22$ under unequal slopes, with Monte Carlo standard errors of 0.06 and 0.11, respectively. In the asymmetric design, PPOL$^+$ selected a direct rule in 19 repetitions, compared with 39 for PPOL. In the varying-scale design, these links cannot account for variation in $U$. PPOL$^+$ selected a direct rule in 33 repetitions and improved on Regression$^+$ by 1.33 (paired standard error 0.12). Across the six settings at this budget, scaled mean regret averaged 0.77 for PPOL$^+$, 0.90 for PPOL and 0.82 for DR-XF.

\subsection{Verification sample size for a fixed sample of surrogate outcomes}\label{s:matched}
We revisit the one-variable and asymmetric designs of Table~\ref{s:designs} to compare the verification budgets needed to achieve mean regret at most $0.001$. The two designs share the same threshold and differ in the slopes on its two sides.

\noindent\textbf{Information in the two surrogate conditional means.}
Let $D=(p_1(X),p_0(X))$ denote the two true surrogate conditional means. Among rules that use only $D$ at the time of treatment choice, the smallest possible regret is
\[
 \inf_{\pi=\pi(D)}\Reg(\pi)=
 \frac{1}{2}\left\{\E|\tau(X)|-\E|\E(\tau(X)\mid D)|\right\}.
\]
With access to $X$, the optimal gain over treating no one is $\E\{\tau(X)_+\}$. With access only to $D$, the corresponding gain is $\E[(\E\{\tau(X)\mid D\})_+]$. Subtracting the second gain from the first and applying $s_+=(s+|s|)/2$ gives the identity. The loss is positive if the conditional distribution of $\tau(X)$ given $D$ puts mass on both sides of zero for a set of $D$ values of positive probability.

For the one-variable and asymmetric designs in Table~\ref{s:designs}, let $T=t(Z)$. Conditional on $Z,V$, the phase $b$ is uniform modulo $2\pi$, so $D$ is independent of $T$. In particular, $\E(T\mid D)=0$, and $f$ is a function of $D$. In the common-slope design, the optimal rule among all measurable functions of $D$ is therefore $\ind\{f>0\}$. Independent training data cannot improve upon the population optimum when the only information available about a new customer is $D$.

Given $T$, this rule makes an error for values of $f$ between zero and $T$. The density of $f$ is $1/\{\pi\sqrt{0.63^2-s^2}\}$ at $s$ in $(-0.63,0.63)$, and $|T|\le0.34$. By symmetry, the expected regret of the rule satisfies
\[
 0.78\,\E\int_0^{|T|}\frac{|T|-s}{\pi\sqrt{0.63^2-s^2}}\,ds
 \ \ge\ \frac{0.78\,\E T^2}{2\pi(0.63)}
 =\frac{0.78(0.34)^2}{4\pi(0.63)}.
\]
In the asymmetric design, the optimal action given $X$ is unchanged, and the absolute effect is at least $0.38$ times the common-slope magnitude. Thus the infimum of regret over rules using $D$ alone is at least $0.38$ times the displayed bound. This argument assumes that the two true surrogate conditional means are the only inputs available at treatment assignment. The estimated features in Table~\ref{s:matchedmeans} can also carry information about $Z$, so the bounds need not apply to them. On the scale of Table 2, the two lower bounds are 11.38 and 4.32. Access to $Z$ in addition to $D$ permits zero regret in both designs.

\noindent\textbf{Sampling and fitting.}
In each of 80 new paired repetitions, we draw 122,880 records to estimate the surrogate conditional means with the interpolated histogram used for Figure 2 and a separate pool of 16,000 records. We use the first $n$ records in the pool for verification and leave the remainder unused. This isolates the effect of verification at a fixed first-stage sample size. The designs use the same covariates, assignments, errors and 10,000 independent test covariates. We fit each rule separately in the two designs and average the regrets only at evaluation. We use the full pool size of 138,880 for $N$ in the validation criterion. Using $122{,}880+n$ instead leads to the same step of Algorithm 3 in every rotation for Table~\ref{s:matchedmeans} and Table 3 of the article.

We assign observations to folds by row index modulo five. For the numerical solution of the constrained least squares problems, eigenvalues of the empirical second moment matrix at most $10^{-12}$ are treated as zero in the unconstrained fit. In each rotation, we compute scores within the four training folds by twofold cross-fitting with the histogram regressions used for Figure 2. The validation score is $2(2A-1)Y$. We fit all candidates in Section~S4.3 on the training folds alone and use Step 1 of Algorithm 3 in every rotation. To evaluate each family separately, we restrict the comparison to its members. 

Spline uses the common-slope regressions with $\lambda=0$ in Section~S4.3, selecting the coordinates and resolution by validation. Tuned DR-XF selects the maximum number of leaves from 5, 15 and 31 using the same validation score. For each method that uses validation, we take a majority vote over the five rotations. Cutoff fits a single threshold on $\hf$ by empirical welfare maximization using all $n$ cross-fitted scores. The original DR-X and DR-XF also retain all $n$ scores. We fit GP-XF to the samples, estimated surrogate conditional means and training scores of each experiment, with one start in Table~\ref{s:matchedmeans} and three starts in Table 3 of the article. Section~\ref{s:shift} gives the intervals for Table 3.

\begin{table}[!htbp]
\centering
\caption{Mean regret multiplied by 1,000 across two designs and 80 paired repetitions. For the eight prespecified comparisons (rows 1--8), parentheses give paired Monte Carlo standard errors for PPOL$^+$ minus the indicated rule. The last column gives the first tested budget with mean regret at most 0.001 before scaling. A dash indicates that no budget met the target.}\label{s:matchedmeans}
\tabfont\setlength{\tabcolsep}{4pt}
\begin{tabular}{@{}l*{4}{l}r@{}}
\toprule
Method & 4,000 & 8,000 & 12,000 & 16,000 & First budget\\
\midrule
DR-X & 4.24 (0.062) & 3.26 (0.048) & 2.95 (0.030) & 2.79 (0.028) & ---\\
DR-XF & 1.92 (0.044) & 1.07 (0.026) & 0.82 (0.013) & 0.67 (0.012) & 12,000\\
Tuned DR-XF & 1.24 (0.032) & 0.86 (0.025) & 0.69 (0.013) & 0.62 (0.013) & 8,000\\
Cutoff & 10.21 (0.055) & 10.16 (0.045) & 10.11 (0.039) & 10.07 (0.043) & ---\\
Spline & 3.76 (0.053) & 3.69 (0.033) & 3.68 (0.026) & 3.70 (0.021) & ---\\
Regression$^+$ & 0.58 (0.031) & 0.44 (0.020) & 0.40 (0.010) & 0.38 (0.011) & 4,000\\
Direction$^+$ & 1.11 (0.034) & 0.83 (0.018) & 0.72 (0.014) & 0.64 (0.012) & 8,000\\
PPOL & 1.07 (0.035) & 0.76 (0.021) & 0.65 (0.015) & 0.59 (0.012) & 8,000\\
PPOL$^+$ & 0.74 & 0.55 & 0.48 & 0.45 & 4,000\\
GP-XF & 0.68 & 0.57 & 0.53 & 0.51 & 4,000\\
\bottomrule
\end{tabular}
\end{table}

At 4,000 verifications, the larger of the two scaled mean regrets was 0.82 for PPOL$^+$, 0.60 for Regression$^+$ and 1.44 for tuned DR-XF (Electronic Table~E1). At the same budget, the scaled mean regret of Spline rose from 0.52 under a common slope to 6.99 under unequal slopes. Regression$^+$ allowed different slopes on either side of the threshold and met the target at 4,000 verifications, as did PPOL$^+$ and GP-XF (Table~\ref{s:matchedmeans}). Averaged across designs, scaled mean regret was 0.155 lower for Regression$^+$ than for PPOL$^+$ (paired Monte Carlo SE 0.031).

\noindent\textbf{Uncertainty.}
We average the two test regrets within each repetition before calculating paired differences. For the 32 paired comparisons of PPOL$^+$ with another rule at the same budget (Electronic Table~E2), we center each interval at the mean difference and use a half-width of $t_{79,1-0.05/64}$ times its Monte Carlo standard error, where $t_{\nu,p}$ is the quantile of order $p$ of a Student distribution with $\nu$ degrees of freedom. These Bonferroni intervals are approximate and allow dependence across comparisons. To assess how sensitive the first qualifying budget is to Monte Carlo variation, we resample the 80 repetition indices jointly across methods, designs and budgets 5,000 times. The resulting frequencies refer to the four tested budgets.

For seven of the nine prespecified methods, the first tested budget meeting the target, or failure to meet it at any budget, was the same in all 5,000 bootstrap samples. It was 4,000 for Regression$^+$ and PPOL$^+$, 8,000 for tuned DR-XF and 12,000 for DR-XF. DR-X, Cutoff and Spline never reached the target. For Direction$^+$ and PPOL, the first qualifying budget was 4,000 in 4 and 177 samples, respectively, and 8,000 in the remaining samples.

\subsection{Population calculations for Figure 1}\label{s:choice}
With $b$ as in Section~S4.1, write $a=0.63$, $d_0=0.34$, $w=2\pi Z$, $t=d_0\cos w$, $f=a\sin b$, and $\eta=0.42$. The two effects are
\[
 \tau_j=(0.56+\eta\sin(jb+w))(f-t),\qquad j\in\{5,1\}.
\]
Panels (a) and (b) correspond to $j=5$ and $j=1$, respectively. Both effects are Lipschitz. The multiplier lies between 0.14 and 0.98, so the two populations have the same optimal rule. Conditional on $(Z,V)$, the phase $b$ modulo $2\pi$ is uniform. Consequently, both multipliers have the same conditional distribution, and $f$ has a bounded density near any attainable $t$. These facts imply the linear margin condition in both populations.

Let $\Pi$ be the least squares projection onto the span of $(1,p_1,-p_0)$ conditional on $Z$. This span equals that of $(1,\sin b,\cos b)$. For $j=5$ the product $\sin(5b+w)(f-t)$ has frequencies 4, 5 and 6 and is orthogonal to this span. For $j=1$ use $2\sin(b+w)\sin b=\cos w-\cos(2b+w)$. Thus
\begin{align*}
 \Pi\tau_5&=0.56(f-t),\\
 \Pi\tau_1&=0.56(f-t)+\eta\{(a/2)\cos w-t\sin(b+w)\}.
\end{align*}
At $Z=0$, the second fit crosses zero at
\[
 f=\frac{0.56d_0-\eta a/2}{0.56-\eta d_0/a}=0.1743,
\]
whereas both true effects cross at $0.34$. Between these two crossings, the second fit recommends unnecessary treatment. By continuity, the disagreement extends to a set of positive probability for $Z$ near zero. The rule based on the first fit has zero regret. In panel (a) of Figure 1, $\sin(5b)$ is a polynomial in $\sin b$, so both panels can be plotted against $f$.

The residual for $j=1$ is $-\eta(a/2)\cos(2b+w)$. For $j=5$, averaging $\sin^2(5b+w)(f-t)^2$ over $b$ gives $a^2/4+t^2/2$. Hence
\[
 \E(\tau_1-\Pi\tau_1)^2=\eta^2a^2/8,\qquad
 \E(\tau_5-\Pi\tau_5)^2=\eta^2(a^2+d_0^2)/4.
\]
The ratio of the second error to the first is $2\{1+(d_0/a)^2\}=2.583$ to three decimals. The calculation concerns the population affine regression. Regression$^+$ also includes nonlinear fits.

Section~\ref{s:shift} studies threshold shifts in matched populations.

\subsection{Matching the conditional distribution of effects}\label{s:shift}

The five populations in Table 3 share the same optimal rule. Matching the distribution of $\tau$ given $(f,Z)$ would give a regression on $f$ at fixed $Z$ the same population target in both members of a pair. We match the distribution given $(f,t(Z))$ so that the relationship between $\tau$ and $f$ can vary across values of $Z$ that give the same threshold.

\noindent\textbf{Construction.}
Let $U,Z,V$ be independent uniform random variables on $[0,1]$. Write $w=2V-1$, let $F=0.64$ and denote the fractional part of $r$ by $\{r\}$. Set
\begin{align*}
 r&=U+0.18\sin(2\pi V)+0.13\sin(2\pi Z),\\
 f&=F(1-4|\{r\}-1/2|),\qquad p_0=0.10(w+f),\qquad p_1=p_0+f .
\end{align*}
Conditional on $(Z,V)$, $\{r\}$ is uniform on $[0,1]$. Thus $f$ is uniform on $[-F,F]$ and independent of $(Z,V)$. Set $q=\{2z\}$ and
\[
 t(z)=0.26\left[1-2\min\left\{\frac{q}{0.43},\frac{1-q}{0.57}\right\}\right].
\]
Write $g=f-t(Z)$, $c=0.08$ and $P=(|g|-c)_+$. Define
\[
 h(z)=\frac{\tanh\{5\sin(2\pi z)\}}{\tanh(5)},\qquad
 \psi(v)=\frac{\tanh\{5\cos(2\pi v)\}}{\tanh(5)} .
\]
In $\mathrm A$, $\tau=0.51g$. For $s=\pm1$, the effects in the other four populations are
\begin{align*}
 \mathrm B_s\colon\quad &\tau=0.51g+s\,0.48h(Z)|\psi(V)|P,\\
 \mathrm C_s\colon\quad &\tau=0.51g+s\,0.48h(Z)\psi(V)P.
\end{align*}
All five effects agree for $|g|\le c$. Everywhere they have the sign of $g$ and satisfy $0.03|g|\le|\tau|\le0.99|g|$. The functions are Lipschitz, and the bounded conditional density of $f$ given $Z$ gives the linear margin condition. For $0\le z<1/2$, $t(z+1/2)=t(z)$ and $h(z+1/2)=-h(z)$. Given $f$, $V$ and the fractional part of $2Z$, the two equally likely values of $Z$ therefore yield opposite perturbations of equal magnitude. Thus $\mathrm B_s$ and $\mathrm C_s$ have the same distribution of $\tau$ given $(f,t(Z))$. All five optimal rules treat half the population and yield the same gain over treating no one, $\E(\tau_+)=0.51(F^2+0.26^2/3)/(4F)$.

\noindent\textbf{Population affine fit.}
At a fixed $Z=z$, the components of $(1,p_1,-p_0)$ span the same space as $1,f,w$. By symmetry, $\E\{\psi(V)\}=\E\{w\psi(V)\}=\E\{w|\psi(V)|\}=0$. Hence the coefficient of $w$ is zero, and regressing on $1,f$ gives the same fit as using both surrogate means. Write $v=s\,0.48h(z)\E|\psi(V)|$ in $\mathrm B_s$ and $v=0$ in $\mathrm A$ and $\mathrm C_s$. Then $\E(\tau\mid f,Z=z)=0.51g+vP$. Integrating over $f$ with $t=t(z)$ gives
\[
 M=\E(P\mid Z=z)=\frac{(F-c)^2+t^2}{2F},\qquad
 b=\frac{\E(fP\mid Z=z)}{\E(f^2)}=\frac{t(t^2+3c^2-3F^2)}{2F^3}.
\]
The affine fit is $0.51g+v(M+bf)$. Its zero differs from the true threshold by
\[
 \Delta(z)=-\frac{v(M+bt)}{0.51+vb}.
\]
Here $M+bt>0$ and $0.51+vb>0$ throughout the range of $t$. The shift vanishes in $\mathrm C_s$ and reverses direction with $s$ in $\mathrm B_s$ wherever $h(z)\ne0$. Both thresholds lie in $[-F,F]$, so the probability of a wrong decision in $\mathrm B_s$ is $\E|\Delta(Z)|/(2F)\simeq0.1401$. Yet the fit reduces mean squared error relative to $\mathrm C_s$ by $\E[v^2(M^2+b^2F^2/3)]$, from 0.01886 to 0.00545.

A common slope across $Z$ also leaves a shift in $\mathrm B_s$. Since $v$ changes sign as $Z$ increases from $z$ to $z+1/2$ while $b$ stays fixed, $\E(vb)=0$. The fit with an unrestricted intercept at each $Z$ and a common slope is therefore $0.51g+vM$.

\noindent\textbf{Sampling and comparison.}
We assigned treatment with probability $1/2$ and generated the outcomes as
\[
 S=p_A+0.15 e_S,\qquad
 Y=0.04\sin(2\pi U)+(2A-1)\tau/2+0.28 e_Y ,
\]
where $e_S,e_Y$ are independent uniform random variables on $[-1,1]$, independent of treatment and the covariates. We drew 120 paired samples for Table 3. Within each repetition, we fit the rules separately in each population using common covariates, assignments and errors. We used the sampling and fitting scheme of Section~\ref{s:matched}, with 122,880 additional surrogate records, nested verification samples of sizes 4,000 and 16,000 and 10,000 independent test points.

\noindent\textbf{Regressions using the difference in predictions.}
For each candidate subset $\varnothing$, $\{Z\}$, $\{V\}$ or $\{Z,V\}$, we fit the local regressions with $(1,\hf/\sqrt{2})$ in place of $(1,\hp_1,-\hp_0)$. This restricts the two slope coefficients to be equal while preserving the coefficient norm. We impose the same restriction on the joint spline fits and on the regressions with common slopes across nodes and $\lambda=0$ in Section~S4.3. Contrast selects among these restricted fits by validation. In Table 3 and Tables~\ref{s:shiftfull} and~\ref{s:shiftci}, Regression$^+$ and PPOL$^+$ add the restricted fits to their respective candidates. The rows marked original omit these fits. The number of candidates for PPOL$^+$ increases from 62 to 90 at $n=4{,}000$ and from 72 to 105 at $n=16{,}000$. We use Step 1 of Algorithm 3 in each rotation and take a majority vote over the five rotations. The rule labeled Equal weights pools the five votes from each family and assigns treatment with probability $1/2$ in a tie.

\newcommand{\shiftcolumns}{%
\tabfont\setlength{\tabcolsep}{6pt}
\begin{tabular}{@{}lrrrrrr@{}}
\toprule
Method & $\mathrm A$ & $\mathrm B_+$ & $\mathrm B_-$ & $\mathrm C_+$ & $\mathrm C_-$ & Weighted mean\\
\midrule}
\newcommand{\nextbudget}{%
\bottomrule
\end{tabular}
\end{table}
\begin{table}[!htbp]
\ContinuedFloat
\centering
\caption[]{Mean regret ($\times10^3$) in the paired populations (continued).}
\shiftcolumns}
\begin{table}[!htbp]
\centering
\caption{Mean regret ($\times10^3$) over 120 paired repetitions. The last column assigns weights $1/2,1/4,1/4$ to $\mathrm A,\mathrm B_+,\mathrm B_-$. The matched populations $\mathrm C_\pm$ enter only the comparison of threshold shifts.}\label{s:shiftfull}
\shiftcolumns
\multicolumn{7}{l}{\textit{4,000 verifications}}\\
DR-X & 6.242 & 8.261 & 8.133 & 7.628 & 7.599 & 7.219\\
DR-XF & 2.934 & 4.630 & 4.489 & 3.724 & 3.846 & 3.746\\
Tuned DR-XF & 1.490 & 2.924 & 2.605 & 2.716 & 2.744 & 2.127\\
Cutoff & 5.089 & 5.073 & 5.116 & 5.090 & 5.141 & 5.092\\
Spline & 0.619 & 4.660 & 4.314 & 0.622 & 0.761 & 2.553\\
Regression & 1.003 & 4.469 & 4.420 & 1.179 & 1.130 & 2.724\\
Direction & 1.827 & 2.282 & 2.109 & 1.764 & 1.881 & 2.011\\
PPOL & 1.115 & 2.500 & 2.330 & 1.302 & 1.199 & 1.765\\
Regression$^+$ (original) & 0.808 & 4.273 & 4.124 & 0.941 & 1.028 & 2.503\\
Equal weights (original) & 0.871 & 2.608 & 2.401 & 0.958 & 0.954 & 1.688\\
PPOL$^+$ (original) & 0.895 & 2.541 & 2.372 & 0.996 & 1.040 & 1.676\\
Contrast & 0.677 & 4.341 & 4.187 & 0.736 & 0.836 & 2.470\\
Regression$^+$ & 0.784 & 4.315 & 4.102 & 0.811 & 0.934 & 2.496\\
Direction$^+$ & 1.349 & 2.026 & 1.886 & 1.366 & 1.402 & 1.652\\
Equal weights & 0.861 & 2.627 & 2.431 & 0.897 & 0.919 & 1.695\\
PPOL$^+$ & 0.838 & 2.696 & 2.469 & 0.885 & 0.996 & 1.710\\
GP-X & 4.530 & 5.122 & 4.886 & 4.859 & 4.866 & 4.767\\
GP-XF & 4.726 & 1.580 & 1.458 & 3.563 & 3.623 & 3.123\\
GP-XF (3 starts) & 2.328 & 1.576 & 1.441 & 3.309 & 3.268 & 1.919\\
\nextbudget
\multicolumn{7}{l}{\textit{16,000 verifications}}\\
DR-X & 3.548 & 5.535 & 5.357 & 5.706 & 5.698 & 4.497\\
DR-XF & 0.943 & 1.533 & 1.466 & 2.058 & 2.042 & 1.221\\
Tuned DR-XF & 0.676 & 1.456 & 1.395 & 1.927 & 1.953 & 1.051\\
Cutoff & 4.897 & 4.896 & 4.894 & 4.911 & 4.891 & 4.896\\
Spline & 0.363 & 4.512 & 4.321 & 0.312 & 0.313 & 2.390\\
Regression & 0.441 & 4.300 & 4.341 & 0.468 & 0.451 & 2.381\\
Direction & 0.781 & 0.923 & 0.903 & 0.773 & 0.756 & 0.847\\
PPOL & 0.487 & 0.945 & 0.925 & 0.507 & 0.506 & 0.711\\
Regression$^+$ (original) & 0.383 & 4.099 & 3.957 & 0.377 & 0.362 & 2.205\\
Equal weights (original) & 0.379 & 1.692 & 1.589 & 0.362 & 0.360 & 1.010\\
PPOL$^+$ (original) & 0.416 & 0.918 & 0.863 & 0.403 & 0.404 & 0.653\\
Contrast & 0.362 & 4.182 & 4.134 & 0.332 & 0.331 & 2.260\\
Regression$^+$ & 0.375 & 4.141 & 4.024 & 0.345 & 0.346 & 2.229\\
Direction$^+$ & 0.543 & 0.888 & 0.842 & 0.529 & 0.532 & 0.704\\
Equal weights & 0.380 & 1.690 & 1.603 & 0.353 & 0.355 & 1.013\\
PPOL$^+$ & 0.399 & 0.925 & 0.875 & 0.375 & 0.383 & 0.650\\
GP-X & 2.399 & 2.791 & 2.681 & 2.993 & 2.908 & 2.567\\
GP-XF & 4.690 & 0.844 & 0.833 & 2.546 & 2.564 & 2.764\\
GP-XF (3 starts) & 2.002 & 0.858 & 0.829 & 2.359 & 2.340 & 1.423\\
\bottomrule
\end{tabular}
\end{table}

We computed weighted mean regret within each repetition before taking paired differences. At 16,000 verifications, the primary budget, PPOL$^+$ reduced mean regret relative to Direction$^+$ by 0.144 in $\mathrm A$ and increased it by 0.036 and 0.033 in $\mathrm B_+$ and $\mathrm B_-$, respectively. Adding the restricted regressions changed the weighted mean for PPOL$^+$ from 0.653 to 0.650 (Table~\ref{s:shiftfull}). The simultaneous interval for this reduction includes zero (Table~\ref{s:shiftci}).

\noindent\textbf{Effect of shifting the threshold.}
Let $D$ denote the regret of Regression$^+$ minus that of Direction$^+$ on the scale of Table~\ref{s:shiftfull}. At 16,000 verifications, the mean of
\[
 \tfrac12\{D(\mathrm B_+)-D(\mathrm C_+)+D(\mathrm B_-)-D(\mathrm C_-)\}
\]
was 3.403, with an approximate simultaneous 95\% interval of $[3.311,3.494]$. We used a Bonferroni correction for 12 paired comparisons. These comprised this contrast, the three differences between families, the six differences between PPOL$^+$ and each family in $\mathrm A,\mathrm B_+,\mathrm B_-$, and the two changes in the proportion of folds selecting a direct rule relative to $\mathrm A$.

\noindent\textbf{Gaussian process fitting.}
The fits in Section~\ref{s:matched} start with a length scale of 2 for each standardized input. We also tried initial values of 0.5 and 1 for GP-XF. Within each rotation, we retained the fit with the highest marginal likelihood on the same 512 training observations. We used the final iterate when the optimizer reached its limit of 40 iterations. This occurred in 380 of 6,000 folds for the original fit and in 307 for the fit selected from three starts. At 16,000 verifications the three starts reduced weighted mean regret from 2.764 to 1.423. Using the same population weights, the proportion of folds with an estimated length scale above 10 for $Z$ fell from 41.5\% to 19.1\%.

\begin{table}[!htbp]
\centering
\caption{Paired differences in weighted mean regret ($\times10^3$) at 16,000 verifications. Each row subtracts PPOL$^+$ from the indicated method. The intervals cover all 18 comparisons simultaneously at an approximate 95\% level.}\label{s:shiftci}
\tabfont\setlength{\tabcolsep}{6pt}
\begin{tabular}{@{}lrrc@{}}
\toprule
Method & Difference & MC SE & Simultaneous 95\% interval\\
\midrule
PPOL$^+$ (original) & 0.0036 & 0.0034 & $[-0.0069, 0.0141]$\\
Direction$^+$ & 0.0547 & 0.0075 & $[0.0318, 0.0775]$\\
PPOL & 0.0617 & 0.0094 & $[0.0329, 0.0905]$\\
Direction & 0.1975 & 0.0144 & $[0.1534, 0.2416]$\\
Equal weights (original) & 0.3601 & 0.0104 & $[0.3284, 0.3918]$\\
Equal weights & 0.3637 & 0.0103 & $[0.3322, 0.3953]$\\
Tuned DR-XF & 0.4013 & 0.0120 & $[0.3648, 0.4379]$\\
DR-XF & 0.5716 & 0.0148 & $[0.5263, 0.6169]$\\
GP-XF (3 starts) & 0.7733 & 0.0914 & $[0.4941, 1.0524]$\\
Regression$^+$ (original) & 1.5558 & 0.0172 & $[1.5031, 1.6084]$\\
Regression$^+$ & 1.5793 & 0.0170 & $[1.5274, 1.6313]$\\
Contrast & 1.6104 & 0.0171 & $[1.5581, 1.6628]$\\
Regression & 1.7312 & 0.0148 & $[1.6861, 1.7763]$\\
Spline & 1.7401 & 0.0164 & $[1.6900, 1.7902]$\\
GP-X & 1.9178 & 0.0867 & $[1.6529, 2.1826]$\\
GP-XF & 2.1144 & 0.0180 & $[2.0596, 2.1693]$\\
DR-X & 3.8476 & 0.0306 & $[3.7539, 3.9412]$\\
Cutoff & 4.2466 & 0.0284 & $[4.1599, 4.3333]$\\
\bottomrule
\end{tabular}
\end{table}

For a family of $q$ comparisons, we used a half-width of $t_{119,1-0.05/(2q)}$ times the paired Monte Carlo standard error. The independent units are the 120 repetitions. We kept all folds and both perturbation signs together within each repetition.
\subsection{When Algorithm 3 uses both comparison groups}\label{s:switch}

How often does the threshold in Step~3 prevent a switch to a worse rule, and when does it prevent a useful switch? We compared Algorithm 3 with ordinary validation using the same fitted rules. The reference was the constant-coefficient regression. Ordinary validation always selected the rule with the largest validation welfare.

\noindent\textbf{Design.}
Let $X=(Z,V,U)$ have independent uniform coordinates on $[0,1]$. We used $p_0=f^2/8$, $p_1=p_0+f$ and $\tau=f-t$. For treatment $A$ assigned with probability $1/2$, the outcomes $S$ and $Y$ took values in $\{-1,1\}$ independently given $(X,A)$, with means $p_A$ and $(2A-1)\tau/2$, respectively. We used the following four settings.
\begin{itemize}[label=$\bullet$,leftmargin=1.7em,itemsep=2pt,topsep=3pt]
\item \textit{Constant and local.} As in Section~S3.3, $f=0.30\{Z+(U-1/2)_+\}$. The threshold is zero in the constant model and $0.30(b-Z)_+$ in the local alternative, where we set $b=\sqrt{T_n}$ in this experiment.
\item \textit{One coordinate and interaction.} Set $f=0.32(2U-1)$. The thresholds $0.60\sin(2\pi Z)$ and $0.60\sin\{2\pi(Z+V)\}$ have the same marginal distribution. The second has conditional mean zero given either $Z$ or $V$ alone.
\end{itemize}

For $\alpha=\beta=\rho=1$ and $d=3$, we took $N=\lceil n^{5/2}\rceil$, so $B_N=N^{-2/5}$ is of order $n^{-1}$. We set $R_0=n^{-1}+B_N$, $u=\{\log(n^{-2/3}/R_0)\}_+$ and $T_n=\{(1+u)/n\}^{2/3}$. To simulate a histogram based on $N-n$ surrogate records, we divided each coordinate into $k$ equal intervals, where $k$ was the nearest integer to $(N-n)^{1/5}$. We drew the counts for all queried cells and arms jointly from their multinomial distribution, pooling the remaining cells into one category. Given these counts, the number of positive responses in cell $C$ and arm $a$ is binomial with success probability $\{1+\E(p_a\mid X\in C)\}/2$. We integrated $f$ and $f^2$ separately within each cell. This gives the same distribution of fitted cell means as generating the records individually. A cell and arm with no observations received mean zero.

In each of 100 repetitions per budget we paired the four settings and used half the verified observations for training and half for validation. We set both nuisance regressions to zero, giving $W=2(2A-1)Y$ and $M_W=2$. We used a single split to isolate the two comparisons. The candidate subsets were $\varnothing$, $\{Z\}$, $\{V\}$ and $\{Z,V\}$. The first group contained the constant-threshold direct rule and the two single-coordinate regressions at the resolution specified in Algorithm 3. All other candidates except the reference were in the second group. For ties in validation welfare, we took the first maximizer in the candidate order specified in the replication code.

At the four budgets in Table~\ref{s:switchstudy}, $J$ was 28, 32, 42 and 52, respectively. The ratio $\{\log(2J)/n\}^{2/3}/R_0$ was 16.07, 26.07, 43.16 and 70.70. Algorithm 3 therefore returned the ordinary validation rule at the first budget and used Step~3 at the other three. In each repetition, we generated a scrambled Sobol sequence independently of the training and validation samples and evaluated all rules at the same 32,768 points.

\begin{table}[!htbp]
\centering
\caption{Mean regret multiplied by 1,000 over 100 repetitions. The difference is Algorithm 3 minus ordinary validation, with its paired Monte Carlo standard error. The last columns count switches that reduced test regret relative to the rule entering each comparison. Dashes indicate that Step~1 returned the rule.}\label{s:switchstudy}
\tabfont\footnotesize\setlength{\tabcolsep}{4pt}
\begin{tabular}{@{}rlrrrrrr@{}}
\toprule
$n$ & Threshold & Reference & Ordinary & Algorithm 3 & Difference & $G_1$ & $G_2$\\
\midrule
2,048 & Constant & 4.830 & 13.862 & 13.862 & 0 & -- & --\\
 & Local & 4.963 & 13.789 & 13.789 & 0 & -- & --\\
 & One coordinate & 128.252 & 19.442 & 19.442 & 0 & -- & --\\
 & Interaction & 129.426 & 70.545 & 70.545 & 0 & -- & --\\
\midrule
8,192 & Constant & 1.279 & 4.110 & 1.279 & $-2.831$ (0.373) & 0 & 0\\
 & Local & 1.372 & 4.060 & 1.372 & $-2.688$ (0.356) & 0 & 0\\
 & One coordinate & 121.717 & 7.488 & 5.582 & $-1.906$ (0.452) & 100 & 0\\
 & Interaction & 121.760 & 48.358 & 51.663 & $3.305$ (1.454) & 0 & 95\\
\midrule
32,768 & Constant & 0.378 & 1.531 & 0.378 & $-1.153$ (0.187) & 1 & 0\\
 & Local & 0.415 & 1.589 & 0.415 & $-1.174$ (0.185) & 1 & 0\\
 & One coordinate & 120.516 & 3.147 & 2.191 & $-0.956$ (0.164) & 100 & 0\\
 & Interaction & 120.505 & 7.297 & 7.297 & 0 & 0 & 100\\
\midrule
131,072 & Constant & 0.116 & 0.742 & 0.116 & $-0.626$ (0.085) & 0 & 0\\
 & Local & 0.125 & 0.802 & 0.125 & $-0.677$ (0.083) & 0 & 0\\
 & One coordinate & 120.304 & 1.104 & 0.617 & $-0.487$ (0.077) & 100 & 0\\
 & Interaction & 120.279 & 2.666 & 2.666 & 0 & 0 & 100\\
\bottomrule
\end{tabular}
\end{table}

Under constant coefficients, ordinary validation selected a rule with higher test regret than the reference in 92, 86 and 90 of the 100 repetitions at the three larger budgets. Step~3 retained the reference in 299 of these 300 repetitions. With a threshold depending on $Z$ alone, the first comparison selected the regression on $Z$ in all 300 repetitions. With an interaction, the second comparison reduced regret in 95 of 100 repetitions at $n=8{,}192$ and in all repetitions at both larger budgets. In the other five, the best rule in the second group by validation welfare would have improved on the reference, but the observed welfare gain fell below the switching threshold.

\noindent\textbf{A local alternative based on the proof of Theorem 4.2.}
In the region $E=\{b/8\le Z\le b/4,\ U\le1/2\}$, the constant model calls for treatment and the local alternative for control. We estimated the proportion $Q$ assigned to control and the contribution
\[
 L_E(\pi)=\Pr(E)\E[|\tau(X)|\ind\{\pi(X)\ne\ps(X)\}\mid E]
\]
using a separate set of 2,048 scrambled Sobol points drawn conditionally on $E$. Since $\Pr(E)=b/16$ and $|\tau|$ is of order $b$ on $E$, assigning the wrong treatment to a fixed fraction of this region costs order $b^2=T_n$.

\begin{table}[!htbp]
\centering
\caption{Decisions in $E$ and contributions to regret on the scale of $T_n$. The last column gives Algorithm 3 minus ordinary validation under the local alternative, with its paired Monte Carlo standard error.}\label{s:localcost}
\tabfont\footnotesize\setlength{\tabcolsep}{5pt}
\begin{tabular}{@{}rrrrrrr@{}}
\toprule
 &\multicolumn{2}{c}{$Q$ for Algorithm 3}&\multicolumn{1}{c}{Constant}&\multicolumn{3}{c}{Local alternative, $L_E/T_n$}\\
\cmidrule(lr){2-3}\cmidrule(lr){4-4}\cmidrule(lr){5-7}
 $n$ & Constant & Local & $L_E/T_n$ & Ordinary & Algorithm 3 & Difference\\
\midrule
2,048 & 0.562 & 0.560 & 0.00197 & 0.00514 & 0.00514 & 0\\
8,192 & 0.394 & 0.409 & 0.00138 & 0.00477 & 0.00692 & 0.00215 (0.00043)\\
32,768 & 0.390 & 0.408 & 0.00137 & 0.00534 & 0.00693 & 0.00159 (0.00045)\\
131,072 & 0.462 & 0.473 & 0.00162 & 0.00399 & 0.00617 & 0.00218 (0.00051)\\
\bottomrule
\end{tabular}
\end{table}

At each of the three larger budgets, Algorithm 3 treated similar proportions of individuals in $E$ under the two models. Under the local alternative it incurred more regret in $E$ than ordinary validation, even though it reduced regret over the full population (Tables~\ref{s:switchstudy} and \ref{s:localcost}). This local comparison illustrates where the cost of adapting to a varying intercept arises.
\subsection{Visits and verified purchases}\label{s:purchase}
We return to the individual outcomes in the advertising example. Let $X=(U,Z,V)$ have independent uniform coordinates on $[0,1]$ and set $w=2V-1$. Using the fractional part notation in Section~\ref{s:thresholdstudy}, take
\begin{align*}
 R&=U+0.14\sin(2\pi V)+0.12\sin(2\pi Z),\qquad f=0.55(1-4|\{R\}-1/2|),\\
 p_0&=0.5+0.10w-0.7f,\qquad p_1=p_0+f .
\end{align*}
In arm $a$ the visit indicator $S$ is Bernoulli with probability $p_a$. A visitor purchases with probability $r_a(X)$ and a nonvisitor cannot purchase. Let $Y^*$ indicate a purchase and take $Y=Y^*-cA$ with $c=0.11$. We draw $A$ independently with probability $1/2$ and verify a random sample of customers, including those who did not visit.

\noindent\textbf{The same optimal rule with different conversion probabilities.}
In population $\mathrm A$, let $r_0=r_1=r(Z)=0.25+0.60Z$. With $t=c/r(Z)$ and $g=f-t$, the net effect is $r(Z)g$. In $\mathrm B_s$, $s=\pm1$, set
\[
 \tau=0.50g+s\,0.42\frac{\tanh(3w)}{\tanh(3)}(|g|-0.08)_+ .
\]
The effect has the sign of $g$ and $0.08|g|\le|\tau|\le0.92|g|$. As in Section~\ref{s:thresholdstudy}, conditional uniformity of $f$ gives the linear margin condition and the conditional Gram matrix is positive definite.

To realize this effect in $\mathrm B_s$, write $D=c+\tau$ for the change in purchase probability. The two arm probabilities must lie in $[0,p_0]$ and $[0,p_1]$, respectively. Thus the control probability must lie between $l=\max(0,-D)$ and $h=\min(p_0,p_1-D)$. Set
\[
 p_0r_0=l+(h-l)\{0.5+0.42\cos(2\pi V)\},\qquad p_1r_1=p_0r_0+D.
\]
Bounding the hyperbolic tangent ratio by one in absolute value gives piecewise affine bounds in $(f,t)$. Evaluating them at the corners of $[-0.55,0.55]\times[c/0.85,c/0.25]$ and where $f-t=\pm0.08$ meets its edges gives $p_0+D\ge0.0178$ and $p_1-D\ge0.1016$. Hence $l<h$.

\noindent\textbf{Learning from visits.}
Under equal randomization the pooled purchase probability among visitors is $\bar r=(p_1r_1+p_0r_0)/(p_1+p_0)$. Imputing $Y^*$ by $S\bar r$ gives a net contrast $f\bar r-c$. Its discrepancy from the true effect is
\[
 \tau-(f\bar r-c)=\frac{2p_1p_0}{p_1+p_0}(r_1-r_0).
\]
This term vanishes in $\mathrm A$. In $\mathrm B_+$ and $\mathrm B_-$, the two contrasts implied different decisions for 8.8\% and 8.9\% of 250,000 independent test customers, respectively.

We adapt the cost-sensitive classification approach of \citet{yang} to random verification. We estimate $\bar r$ by boosted regression among verified visitors, choosing the number of leaves by threefold cross-validation. For each additional record we impute $S\widehat{\bar r}$ and form the doubly robust score using twofold estimates of $p_a$ and conditional means $\widehat p_a\widehat{\bar r}$. After subtracting $c$, we use the sign of the score as the label and its absolute value as the weight in a boosted classifier. The classifier uses $X$, the two neural network estimates of visit probabilities and their difference. We select the leaf limit by maximizing validation welfare on one fifth of the additional records using scores based on imputed purchases, then refit on all additional records.

For a single treatment decision, we adapt the imputation and refitting steps of \citet{sonabend}. We estimate the purchase probability given $(X,A,S)$ by fivefold cross-fitting, allowing the purchase probability among visitors to depend on treatment. In each arm, we regress the verified purchase residuals on a basis of pretreatment features and add this correction to the average of the five imputation fits. We project the corrected outcomes in the additional sample onto the same basis by arm. We treat when the fitted difference exceeds $c$. The linear basis includes an intercept, $X$ and the two predicted visit probabilities. The spline basis replaces the linear terms in $X$ with linear splines on eight equal intervals per coordinate and adds their interactions with $\hf$.

\begin{table}[!htbp]
\centering
\caption{Mean regret ($\times10^3$) for the purchase experiment over 80 paired repetitions. The last two columns give the equally weighted average of the four entries and its Monte Carlo standard error. The columns for $\mathrm B$ average the two directions of the shift.}\label{s:buy}
\tabfont\setlength{\tabcolsep}{5pt}
\begin{tabular}{@{}lrrrrrr@{}}
\toprule
&\multicolumn{2}{c}{$\mathrm A$}&\multicolumn{2}{c}{$\mathrm B$}& &\\
\cmidrule(lr){2-3}\cmidrule(lr){4-5}
Method & 8,000 & 16,000 & 8,000 & 16,000 & Mean & SE\\
\midrule
PPOL & 1.838 & 1.194 & 2.447 & 1.784 & 1.816 & 0.058\\
Regression & 1.481 & 1.139 & 3.659 & 3.312 & 2.397 & 0.037\\
Direction & 2.207 & 1.549 & 2.123 & 1.548 & 1.857 & 0.067\\
PPOL$^+$ & 2.048 & 1.392 & 2.839 & 2.030 & 2.077 & 0.057\\
Tuned DR-XF & 3.327 & 1.910 & 4.700 & 2.582 & 3.130 & 0.073\\
GP-XF (1 start) & 1.566 & 1.463 & 2.752 & 2.082 & 1.966 & 0.051\\
GP-XF (3 starts) & 1.658 & 1.433 & 2.858 & 2.181 & 2.033 & 0.055\\
Imputation (Yang et al.) & 0.591 & 0.573 & 4.739 & 4.748 & 2.663 & 0.037\\
Q-learning (linear) & 1.806 & 1.685 & 4.097 & 4.029 & 2.904 & 0.026\\
Q-learning (splines) & 2.484 & 1.423 & 4.450 & 3.317 & 2.918 & 0.056\\
\bottomrule
\end{tabular}
\end{table}

For Table~\ref{s:buy}, we use 122,880 additional visit records, nested verification samples and 10,000 independent test customers per repetition. All three populations share the covariates, assignments, visit indicators and uniform draws used to generate purchases. PPOL considers every subset of $\{Z,V\}$. We truncate the neural network predictions of visit probabilities to $[0,1]$. In each of five rotations, the boosted regressions for purchases use $X$ for the training scores and add the two predicted visit probabilities and their difference for the validation scores. We use the fitted purchase regressions without clipping and subtract $c$ once from each score. PPOL selected a direct rule in 50.9\% of folds in $\mathrm A$ and 63.0\% in $\mathrm B_\pm$. Its average reduction in scaled regret relative to Direction was 0.041 (paired Monte Carlo SE 0.031).

Averaging mean regret in Table~\ref{s:buy} over 8,000 and 16,000 verifications gives 0.582 for imputation and 1.516 for PPOL when visitors in the two arms have the same purchase probability at each $X$. When these probabilities differ, the corresponding means are 4.744 and 2.115.
\subsection{Weak surrogate effects}\label{s:limits}
We use 80 independent repetitions and 40,000 fresh test covariates per repetition. The covariates are independent uniform random variables on $[0,1]$, treatment is assigned with probability $1/2$ and $Y\in\{-1,1\}$ has conditional mean $(2A-1)\tau(X)/2$. We use $W=2(2A-1)Y$ and coefficient radius two.

\noindent\textbf{Effects with the same sign.}
Let $X=(U,Z,V)$, $\tau=U-1/2+0.45(Z-1/2)+0.35(V-1/2)$ and $N=n^2$. Given $(X,A)$, the surrogate $S\in\{-1,1\}$ is independent of $Y$ with mean $(2A-1)\lambda\tau(X)/2$. For $\lambda=\sqrt{n/N}$ the effects agree in sign but $N\lambda^2=n$, as in Proposition 2.2. We also use $\lambda=1$ and $\lambda=0$ to compare strongly informative and uninformative surrogate outcomes.

For the $N-n$ additional observations, we draw the counts by arm and histogram cell from their joint multinomial law with $\operatorname{round}\{(N-n)^{1/5}\}$ intervals per coordinate. Conditional on the counts, the number of positive surrogate outcomes in each cell and arm is binomial. Since $\tau$ is affine, the cell mean is the value at its center. The three settings share the cell and arm counts, $(X,A,Y)$ for verified records and the test covariates. The fitted rules do not use $S$ from verified records. We fit PPOL with constant coefficients and coefficients varying with $Z$. We use three quarters of the verified observations for fitting and the remainder for selection. The additional rule in Section~\ref{s:verified} uses $\operatorname{round}(n_t^{1/5})$ intervals per coordinate. Algorithm 3 used Step~1 in every repetition.

\begin{table}[!htbp]
\centering
\caption{Mean regret ($\times10^3$) with and without the rule $\pi_X$ trained on verified outcomes alone. Difference is PPOL minus PPOL with $\pi_X$, with paired Monte Carlo standard error. The last column gives the percentage of selections of $\pi_X$.}\label{s:weak}
\tabfont\setlength{\tabcolsep}{4.7pt}
\begin{tabular}{@{}rrrrrrrr@{}}
\toprule
$\lambda$ & $n$ & $\pi_X$ & PPOL & With $\pi_X$ & Difference & SE & Selected (\%)\\
\midrule
$1$ & 1,024 & 70.39 & 16.85 & 21.58 & -4.73 & 1.64 & 10.0\\
 & 4,096 & 53.48 & 8.26 & 8.26 & 0.00 & 0.00 & 0.0\\
 & 16,384 & 42.03 & 3.81 & 3.81 & 0.00 & 0.00 & 0.0\\
$\sqrt{n/N}$ & 1,024 & 70.39 & 112.62 & 89.73 & 22.89 & 2.93 & 51.2\\
 & 4,096 & 53.48 & 97.23 & 69.34 & 27.89 & 2.69 & 63.7\\
 & 16,384 & 42.03 & 87.78 & 44.09 & 43.70 & 1.45 & 95.0\\
$0$ & 1,024 & 70.39 & 113.57 & 92.41 & 21.16 & 2.95 & 48.8\\
 & 4,096 & 53.48 & 98.72 & 70.95 & 27.76 & 2.83 & 60.0\\
 & 16,384 & 42.03 & 88.03 & 44.44 & 43.60 & 1.29 & 95.0\\
\bottomrule
\end{tabular}
\end{table}

With $\lambda=\sqrt{n/N}$ or zero, the selection frequency of $\pi_X$ rose to 95\% at $n=16{,}384$ (Table~\ref{s:weak}). When $\lambda=1$ and $n=1{,}024$, adding $\pi_X$ increased mean regret by 4.73 on the scale of the table. At the two larger budgets, the fitted rule stayed the same in all repetitions.
\newpage
\section{Additional Results for the Applications}\label{s:real}
\subsection{Criteo}
We use version 2.1 of the \href{https://ailab.criteo.com/criteo-uplift-prediction-dataset/}{Criteo uplift data} \citep{criteo}. Treatment denotes assignment to advertising, irrespective of actual exposure. A visit is the surrogate outcome and a conversion is the primary outcome. We randomly permute the 13,979,592 records (seed 341291) and use 1,979,592 to predict visits, four million to learn treatment rules and eight million for testing. In the first sample we pool the arms and predict visits from the twelve anonymized pretreatment features using a histogram-based gradient boosting classifier with 80 iterations, at most 31 terminal nodes per tree, a minimum leaf size of 300, a learning rate of 0.1 and a ridge penalty of 4. We rank the fitted probabilities using their empirical distribution in this sample, breaking ties by drawing a rank uniformly over the tied interval. We use the same 128 groups for fitting and testing and weight them equally. The ratio of advertising to control assignments in the released sample is approximately 85 to 15.

Let $j=1,\dots,128$ index the groups. For each verification budget we draw $n$ training records uniformly without replacement by sampling the table of counts by group, treatment assignment, visit and conversion from a multivariate hypergeometric distribution. This is equivalent to drawing individual records and discarding their identifiers. Only the selected conversion outcomes are available for learning. We estimate each visit rate $\widehat p_{aj}$ from the remaining training records in the corresponding arm and group. Within each group, let $y_j$ be the difference in conversion rates between the treatment and control arms among the verified records and let $s_j=\widehat p_{1j}-\widehat p_{0j}$. We set the mean for an empty arm to zero. To account for unequal allocation, we use differences in arm means within groups throughout. The costs are
\[
 10^{-4}\times(1,2.5,5,10,20,40,80).
\]

\noindent\textbf{Fitted rules.}
The group means rule treats when $y_j>c$. Rank chooses the threshold on $j$ that maximizes the sum of $y_j-c$ over groups above it. Pooled treats when $\widehat r s_j>c$, where $\widehat r=(C+0.5)/(V+1)$ and $C,V$ are the total numbers of conversions and visits in the verification sample, respectively. For the semi-supervised learning (SSL) rule, we divide the 128 groups into eight consecutive blocks. If $C_{ab},V_{ab}$ denote the numbers of conversions and visits among verified customers in arm $a$ and block $b$, let
\[
 \widehat r_{ab}=\frac{C_{ab}+50\widehat r_a}{V_{ab}+50},
 \qquad \widehat r_a=\frac{\sum_b C_{ab}+0.5}{\sum_b V_{ab}+1}.
\]
Multiplying the visit rate in each arm and group by the estimated probability of conversion given a visit in the corresponding arm and block gives the fitted conversion probabilities $\widehat p_{aj}\widehat r_{a,b(j)}$. We treat if the difference between arms exceeds the cost. In both the training and test samples, every observed conversion was accompanied by a visit.

Grouped HyPeR uses the reward correction of \citet{takehi}. Conversion is the sole target reward ($\gamma=0$ in their notation), and we restrict the treatment rule to a threshold on group rank. We split the verified and unverified observations separately into two halves. In fold $h$, let $T_{jah}$ and $V_{jah}$ denote the numbers of records and visits in group $j$ and arm $a$, and let $C^l_{jah},V^l_{jah}$ denote the corresponding counts of conversions and visits among verified records. A dot denotes summation over an index. We estimate $q_{ja,-h}$ by the conversion rate among verified records in group $j$ and arm $a$ in the other fold. We use the block estimator above for $r_{ab,-h}$ in that fold. Let $M=4{,}000{,}000$ be the total number of verified and unverified records used for fitting. The score for each arm is
\begin{align*}
 \sum_{h=1}^2\bigg[&
 \frac{T_{j\cdot h}}{T_{j\cdot\cdot}}q_{ja,-h}
 +\frac{r_{a,b(j),-h}V_{jah}-q_{ja,-h}T_{jah}}{T_{ja\cdot}}\\
 &+\frac{M}{n}\frac{C^l_{jah}-r_{a,b(j),-h}V^l_{jah}}{T_{ja\cdot}}\bigg].
\end{align*}
As for Rank, we choose a threshold on group rank. We maximize the sum over treated groups of the difference between the two arm scores minus the cost.

For grouped PPOL, we randomly partition the verified records into five folds of size $n/5$. Each fold serves once as the validation sample, with the other four used to fit the candidates. The regression candidates are Pooled and four versions of SSL with one, two, four or eight blocks. The direct rules choose a threshold on $j$ or $s_j$ to maximize the sum of $y_j-c$ over groups above the threshold. In each rotation and at each cost, we select the candidate with the highest empirical welfare summed over groups in the validation fold. We break ties by taking the first maximizer in the order Pooled, SSL with one, two, four and eight blocks, Rank, and Visit cutoff. For each group, we then take a majority vote over the five selected rules. The variance calculation below accounts for differences in precision across test groups.

\noindent\textbf{Evaluation.}
Let $\widehat\nu_{aj}$ denote the conversion rate in each arm and group in the test sample and $N_{aj}$ the corresponding number of records. The test sample contains 6,800,347 treatment records and 1,199,653 control records. We estimate the gain per million for rule $\pi$ at cost $c$ by
\[
 \frac{10^6}{128}\sum_{j=1}^{128}\pi(j)
 \{\widehat\nu_{1j}-\widehat\nu_{0j}-c\}.
\]
For a paired comparison, let $d_j$ be the difference in treatment decisions for group $j$, averaged over verification samples and costs. Conditional on the fitted rules and test group counts, the estimated variance of the mean difference is
\[
 (10^6/128)^2\sum_j d_j^2\sum_{a=0}^1
 \widehat\nu_{aj}(1-\widehat\nu_{aj})/(N_{aj}-1).
\]
Averaging the decisions before computing the variance accounts for dependence induced by using the same test observations. For a comparison at the same budget, the Monte Carlo standard error (MC SE) is the standard deviation of 200 paired differences, each averaged over costs, divided by $\sqrt{200}$. For the comparison of PPOL at 320,000 with Group means at 1,280,000, the verification draws at the two budgets are independent. We use the same test variance formula with $d_j$ equal to the difference between the two mean decisions. If $s_1^2,s_2^2$ are the sample variances of the two sets of cost-averaged gains, the MC SE is $\{(s_1^2+s_2^2)/200\}^{1/2}$. The Monte Carlo standard error quantifies uncertainty from repeated verification sampling on the fixed data. The test standard error quantifies uncertainty from the test sample conditional on the fitted rules. A causal interpretation requires exchangeability of assignment within each group in the released data.

In Table~\ref{s:fielddiff}, Visit cutoff orders groups by $s_j$ and chooses a threshold using the group effects estimated from all verified records. Global regression fits an ordinary least squares regression of $y_j$ on the two visit means and an intercept. To assess the stability of the ordering by $s_j$, we estimate visit differences separately in the full training sample and in the test sample. The ordering reverses for 22.0\% of the $\binom{128}{2}$ pairs, counting ties as zero reversals.

We order the 128 groups by predicted visit probability and divide them into eight strata of 16 consecutive groups each. To distinguish the concentration of conversions from that of the treatment effect, we pool conversion counts across assignments but estimate the effect by averaging the within-group differences in conversion rates. The highest stratum contains 20,792 of 23,293 conversions (89.3\%). The estimated increase in conversions before cost was 6,051 per million (test standard error 365) in this stratum and 128 (17) in the other seven combined. The highest stratum accounted for 87.1\% of the estimated increase. We obtained this percentage by dividing the sum of the 16 differences in conversion rates in that stratum by the sum of all 128 differences. We obtain each test standard error by replacing $d_j$ in the variance formula by eight times the indicator of membership in the stratum. For the other seven strata combined the corresponding weight is $8/7$. These summaries use the ordering fixed before the test outcomes were examined.

The comparisons in Table~\ref{s:fielddiff} hold the verification budget fixed. As the verification budget increases, the estimated gain changes little for Pooled but increases at each step for PPOL. The estimated difference between PPOL and Pooled changes sign between 20,000 and 80,000 verifications. PPOL has a larger estimated gain than Rank at the three smaller budgets. The replication package gives the absolute gains for Visit cutoff and Global regression and the estimates for all eight strata.

\begin{table}[!htbp]
\centering
\caption{Differences in estimated net conversions per million at each Criteo verification budget (PPOL minus each alternative). Parentheses give the paired test standard error and the Monte Carlo standard error across verification samples, respectively.}\label{s:fielddiff}
\tabfont\footnotesize\setlength{\tabcolsep}{3pt}
\begin{tabular}{@{}lrrrr@{}}
\toprule
Comparison rule & 20,000 & 80,000 & 320,000 & 1,280,000\\
\midrule
Group means & $184.89$ (7.96, 8.39) & $158.22$ (7.30, 6.79) & $105.42$ (5.98, 4.08) & $38.45$ (4.17, 1.27)\\
Pooled & $-18.87$ (4.33, 9.28) & $21.35$ (6.58, 5.20) & $50.32$ (8.78, 1.89) & $66.33$ (9.79, 0.75)\\
SSL & $56.86$ (4.08, 9.79) & $14.99$ (2.58, 5.76) & $-0.07$ (2.63, 1.71) & $3.15$ (2.25, 0.41)\\
Grouped HyPeR & $56.17$ (4.15, 7.23) & $23.15$ (3.25, 4.69) & $2.42$ (2.07, 1.49) & $-1.54$ (1.24, 0.38)\\
Rank & $65.93$ (4.56, 8.57) & $22.87$ (3.25, 3.98) & $2.97$ (1.95, 1.47) & $-1.46$ (1.22, 0.39)\\
Visit cutoff & $78.65$ (4.79, 8.31) & $35.48$ (2.94, 4.69) & $14.29$ (1.82, 1.79) & $8.24$ (1.54, 0.48)\\
Global regression & $128.82$ (5.74, 12.07) & $63.25$ (4.10, 7.92) & $10.50$ (3.58, 2.96) & $2.05$ (3.12, 0.76)\\
\bottomrule
\end{tabular}
\end{table}

\noindent\textbf{Verification budgets and group size.}
The comparison across budgets in Table 4 depends on how many observations are available to estimate each group mean. We combined adjacent groups in pairs or in sets of four, refitted both procedures and evaluated their decisions on the original 128 test groups with equal weights. At the same fourfold difference in verification budgets, the estimated advantage of grouped PPOL decreased as the groups became larger and changed sign at 32 groups (Table~\ref{s:crgroups}).

\begin{table}[!htbp]
\centering
\caption{Criteo net conversions per million. Grouped PPOL uses 320,000 verifications and Group means uses 1,280,000. Both standard errors refer to grouped PPOL minus Group means.}\label{s:crgroups}
\tabfont
\begin{tabular}{@{}rrrrrr@{}}
\toprule
Groups & Grouped PPOL & Group means & Difference & Test SE & MC SE\\
\midrule
128 & 549.73 & 525.97 & $23.76$ & 3.91 & 2.27\\
64 & 551.78 & 539.73 & $12.05$ & 3.05 & 2.03\\
32 & 552.13 & 560.89 & $-8.76$ & 2.31 & 1.97\\
\bottomrule
\end{tabular}
\end{table}

\noindent\textbf{Choice of calibration model.}
At the original resolution, we repeated selection on the same validation folds, first restricting the candidates to regressions and then to direct rules. We also combined the five votes from each family with equal weights. Averaged over the four budgets and seven costs, selecting among regressions gained 15.71 net conversions per million over the best fixed regression in this comparison, the four-block SSL rule. The paired test and Monte Carlo standard errors were 1.16 and 2.99, respectively. Allowing direct rules as well gave a similar average gain (Table~\ref{s:crselect}).

\begin{table}[!htbp]
\centering
\caption{Criteo net conversions per million for 128 groups. SSL (4 blocks) fits one model on all verified records. The next two columns restrict validation to one family. Equal weights gives half credit for a tie.}\label{s:crselect}
\tabfont\setlength{\tabcolsep}{4pt}
\begin{tabular}{@{}rrrrrr@{}}
\toprule
$n$ & SSL (4 blocks) & Regression only & Direct only & Equal weights & Grouped PPOL\\
\midrule
20,000 & 429.46 & 481.55 & 412.16 & 465.14 & 480.45\\
80,000 & 510.34 & 525.24 & 497.45 & 523.17 & 520.86\\
320,000 & 552.22 & 547.99 & 543.63 & 553.16 & 549.73\\
1,280,000 & 561.56 & 561.63 & 563.59 & 564.80 & 564.42\\
\midrule
Mean & 513.40 & 529.10 & 504.21 & 526.57 & 528.87\\
\bottomrule
\end{tabular}
\end{table}
\noindent\textbf{Individual treatment decisions.}
For the exploratory analysis of individual decisions, we use the same twelve covariates and three samples. We fit the model for visits to the 1,979,592 pilot observations, first pooling the arms and then fitting each arm separately. We use 80 boosting iterations, at most 31 leaves, at least 300 observations per leaf, learning rate 0.1 and an $L_2$ penalty of four. For each customer, $Z$ is the percentile rank of the pooled prediction in the pilot distribution, using midranks. The two arm-specific predictions give $\hp_1$ and $\hp_0$. All three are functions of pretreatment characteristics.

The proportion of customers assigned to advertising varies with pretreatment characteristics in the released sample. We estimate $e(x)=P(A=1\mid X=x)$ from the pilot assignments and the twelve features by gradient boosting with 160 iterations, at most 31 leaves, at least 500 observations per leaf, learning rate 0.075 and an $L_2$ penalty of eight. Let $Y$ denote conversion before cost. For each of the seven costs, the inverse probability weighted (IPW) score is
\[
 W=V-c,\qquad V=(w_1-w_0)Y,\qquad
 w_1=\frac{A}{\widehat e(X)},\quad w_0=\frac{1-A}{1-\widehat e(X)}.
\]
Interpreting the estimated gains as causal effects in the released sample requires consistency, conditional exchangeability given $X$, overlap and adequate estimation of the assignment probabilities.

In each of 40 random permutations of the four million training records, we use the first $n$ at each budget in Table~4. We compare IPW and augmented IPW (AIPW) under a single split reserving the last quarter for validation and under fivefold voting. With $\widehat m_a$ estimating the conversion probability before cost in arm $a$, the augmented score is
\[
 W_{\rm AIPW}=V+(1-w_1)\widehat m_1-(1-w_0)\widehat m_0-c.
\]
We fit logistic regressions by arm ($L_2$ penalty, $C=0.1$) using $X$, $Z$, $\hp_1$, $\hp_0$ and the logits of the two visit probabilities after clipping them to $[10^{-6},1-10^{-6}]$ for the logits only. If all $n_a$ outcomes in an arm coincide, we use $(\sum_{i:A_i=a}Y_i+0.5)/(n_a+1)$. We cross-fit over the three training quarters for the single split and over the four training folds for each vote. For validation, we fit the outcome models on the corresponding training sample alone. All four implementations use the same test customers and evaluation weights.

For fivefold voting, we hold out each of five equal folds in turn. On the remaining four, we fit rules by Algorithms~1 and 2 with constant coefficients and coefficients varying with $Z$, the grid of Section~4.1 and coefficient radius two. Step~1 of Algorithm~3 selects a rule on the held-out fold at every budget. At each cost, PPOL treats a customer if at least three of the five selected rules recommend treatment. Regression and Direction use the same procedure with selection restricted to the corresponding family. Boost X and Boost XF regress $V$ on $X$ and on $(X,\hp_1,-\hp_0,\hp_1-\hp_0)$, respectively, using all $n$ verified records and treating when the fitted value exceeds $c$. Both use 75 boosting iterations, at most 15 leaves, at least 35 observations per leaf, learning rate 0.09 and an $L_2$ penalty of two.

\begin{table}[!tp]
\centering
\caption{Criteo. Mean net conversions per million over seven costs and 40 verification samples. Differences in panel A subtract each comparator from PPOL. The last block in A and the three gain columns in B weight budgets equally. The last column in B gives PPOL at 80,000 verifications minus Boost X at 320,000.}\label{s:individual}
\tabfont
\begin{tabular}{@{}rlrrrr@{}}
\toprule
\multicolumn{6}{c}{\emph{A. IPW with fivefold voting}}\\
$n$ & Rule & Gain & Difference & Test SE & Monte Carlo SE\\
\midrule
20,000 & Boost X & 407.14 & $145.95$ & 10.51 & 15.87\\
 & Boost XF & 404.02 & $149.07$ & 10.30 & 15.84\\
 & Regression & 519.82 & $33.27$ & 5.17 & 13.76\\
 & Direction & 535.98 & $17.11$ & 4.50 & 10.37\\
 & PPOL & 553.09 & -- & -- & --\\
\addlinespace[3pt]
80,000 & Boost X & 466.51 & $117.74$ & 11.61 & 11.84\\
 & Boost XF & 472.78 & $111.46$ & 10.93 & 12.90\\
 & Regression & 567.74 & $16.51$ & 4.91 & 8.12\\
 & Direction & 565.61 & $18.63$ & 4.76 & 9.85\\
 & PPOL & 584.25 & -- & -- & --\\
\addlinespace[3pt]
320,000 & Boost X & 536.97 & $88.52$ & 12.60 & 6.78\\
 & Boost XF & 548.81 & $76.67$ & 11.99 & 6.54\\
 & Regression & 635.33 & $-9.84$ & 4.96 & 4.55\\
 & Direction & 606.66 & $18.83$ & 4.88 & 4.78\\
 & PPOL & 625.49 & -- & -- & --\\
\addlinespace[3pt]
1,280,000 & Boost X & 626.66 & $39.11$ & 12.18 & 2.80\\
 & Boost XF & 632.73 & $33.04$ & 11.73 & 3.99\\
 & Regression & 668.08 & $-2.31$ & 2.31 & 1.23\\
 & Direction & 657.81 & $7.96$ & 4.04 & 1.68\\
 & PPOL & 665.77 & -- & -- & --\\
\midrule
Mean & Boost X & 509.32 & $97.83$ & 10.73 & 5.43\\
 & Boost XF & 514.59 & $92.56$ & 10.11 & 5.67\\
 & Regression & 597.74 & $9.41$ & 4.11 & 4.17\\
 & Direction & 591.52 & $15.63$ & 4.32 & 3.77\\
 & PPOL & 607.15 & -- & -- & --\\
\bottomrule
\end{tabular}
\par\medskip
\begin{tabular}{@{}llrrrr@{}}
\toprule
\multicolumn{6}{c}{\emph{B. Comparison of four implementations}}\\
Score & Selection & PPOL & Regression & Direction & Difference\\
\midrule
IPW & Single split & 561.59 & 550.30 & 562.56 & $11.27$\\
AIPW & Single split & 549.35 & 540.97 & 558.62 & $-18.62$\\
IPW & Fivefold vote & 607.15 & 597.74 & 591.52 & $47.28$\\
AIPW & Fivefold vote & 598.76 & 592.47 & 589.06 & $39.32$\\
\bottomrule
\end{tabular}
\end{table}

We save decisions for all eight million test customers before evaluation. Let $P_T$ denote the test average and $h_a=w_a/P_Tw_a$ the weights normalized within arm $a$. For a rule $\pi$, the estimated gain per million customers is
\[
 10^6\{P_T(h_1\pi Y)-P_T(h_0\pi Y)-cP_T\pi\}.
\]
We average over costs and verification samples. For customer $i$, let $D_i$ be the average difference in decisions between PPOL and its comparator and $H_i$ the average of the cost times that difference. Let $b_a=P_T(h_a D Y)$ and let $n_T$ be the test sample size. Conditional on the fitted models, we estimate the paired test standard error by the sample standard deviation of
\[
 \frac{10^6}{\sqrt{n_T}}\{h_{1i}(D_iY_i-b_1)-h_{0i}(D_iY_i-b_0)-H_i+P_TH\}.
\]
The Monte Carlo standard error is the sample standard deviation of the 40 paired differences averaged over costs, divided by $\sqrt{40}$. For the overall comparison, we first average over budgets within customer for the test SE and within repetition for the Monte Carlo SE.

Across budgets, we pair decisions by customer and gains by permutation. With IPW and fivefold voting, PPOL at 80,000 verifications exceeded Boost X and Boost XF at 320,000 by 47.28 and 35.44 per million (test SEs 11.17 and 10.46, Monte Carlo SEs 15.79 and 14.98).

Panel A of Table~\ref{s:individual} reports results for the implementation with the highest mean gain for PPOL in panel B. The standard errors treat this choice as fixed.

In panel A, Direction led Regression by 16.17 per million at $n=20{,}000$ (test SE 9.27, Monte Carlo SE 19.64). Regression led by 28.67 at $n=320{,}000$ (9.66, 8.08). PPOL chose a direct rule in 45.4\%, 49.4\%, 46.7\% and 37.9\% of the 1,400 fold-level comparisons at successive budgets. On average, PPOL gained 9.41 per million over Regression and 15.63 over Direction.
\subsection{KuaiRand video recommendations}\label{s:kuai}

\noindent\textbf{Decision and outcomes.}
In KuaiRand, Kuaishou randomly inserted videos into users' recommendation feeds \citep{kuairand}. We used the random exposure log in \href{https://zenodo.org/records/10439422}{KuaiRand-Pure}. Giving a user priority meant recommending a video from the pool with higher past response rates. We measured the immediate gain in long views per impression relative to recommending from the lower pool.

We restricted attention to the recommendation setting coded 1 in the log and to videos at least 18 seconds long. The surrogate outcome $S$ was the recorded initial response (\texttt{is\_click}), which denotes a click or more than seven seconds of playback, depending on the interface. The primary event was a long view, defined as at least 18 seconds of playback. To simulate verification, we revealed the long-view indicator to the learning procedure only for the sampled training impressions. We retained the recorded values for evaluation, including one long view without an initial response in sample II. The initial response to the current recommendation was available for learning but was not an input to the decision for that impression.

\noindent\textbf{Video pools.}
Using April 22--30, 2022, we retained the 6,218 videos with at least ten eligible impressions each. We ranked them by $(r_v+10\bar s)/(m_v+10)$, where $r_v$ of the $m_v$ impressions of video $v$ elicited an initial response and $\bar s$ was the overall response rate in the April sample. We broke ties by video identifier. The upper and lower halves formed two pools of 3,109 videos. We coded assignment to the upper pool as $A=1$. Under uniform random sampling from the eligible videos the two arms have equal probability. We used this nominal probability for evaluation and repeated the comparison using the observed shares.

\noindent\textbf{Training and evaluation samples.}
For May 1--8, we required at least ten previous randomized impressions for the user and excluded impressions with tied timestamps for that user. Of the 15,391 users with eligible impressions on May 1--4, we randomly selected 14,000 for training. We evaluated rules on May 5--8 and excluded each user's first eligible impression in May, which had been used in an earlier exploratory comparison. We formed two disjoint sets of evaluation users.
\begin{itemize}[label=$\bullet$,leftmargin=1.7em,itemsep=2pt,topsep=3pt]
\item \textit{Sample I.} The 8,103 users outside the training set with eligible evaluation records contributed 79,483 impressions.
\item \textit{Sample II.} We partitioned the original 14,000 users into 11 groups. For each group, we replaced its members in the training set by a random sample of the 1,391 eligible users outside the original training set on May 1--4. We refitted the rules and evaluated them on the omitted group. In total, 12,267 users contributed 222,506 impressions.
\end{itemize}
For each user, the rule was fitted without that user's May records. The two samples came from the same platform experiment and the training sets overlapped. The shares assigned to the upper pool were 0.4915 and 0.4927. The differences between arms in the observed proportions of long views were 0.0625 and 0.0646, respectively.

\noindent\textbf{Holding the verification budget fixed.}
In each training split we randomly assigned 4,000 users to a pilot sample, 4,000 to a sample for estimating response probabilities and 6,000 to a sample for verification. The pilot sample contained about 62,000 impressions. We fitted a histogram-based gradient boosting classifier to predict the initial response, pooling the two arms. We used 70 iterations, at most nine terminal nodes per tree, a minimum of 90 observations per leaf, a learning rate of 0.06 and a ridge penalty of 4.

We constructed 13 predictors from the current timestamp and the preceding nine randomized impressions, assuming that their recorded responses and likes were available at decision time. The predictors included response rates over the preceding nine, three and one randomized impressions, the proportions of likes, portrait videos and videos shorter than a minute over the preceding nine impressions, and the proportions of those nine with a response to a portrait or a short video, respectively. We also used two elapsed times on the log scale, the sine and cosine of the time of day and the day index. We used the time spanned by the preceding nine impressions and the time since the last impression, applying $\log(1+x)$ to each interval in seconds. We formed eight groups from the empirical quantiles of the fitted pilot probabilities, breaking ties as in Section~S5.1.

We estimated the response probability in each arm and group using either a random 4,000 impressions from the second sample or all its impressions, averaging 61,728 in sample I and 61,952 in sample II. The pilot fit, assignment of impressions to groups, verified impressions and validation folds were identical in each pair of fits. We divided the 6,000 users available for verification into five sets of 1,200 and sampled $n/5$ impressions without replacement from each set. Each set supplied one validation fold. At $n=400$ the verified impressions covered an average of 366 and 367 distinct users in the two analyses.

\noindent\textbf{Rules and costs.}
We used the eight methods of Section~S5.1, substituting initial responses for visits and long views for conversions. Response cutoff is the counterpart of Visit cutoff. SSL uses eight blocks unless stated otherwise. The regression candidates for grouped PPOL were Pooled and the four SSL fits. Its direct candidates were Rank and Response cutoff. We compared candidates on each validation fold at each cost, breaking ties as in Section~S5.1 with Response cutoff in place of Visit cutoff. We took the majority vote over the five rotations. Pooled and SSL estimated long-view probabilities among responders. Evaluation included all recorded long views. For grouped HyPeR, $M$ was $n$ plus the number of impressions used to estimate response rates. We kept each user's impressions together when splitting the verified and unverified records for this method.

We measured the opportunity cost $c$ of giving priority to an impression in units of a long view. The costs are hypothetical. The original nine values were
\[
 0,\ 0.005,\ 0.01,\ 0.02,\ 0.03,\ 0.04,\ 0.06,\ 0.08,\ 0.10.
\]
We gave each cost equal weight. After examining sample I, we fixed eight groups and the budgets $n=400,6{,}000$ for sample II.

\noindent\textbf{Estimation.}
Let $Y_i^{\rm view}$ be the indicator of a long view before subtracting cost. For $m$ held-out impressions and a probability $e_i$ of assignment to the upper pool, we estimated the net gain per 1,000 impressions by
\[
 \widehat G_c=\frac{1{,}000}{m}\sum_{i=1}^m \pi_c(X_i)
 \left[\left\{\frac{A_i}{e_i}-\frac{1-A_i}{1-e_i}\right\}Y_i^{\rm view}-c\right].
\]
Here $\pi_c$ is the rule fitted for the corresponding user and cost. We used $e_i=1/2$ in the main analysis. We repeated the random assignment of training users to the three samples and the draw of verified impressions 200 times. Each repetition in sample II combined the held-out impressions from all 11 groups, weighting each impression equally.

For a paired contrast, let $d_i$ be the difference of the terms inside the sum, averaged over training splits and the specified costs. Treating the fitted rules as fixed, we estimated its test standard error by
\[
 \frac{1{,}000}{m}
 \left[\frac{L}{L-1}\sum_{\ell=1}^{L}
  \left\{\sum_{i:\,\text{user}(i)=\ell}(d_i-\bar d)\right\}^2\right]^{1/2},
\]
where $L$ is the number of users and $\bar d=m^{-1}\sum_i d_i$. In sample II, this test standard error excludes variation from refitting on overlapping training sets. The Monte Carlo standard error is the standard deviation of the 200 paired estimates divided by $\sqrt{200}$.

\noindent\textbf{Value of the additional records.}
At 400 verifications, using all the records in the second sample increased the mean gain over the nine costs by 0.797 and 0.828 long views per 1,000 impressions (Table~\ref{s:kinfo}). Using the observed allocation shares gave increases of 0.84 and 0.86. In sample I, the increase declined with the verification budget, reaching 0.043 at 48,000 verifications.

\begin{table}[!htbp]
\centering
\caption{KuaiRand. Mean net long views per 1,000 impressions for grouped PPOL across nine costs. We used 4,000 or all available impressions from the second sample to estimate response probabilities. Differences use unrounded estimates. Both standard errors refer to the difference. We estimated test standard errors at the two budgets common to both samples.}\label{s:kinfo}
\tabfont\setlength{\tabcolsep}{6pt}
\begin{tabular}{@{}lrrrrrr@{}}
\toprule
Sample & $n$ & 4,000 & All & Difference & Test SE & MC SE\\
\midrule
I & 400 & 28.571 & 29.368 & 0.797 & 0.037 & 0.109\\
I & 800 & 29.567 & 30.113 & 0.545 & --- & 0.065\\
I & 1,600 & 30.185 & 30.593 & 0.409 & --- & 0.045\\
I & 3,200 & 30.494 & 30.841 & 0.347 & --- & 0.037\\
I & 6,000 & 30.794 & 31.033 & 0.240 & 0.009 & 0.026\\
I & 12,000 & 30.958 & 31.131 & 0.173 & --- & 0.019\\
I & 24,000 & 31.164 & 31.237 & 0.074 & --- & 0.012\\
I & 48,000 & 31.238 & 31.281 & 0.043 & --- & 0.009\\
\midrule
II & 400 & 30.416 & 31.244 & 0.828 & 0.018 & 0.033\\
II & 6,000 & 32.777 & 33.035 & 0.258 & 0.009 & 0.009\\
\bottomrule
\end{tabular}
\end{table}

\noindent\textbf{Selection within and across families.}
With 400 verifications and all the additional records, Pooled had the highest mean gain among the eight methods in both samples (Table~\ref{s:kmethods}). Grouped PPOL selected a direct rule in 24.9\% and 26.7\% of the comparisons across folds, costs and repetitions. Its final decisions differed from those obtained by selecting among regressions alone in 6.7\% and 7.7\% of groups, respectively. Selecting among regressions alone yielded 0.853 and 0.975 more net long views per 1,000 impressions. At 6,000 verifications, the corresponding differences were 0.086 and 0.075.

\begin{table}[!htbp]
\centering
\caption{KuaiRand with all additional records. Gain is the mean number of net long views per 1,000 impressions across nine costs. Differences use unrounded estimates and subtract each rule's gain from that of grouped PPOL at the same budget. Both standard errors refer to this difference. Under equal weights, each family winner casts one vote per fold. A tie gives a probability of $1/2$ of receiving priority.}\label{s:kmethods}
\tabfont\footnotesize\setlength{\tabcolsep}{3.4pt}
\begin{tabular}{@{}lrrrrrrrr@{}}
\toprule
&\multicolumn{4}{c}{Sample I}&\multicolumn{4}{c}{Sample II}\\
\cmidrule(lr){2-5}\cmidrule(lr){6-9}
Method & Gain & Diff. & Test SE & MC SE & Gain & Diff. & Test SE & MC SE\\
\midrule
\multicolumn{9}{@{}l}{\textit{A. $n=400$}}\\
Group means & 21.278 & $8.091$ & 0.267 & 0.346 & 23.318 & $7.926$ & 0.155 & 0.111\\
Rank & 27.524 & $1.844$ & 0.054 & 0.147 & 29.244 & $1.999$ & 0.036 & 0.062\\
Response cutoff & 27.342 & $2.027$ & 0.051 & 0.150 & 29.172 & $2.072$ & 0.034 & 0.063\\
SSL (8 blocks) & 29.578 & $-0.209$ & 0.119 & 0.137 & 31.516 & $-0.272$ & 0.082 & 0.058\\
Pooled & 30.558 & $-1.190$ & 0.109 & 0.197 & 32.474 & $-1.230$ & 0.076 & 0.063\\
Global regression & 25.821 & $3.547$ & 0.152 & 0.302 & 27.698 & $3.546$ & 0.096 & 0.101\\
Grouped HyPeR & 28.148 & $1.220$ & 0.058 & 0.175 & 30.352 & $0.892$ & 0.035 & 0.054\\
Grouped PPOL & 29.368 & --- & --- & --- & 31.244 & --- & --- & ---\\
\midrule
Regression only & 30.221 & $-0.853$ & 0.080 & 0.102 & 32.219 & $-0.975$ & 0.058 & 0.044\\
Direct only & 27.437 & $1.932$ & 0.066 & 0.150 & 29.271 & $1.973$ & 0.041 & 0.061\\
Equal weights & 29.595 & $-0.226$ & 0.036 & 0.073 & 31.628 & $-0.384$ & 0.027 & 0.026\\
\midrule
\multicolumn{9}{@{}l}{\textit{B. $n=6{,}000$}}\\
Grouped PPOL & 31.033 & --- & --- & --- & 33.035 & --- & --- & ---\\
Regression only & 31.120 & $-0.086$ & 0.019 & 0.015 & 33.110 & $-0.075$ & 0.013 & 0.005\\
\bottomrule
\end{tabular}
\end{table}

\noindent\textbf{Electronic tables.}
Electronic Tables~E3--E9 give results by cost and verification budget, including exploratory comparisons at lower and higher costs, selection frequencies and sensitivity to the evaluation weights and number of groups. The file \texttt{KuaiRand\_Tables.html} gives the full set of estimates and paired differences, including two comparisons based on the first eligible impression per user. In these comparisons we used one pilot impression per user and included the unverified first impressions from the verification sample when estimating the response probabilities. We varied whether the second sample supplied one or all eligible impressions per user.

\clearpage
\bibliographystyle{apalike}
\bibliography{references}